\documentclass[11pt,letterpaper]{article}
\usepackage[margin=0.85in]{geometry}
\usepackage{iftex}
  \usepackage[T1]{fontenc}
  \usepackage{tgtermes,tgheros}
\usepackage{graphicx,longtable,array,booktabs,xcolor,amsmath,marvosym,seqsplit,needspace}
\ifPDFTeX\usepackage{newtxmath}\fi
\usepackage{placeins}
\usepackage{tikz}
\usepackage[authoryear,round,sort]{natbib}
\usepackage{microtype}
\usepackage[hidelinks,unicode]{hyperref}
\hypersetup{pdftitle={Simulating Patient Trajectories at Health-System Scale with a Generative EHR Foundation Model},pdfauthor={Pawel Renc et al.}}
\newcommand{\panel}[2]{\begin{figure}[!htbp]\centering
#1
\par\begin{minipage}{\linewidth}\small #2\end{minipage}\end{figure}}
\newcommand{\brief}[1]{\par\noindent\textbf{#1}\enspace}

\newcommand{\sheading}[1]{\clearpage\phantomsection\subsection*{#1}\addcontentsline{toc}{subsection}{#1}}

\makeatletter
\renewcommand{\section}{\@startsection{section}{1}{0pt}%
  {-14pt}{4pt}{\normalfont\Large\bfseries\raggedright}}
\renewcommand{\subsection}{\@startsection{subsection}{2}{0pt}%
  {-9pt}{1pt}{\normalfont\large\bfseries\raggedright}}
\makeatother
\begin{document}
\pdfbookmark[1]{Abstract and introduction}{front}
{\fontsize{20}{23}\selectfont\bfseries\raggedright Simulating Patient Trajectories at Health-System Scale\\with a Generative EHR Foundation Model\par}\medskip

{\raggedright
\mbox{Pawel Renc\textsuperscript{1,2}}, \mbox{Florent Pollet\textsuperscript{3}}, \mbox{Matthew McDermott\textsuperscript{3}}, \mbox{Jaroslaw Was\textsuperscript{4}},
\mbox{Pedram Heidari\textsuperscript{1,2}}, \mbox{David W. Bates\textsuperscript{2,5,6}} \mbox{\& Arkadiusz Sitek\textsuperscript{1,2}\textsuperscript{\Letter{}}}\par}\smallskip

{\small\raggedright\setlength{\parskip}{2pt}
\textsuperscript{1}Department of Radiology, Massachusetts General Hospital, Boston, MA, USA

\textsuperscript{2}Harvard Medical School, Boston, MA, USA

\textsuperscript{3}Department of Biomedical Informatics, Columbia University, New York, NY, USA

\textsuperscript{4}Department of Applied Computer Science, AGH University of Krakow, Kraków, Poland

\textsuperscript{5}Division of General Internal Medicine and Primary Care, Brigham and Women's Hospital, Boston, MA, USA

\textsuperscript{6}Department of Health Policy and Management, Harvard T.H. Chan School of Public Health, Boston, MA, USA

\textsuperscript{\Letter{}}e-mail: Arkadiusz Sitek (\href{mailto:asitek@mgh.harvard.edu}{asitek@mgh.harvard.edu})\par}

\section*{Abstract}

At Mass General Brigham (MGB), a health system with electronic health records for more than 6 million patients, we evaluated a single generative model across 43 prediction tasks spanning outpatient, emergency and inpatient care. We trained ETHOS on records from 3.36 million of these patients collected between 2000 and 2024. Using 2025--2026 data, we emulated real-world deployment through a simulated prospective silent trial across three distinct cohorts. These comprised returning patients, held-out patients, and patients at Cooley Dickinson Hospital, a site excluded from training. ETHOS estimates multiple risks from the same simulated patient trajectories without task-specific fine-tuning. Across more than 3.4 million paired assessments, we compared ETHOS with MEDS-Tab AutoML, a strong tabular baseline trained separately for each task. We compared both models with two Epic scores adapted to the MGB population (MGB-Epic). In all three cohorts, AUCs suggested better discrimination with ETHOS than with the MGB-Epic readmission score for unplanned readmission or death within 30 days. Among matched discharges of returning patients, AUCs were 0.810 for ETHOS and 0.741 for MGB-Epic. In this cohort, ETHOS achieved higher AUCs than the baseline on 10 of 11 emergency, inpatient and post-discharge tasks, with a mean AUC difference of 0.011 across all 11. For an emergency department visit, hospital admission, or death within one year of an office visit, ETHOS achieved an AUC of 0.802 versus 0.776 for the baseline among returning patients. Updating predictions after 24 hours increased ETHOS AUCs for all 16 office visit tasks in each cohort, even with the same follow-up window. Beyond risk estimation, simulated trajectories captured patterns in diagnoses recorded among patients who returned for care, including categories defined by the NYU Emergency Department algorithm.

\section*{Introduction}

Mass General Brigham (MGB), a large integrated health care system in New England, has electronic health records (EHRs) for more than 6 million patients. During a single illness, a patient may visit a primary care physician, present to the emergency department (ED) and require hospitalization. At the office visit, the physician may be concerned about the likelihood of an ED visit in the next month. At discharge, the concern may be unplanned readmission. Developing and validating a separate model for each outcome and time horizon requires considerable resources \citep{Bates_2014,Sitek_2026}. Each model also requires monitoring as clinical practice and documentation change \citep{Nestor_2019,Finlayson_2021,Guo_2021}.

EHR foundation models learn representations of patient histories from structured clinical events \citep{Li_2020,Rasmy_2021,Steinberg_2021,Steinberg_2024_MOTOR} or clinical notes \citep{Jiang_2023}. These representations can improve robustness to changes in patient populations over time \citep{Guo_2023}, although a new prediction task often requires labeled examples and a separately fitted prediction model \citep{Wornow_2023}. For example, NYUTron was fine-tuned on clinical notes for 30-day readmission prediction and evaluated prospectively at NYU Langone Health \citep{Jiang_2023}.

Generative models learn to predict successive events in a patient's record. Foresight and Delphi-2M forecast diagnoses from longitudinal records \citep{Kraljevic_2024,Shmatko_2025}. Delphi-2M, trained on UK Biobank data, was also evaluated in Danish registries without retraining \citep{Shmatko_2025}. We developed the Enhanced Transformer for Health Outcome Simulation (ETHOS) to simulate the timing and sequence of diagnoses, laboratory measurements, medication administrations and encounters. We initially evaluated ETHOS on hospital, intensive care unit (ICU) and mortality outcomes in MIMIC-IV \citep{Renc_2024,Renc_2025}. Other studies have extended generative event prediction to large health systems \citep{Waxler_2025,Rajamohan_2025,Redekop_2025}. Recent preprints also describe EHR foundation models trained on MGB records \citep{Zhang_2026_APOLLO,Zhu_2026_DT,Lyu_2026_TWICE}.

Once trained, ETHOS can generate multiple future patient health timelines from the same clinical history. For example, we can estimate the probability of an ED visit within 30 days by calculating the proportion of simulated timelines with a known outcome that include such a visit. We can then examine how often these visits lead to hospitalization or transfer to intensive care. Provided that the relevant events and follow-up are available, investigators can address clinical questions they had not anticipated when generating the timelines \citep{Sitek_2026}. For instance, the NYU Emergency Department algorithm uses the primary diagnosis to classify simulated ED visits according to the type of care needed \citep{Billings_2000,Johnston_2017}.

In our previous work, we developed the Adaptive Risk Estimation System (ETHOS-ARES) to follow changes in an individual patient's risk throughout a hospital stay \citep{Renc_2025}. ETHOS-flex combines each event's code, time and value in a single sequence position and models time and numerical measurements continuously \citep{Tirler_2026}. At Verily, \citet{Amar_2026} obtained finer-grained risk estimates by accumulating the model's probabilities of the target event along each simulated trajectory. Using ETHOS-ARES, \citet{Solo_2026} evaluated SCOPE and REACH, two estimators that use next-token probabilities to reduce the computational cost of risk estimation. Other investigators have used reinforcement learning to reward models for generating trajectories consistent with observed outcomes within specified time windows \citep{Xiao_2026}.

In the outpatient setting, a physician may receive laboratory results several hours after the patient leaves the office. An updated estimate of the risk of an ED visit or hospitalization could help the physician decide whether to see the patient sooner. Here, we simulated this clinical scenario by estimating risk at the start of an office visit and again 24 hours later.

We envision clinicians using ETHOS primarily to reassess risk in patients returning to the health system where the model was trained. For some of these patients, earlier encounters may have contributed to training. Evaluating the model in patients and at a hospital excluded from training provides complementary evidence of generalizability \citep{Collins_2024,Riley_2024}. Differences in patient populations, clinical practice and documentation may affect both discrimination and calibration \citep{Finlayson_2021,VanCalster_2019,Riley_2024}. At the time of prediction, a physician cannot know whether the patient will return for care. Requiring a subsequent encounter to confirm the absence of an event would therefore exclude patients who would receive a risk estimate in clinical practice. A separate source of uncertainty arises when a simulated trajectory ends before the outcome can be determined \citep{Ellershaw_2026}.

In this study, we asked whether a single generative model could match the performance of task-specific models across outpatient, emergency and inpatient settings. We trained ETHOS on MGB records through 2024 and simulated a prospective silent trial in 2025 and 2026. We assessed discrimination and calibration in returning patients, held-out patients and patients at Cooley Dickinson Hospital (CDH). We focused on encounters and deaths because diagnosis codes alone may not establish when a condition developed \citep{Wei_2016}. For each of 43 acute care tasks, we compared ETHOS with a model trained using MEDS-Tab AutoML \citep{McDermott_2026_MEDS,Oufattole_2024}, whose documentation recommends the gradient-boosted tree algorithm MEDSBoost \citep{McDermott_2026_MEDSTAB_Software}. For two outcomes, we also compared both approaches with Epic scores adapted to the MGB population (MGB-Epic). Finally, we examined whether the simulated trajectories used to estimate risk could also anticipate the diagnoses recorded at subsequent ED visits and unplanned readmissions.

\pdfbookmark[1]{Results}{02_Results}
\section*{Results}

\subsection*{Study population and evaluation cohorts}

We converted the records of 3,362,562 MGB patients through 31 December 2024 into 8.07 billion tokens. We trained a single ETHOS model with 98 million parameters and evaluated it on 32 tasks following office visits and 11 tasks involving emergency care, hospitalization and readmission (Fig.~1).

Returning patients belonged to the training partition irrespective of prior visits. We excluded held-out patients from training and withheld all records from CDH, a community hospital in Northampton serving western Massachusetts \citep{MGB_CDH}. Patients at CDH could also receive care at other MGB sites.

\panel{\includegraphics[width=\linewidth,height=0.49\textheight,keepaspectratio]{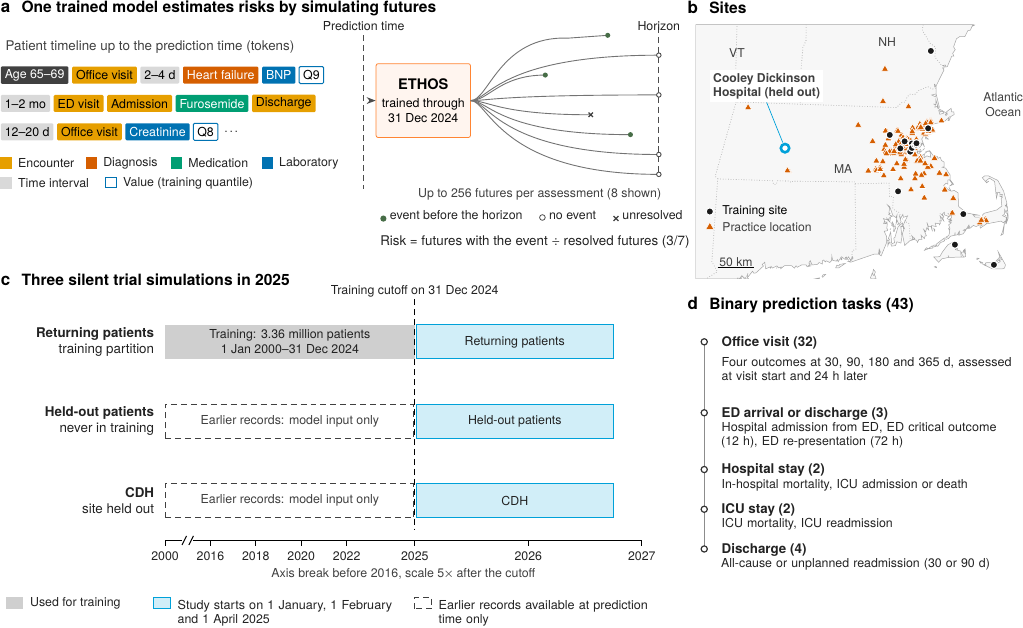}}{\textbf{Fig. 1. Estimating risk from a patient timeline.}
\textbf{a}, The illustrative history ends at prediction. Three of seven resolved futures contain the event. One future ends before the outcome can be determined. BNP, B-type natriuretic peptide. Q, training quantile.
\textbf{b}, The map shows 16 hospital and affiliated clinical sites and 129 outpatient practice locations. Cooley Dickinson Hospital was excluded from training.
\textbf{c}, Starting on 1 January, 1 February and 1 April 2025, we selected up to 10,000 consecutive eligible patients per task and cohort. Each study contributed equally to performance estimates.
\textbf{d}, The same ETHOS checkpoint served all 43 binary tasks. We fitted MEDSBoost Mix6 (Mix6) separately for each task \citep{McDermott_2026_MEDSTAB_Software}. Death also qualified for the composite outcomes defined in Methods.}

The January, February and April 2025 studies yielded 3,472,150 entries representing 2,887,693 distinct assessments after counting each patient, prediction time, task and cohort once. In four assessments of all-cause readmission, none of the simulated trajectories resolved the outcome, leaving 3,472,146 entries for paired comparisons (Supplementary Tables~1 and 2).

For the one-year composite of an ED visit, hospital admission or death after an office visit, the three studies included 30,000 entries from 29,333 returning patients, 28,748 from 10,549 held-out patients and 30,000 from 23,741 patients at CDH. Median ages at prediction were 61.7, 58.7 and 62.9 years, respectively (Supplementary Table~1c). In the January study, we reached 10,000 eligible patients by 2 January among returning patients, 16 January at CDH and 21 August among held-out patients.

Patients at CDH more often lived in lower-income neighborhoods. Among entries with known ZIP-code median household income for the one-year office composite, 55.5\% at CDH fell in the lowest three training deciles, compared with 18.8\% among returning and 20.0\% among held-out patients. The highest two deciles accounted for 1.0\%, 28.1\% and 27.5\%, respectively (Supplementary Tables~1c and 5a--c).

\FloatBarrier
\subsection*{Discrimination across outcomes and prediction horizons}

Among the MEDS-Tab AutoML models, MEDSBoost Mix6 (Mix6) achieved the highest validation area under the receiver operating characteristic curve (AUC) for 36 of 43 tasks (Supplementary Table~8). We compared ETHOS with Mix6 for all 43 tasks.

At one year after an office visit, ETHOS achieved higher AUCs than Mix6 for all four outcomes at both prediction times among returning and held-out patients (Fig.~2). All eight paired 95\% confidence intervals (CIs) in each cohort excluded zero. At CDH, four intervals favored ETHOS and four included zero.

For the one-year office composite at visit start, ETHOS achieved an AUC of 0.802 compared with 0.776 for Mix6 among returning patients (difference 0.025, 95\% CI 0.020 to 0.031). ETHOS had higher AUCs at all three study starts (Supplementary Table~9).

We observed a similar difference among held-out patients (0.786 versus 0.753, difference 0.033, 95\% CI 0.021 to 0.045). At CDH, the corresponding difference was smaller (0.761 versus 0.757, difference 0.004, 95\% CI $-0.002$ to 0.010).

At 30 days, both AUCs rounded to 0.816 for the office composite among returning patients (difference 0.001, 95\% CI $-0.009$ to 0.010). Differences for this composite were also small at 90 and 180 days. Following the 24-hour update, Mix6 had higher AUCs for an ED visit or death at 30, 90 and 180 days among returning patients. At CDH, Mix6 had higher AUCs in all eight 30-day office comparisons, with one interval excluding zero.

For 27 of 32 office tasks, both models had lower AUCs at CDH than among returning patients, with a larger decrease for ETHOS. For the one-year office composite at visit start, AUCs were lower by 0.040 for ETHOS and 0.019 for Mix6. For hospital admission from the ED, the decrease was greater for Mix6 (0.058 versus 0.010). ETHOS achieved its largest advantage for this task at CDH (0.879 versus 0.817, difference 0.062, 95\% CI 0.054 to 0.071, Supplementary Table~2).

\panel{\includegraphics[width=\linewidth,height=0.84\textheight,keepaspectratio]{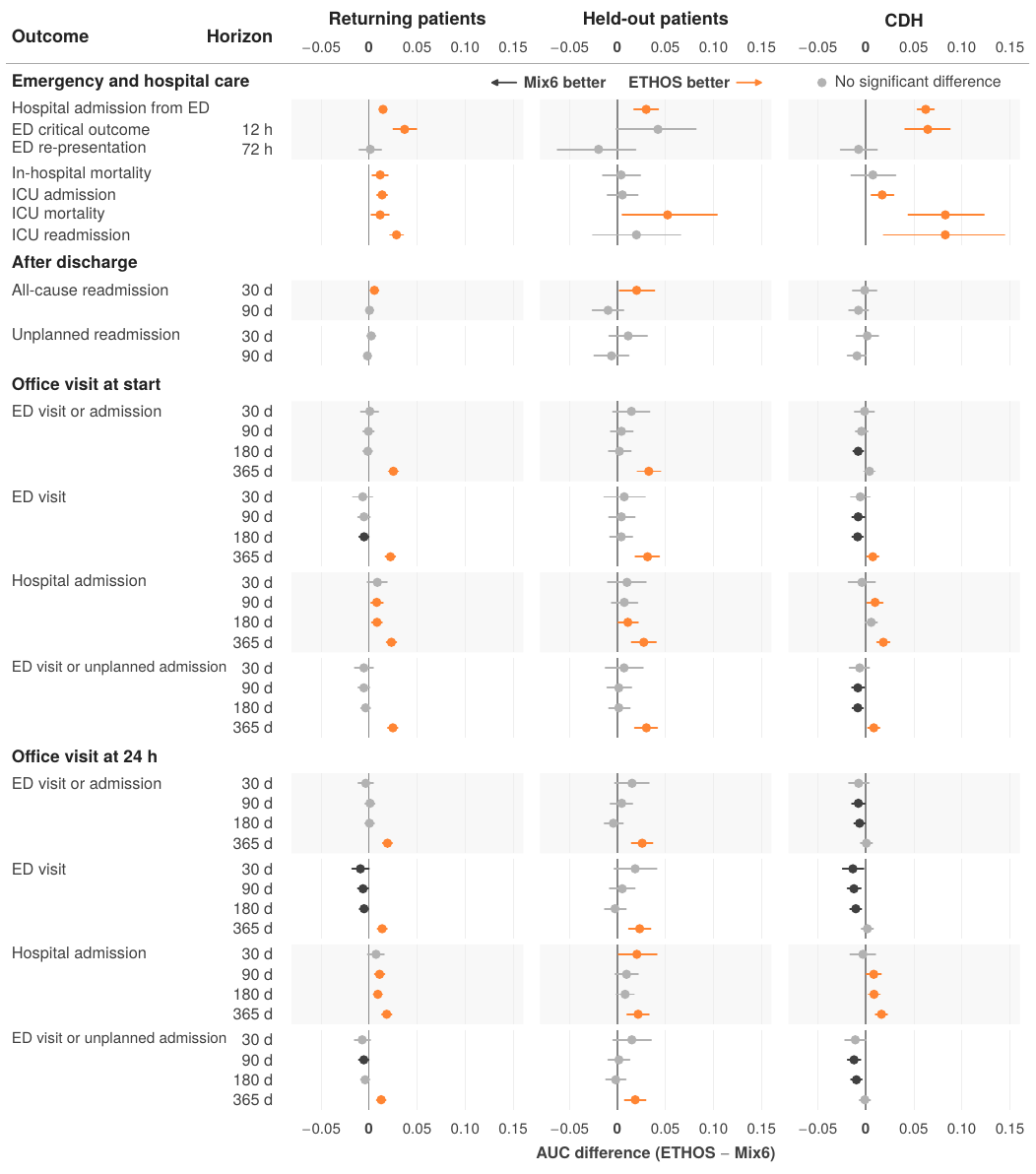}}{\textbf{Fig. 2. Paired discrimination across all binary tasks.}
Points show the mean AUC difference (ETHOS minus Mix6) across the three studies. Horizontal lines show 95\% patient bootstrap intervals. Orange and charcoal indicate intervals above and below zero, respectively. Gray points indicate no statistically significant difference (95\% interval includes zero). The ED critical outcome is ICU admission or death within 12 hours of ED arrival. Office outcomes, ED re-presentation, ICU admission after hospital admission and readmission after hospital discharge also count death. ICU readmission requires return before death. Counts of intervals excluding zero are descriptive because patients, endpoints and simulations overlap across tasks.}

Among returning patients, the ED critical outcome (ICU admission or death within 12 hours of ED arrival) occurred in 541 of 30,000 assessments. ETHOS achieved an AUC of 0.935 compared with 0.898 for Mix6 (difference 0.037, 95\% CI 0.025 to 0.049). Average precision was 0.548 and 0.410, respectively.

Overall, ETHOS achieved higher AUCs than Mix6 on 10 of 11 emergency, inpatient and post-discharge tasks among returning patients. The mean AUC difference across all 11 tasks was 0.011, and the paired 95\% CI excluded zero in favor of ETHOS for seven tasks (Supplementary Table~2).

For all-cause readmission or death within 30 days, AUCs for ETHOS and Mix6 were 0.829 and 0.824 among returning patients, 0.843 and 0.823 among held-out patients and 0.780 and 0.781 at CDH (Supplementary Table~2).

Across all 43 tasks, paired 95\% CIs favored ETHOS in 19 comparisons, favored Mix6 in five and included zero in 19 among returning patients (Fig.~2). The corresponding counts were 13, 0 and 30 among held-out patients and 12, 12 and 19 at CDH.

\subsection*{Calibration across clinical tasks}

For four of eight outcomes, the mean absolute difference between ETHOS risk estimates and observed event rates across risk deciles and cohorts was below 2 percentage points (Supplementary Fig.~4). For the ED critical outcome and in-hospital mortality, the differences were 0.29 and 0.44 percentage points for ETHOS and 0.42 and 0.47 for Mix6, respectively (Fig.~3). For ETHOS, the differences were 1.48 points for ICU mortality and 1.92 for hospital admission from the ED. For ICU mortality, the gap was smaller for ETHOS than for Mix6 in each cohort. Both models had their largest discrepancies for the one-year office composite (19.14 and 15.16 points, respectively).

\panel{\includegraphics[width=\linewidth,height=0.64\textheight,keepaspectratio]{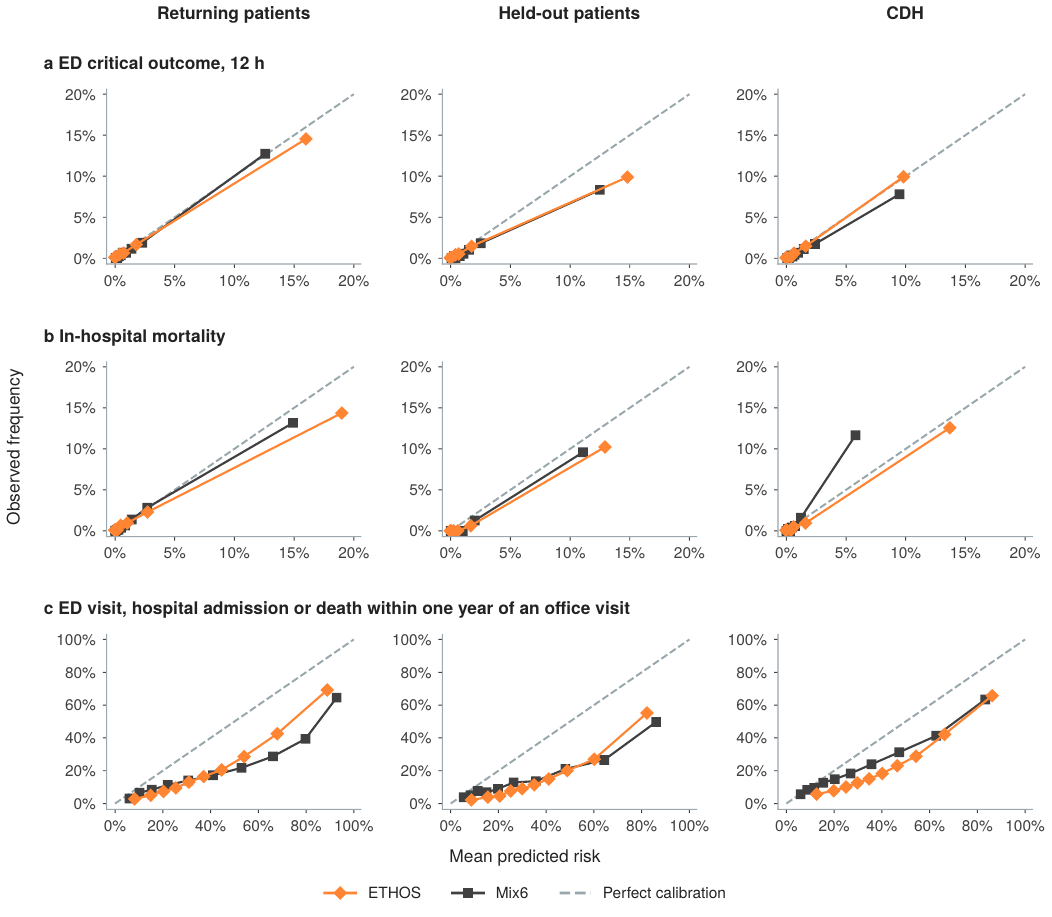}}{\textbf{Fig. 3. Calibration of ETHOS and Mix6 for three acute care outcomes.}
Supplementary Fig.~4 reports mean absolute gaps for all eight tasks with decile estimates. Points show mean predicted risk and observed frequency for each model's risk deciles, averaged across study starts. Points below the dashed line indicate overprediction. The axes extend to 20\% in \textbf{a} and \textbf{b} and 100\% in \textbf{c}.}

Among returning patients, 1,157 of 30,000 visits were followed by the office composite within 30 days and 6,454 within one year. At 30 days, ETHOS predicted 5.5\% and Mix6 predicted 4.0\%, compared with 3.9\% observed. At one year, the respective predictions were 39.2\% and 41.7\%, compared with 21.5\% observed. The one-year Brier score was lower for ETHOS (0.165 versus 0.195). Among held-out patients, ETHOS had a higher AUC but also a higher Brier score than Mix6 at one year (0.158 versus 0.156). Mean predicted risks were 36.7\% and 32.0\%, respectively, compared with an observed event rate of 15.6\%. At CDH, both overestimated risk (41.5\% and 31.8\% against 22.9\% observed, Supplementary Fig.~4 and Supplementary Table 3).

All ETHOS risk estimates were computed directly as raw empirical frequencies from simulated trajectories without task-specific fitting or post-hoc recalibration. Despite systematic overestimation at one year, logistic calibration slopes for ETHOS remained close to unity for the one-year office composite across all three cohorts (0.93 in returning patients, 0.98 in held-out patients and 0.92 at CDH, compared with 0.68, 0.66 and 0.74 for Mix6; Supplementary Table 3), indicating that miscalibration primarily reflected a uniform shift in baseline risk rather than distorted relative risk scaling.

Among returning patients, a mean of 3.2\% of simulated trajectories remained unresolved for the one-year office composite. Counting these trajectories as event-free reduced the mean ETHOS estimate from 39.2\% to 37.5\%, still well above the observed 21.5\%. The proportion unresolved was less than 0.1\% for the ED critical outcome, 7.7\% for in-hospital mortality and 16.8\% for ICU mortality (Supplementary Table~3).

\subsection*{Comparison with MGB-Epic risk scores}

Among returning patients, 28,084 of 30,000 discharge assessments (93.6\%) had all three scores. These assessments represented 26,102 patients and included 4,560 instances of unplanned readmission or death within 30 days. Mean AUCs were 0.810 for ETHOS, 0.808 for Mix6 and 0.741 for MGB-Epic (ETHOS minus \mbox{MGB-Epic} 0.069, 95\% CI 0.063 to 0.076). Excluding 875 scores filed after discharge gave similar estimates (Fig.~4a).

Both models also achieved higher AUCs than MGB-Epic among held-out patients and at CDH (Fig.~4a). The largest difference occurred among held-out patients. Across 4,264 matched assessments, AUCs were 0.822 for ETHOS, 0.814 for Mix6 and 0.713 for MGB-Epic (ETHOS minus MGB-Epic 0.109, 95\% CI 0.075 to 0.141).

An MGB-Epic registry update was available within 24 hours for 1,757 of 30,000 office visits (5.9\%) among returning patients. The median delay was 3.4 hours. Extending the match to 7 or 30 days increased coverage to 2,775 or 5,416 entries. These later scores could reflect events after the original prediction (Supplementary Table 7).

In a separate sample from January--March 2025, the MGB-Epic readmission AUC was 0.699 at the first eligible filing and 0.752 at a randomly selected filing per patient. AUCs for the one-year composite were similar under both sampling rules (Fig.~4b and Supplementary Note~2).

\panel{\includegraphics[width=\linewidth,height=0.56\textheight,keepaspectratio]{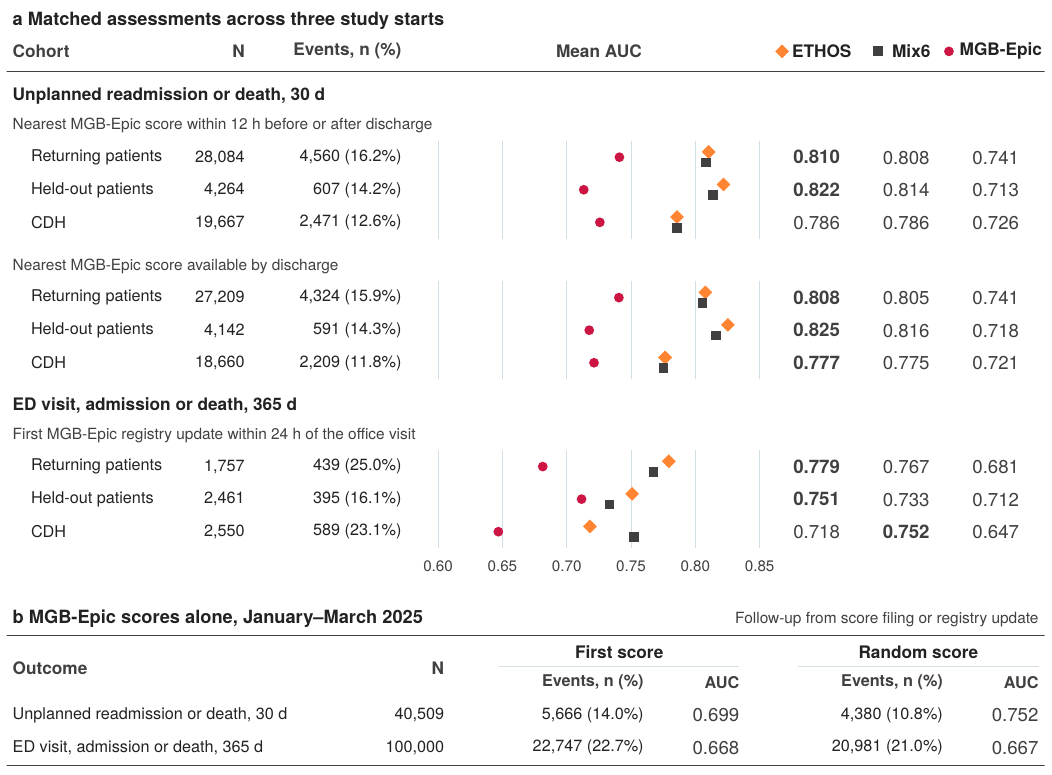}}{\textbf{Fig. 4. Discrimination of MGB-Epic risk scores in matched assessments and a separate patient sample.}
\textbf{a}, Bold marks the highest displayed AUC in each row regardless of statistical significance. Ties are unmarked. N counts entries with all three scores, including repeats across starts. Event percentages use all N entries, whereas mean AUCs weight starts equally. The second comparison excluded scores filed after discharge. Office outcomes began at visit start, so the registry update could follow an early event.
\textbf{b}, N counts patients. Follow-up began when the score was recorded. Each analysis used one eligible score per patient per outcome. Sampling and follow-up differed from panel a, precluding direct comparisons across panels (Supplementary Note 2).}
\subsection*{Dynamic risk estimation after office visits}

In a sample of 100,000 office visits, 89.7\% of the 113,537 laboratory components reported after visit start were available in the record within 24 hours (Supplementary Fig.~2).

We compared risk estimates at visit start and 24 hours later for the same visits. We could match visits at all three study starts among held-out patients and at CDH, but only in January among returning patients.

For the 30-day office composite, we matched 29,638 entries from 11,455 held-out patients. The AUC increased from 0.793 to 0.837 for ETHOS (change 0.044, 95\% CI 0.023 to 0.064) and from 0.778 to 0.822 for Mix6 (change 0.043, 95\% CI 0.026 to 0.062). Shifting follow-up by one day changed the outcome for 122 entries, reducing the number of positive entries from 806 to 724.

\panel{\includegraphics[width=\linewidth,height=0.53\textheight,keepaspectratio]{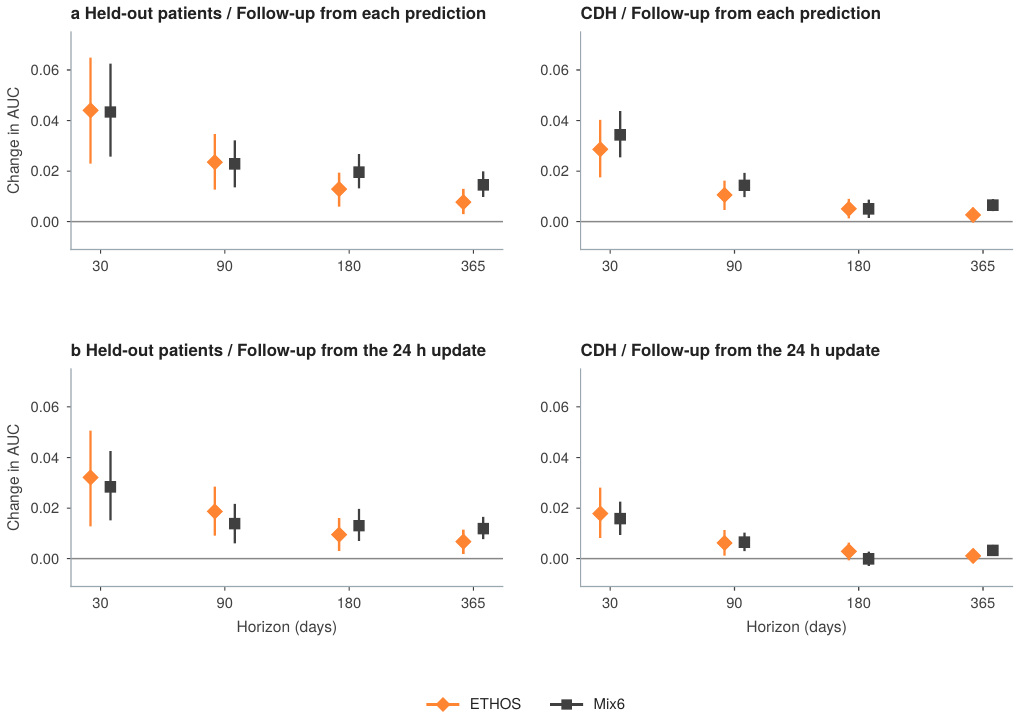}}{\textbf{Fig. 5. Change in discrimination over the first day of an office visit.}
Each point compares the same visits at 24 hours and visit start for the office composite. Lines show 95\% patient bootstrap intervals.
\textbf{a}, Each score predicts events over the listed horizon from its own prediction time.
\textbf{b}, Both scores predict events over the window beginning 24 hours after visit start. Positive values indicate higher AUC for the updated prediction. We show cohorts with matched visits at all three starts. Among returning patients, the independently sampled February and April updates corresponded to visits that began the previous day.}

When we evaluated both predictions over the same 30 days beginning at the update, the AUC increased by 0.032 for ETHOS (95\% CI 0.013 to 0.050) and 0.028 for Mix6 (95\% CI 0.016 to 0.042). Among 27,629 matched CDH entries, the increases were 0.018 and 0.016, respectively. At one year, the increases were smaller (Fig.~5). With a common follow-up window, ETHOS AUCs increased for all 16 office tasks in each cohort. The 95\% CI excluded zero in 32 of 48 comparisons (Supplementary Table~4).

\needspace{5\baselineskip}
For the 30-day composite outcome among held-out patients, the mean risk estimated by ETHOS increased by 4.3 percentage points among visits followed by an event in the updated window and 0.3 points among other visits. The corresponding changes for Mix6 were $+1.1$ and $-0.3$ points.

We used ETHOS-ARES \citep{Renc_2025} to trace changes in one-year risk as individual findings entered the record. In 20 office visits selected for large changes in risk over 24 hours, we obtained 1,053 successive estimates of the risk of an ED visit, urgent or emergency admission, or death. Risk increased in 19 visits and decreased in one (Supplementary Fig.~3).

\subsection*{Clinical history and subgroup performance}

Among returning patients, the input of up to 2,048 tokens covered a median of 1,384 days at office visit start, 44 days at hospital discharge and 3.1 days at ICU discharge (Supplementary Table~6). At ICU discharge, 90.4\% of prompts omitted earlier tokens. ETHOS achieved an AUC of 0.924 for ICU readmission compared with 0.895 for Mix6 (difference 0.029, 95\% CI 0.022 to 0.036, Supplementary Table~2a).

In all three cohorts, ETHOS overestimated one-year office composite risk most in patients with fewer than 512 input tokens. The mean ratios of predicted to observed risk were 2.97 among returning patients, 3.52 among held-out patients and 2.92 at CDH, compared with 1.65, 1.95 and 1.43, respectively, for histories reaching the 2,048-token limit. Among returning patients with fewer than 512 tokens, ETHOS had a higher AUC than Mix6 (0.748 versus 0.703) despite greater overestimation (ratios of 2.97 versus 1.57).

For the one-year office composite, ETHOS had a higher AUC than Mix6 in each of six age groups in all three cohorts, although the paired confidence intervals included zero in every age group at CDH (Supplementary Fig.~\hyperref[supp:subgroup-figure]{5} and Supplementary Tables~5a--c).

\subsection*{Agreement between simulated and recorded diagnoses}

Patients with similar risks of returning for care may do so for very different reasons. In an exploratory analysis, we therefore revisited the same trajectories generated for risk prediction to examine whether they also anticipated the nature of subsequent encounters, without additional model training or simulation.

Among 1,910 returning patients with evaluable ED visits within 90 days of the 24-hour office visit update, we applied the NYU ED algorithm to simulated and recorded diagnoses. Within strata of predicted risk of an ED visit or death, we compared the upper and lower quartiles of simulated NYU weights for ED care needed. Mean predicted risk was approximately 30\% in both groups (467 patients each). The mean NYU weight for ED care needed in recorded visits was nearly twice as high in the upper quartile as in the lower quartile (35.3\% versus 18.2\%, difference 17.1 percentage points, 95\% CI 12.5 to 21.3). Across all 1,910 patients, simulated and recorded weights were associated after adjustment for 45 comparisons ($P=0.009$). We observed similar separation among held-out patients and at CDH.

At hospital discharge, we examined whether simulated readmissions anticipated the diagnoses associated with subsequent unplanned readmissions. Among 2,934 evaluable returning patients, the five most frequent simulated diagnoses included the exact primary diagnosis recorded at readmission in 31.4\% of patients, compared with 20.0\% using the five most recent distinct diagnoses from the patient's entire available history. Even when the recorded diagnosis had never appeared in the patient's history, ETHOS anticipated it among its five most frequent simulated diagnoses in 15.8\% of cases. Additional comparisons and sensitivity analyses are presented in Supplementary Note~3.

In a separate analysis, given the patient history immediately before coding, ETHOS ranked the recorded diagnosis-related group (DRG) among its five most likely codes out of 795 candidates in 79.9\% of predictions in both the returning and held-out cohorts and in 86.8\% at CDH (Supplementary Note~4 and Supplementary Table~6).

\FloatBarrier
\pdfbookmark[1]{Discussion}{03_Discussion}
\section*{Discussion}

In this study, we used a single ETHOS model to estimate risk across 43 acute care tasks without task-specific fine-tuning. Compared with Mix6, a strong tabular baseline trained separately for each task, ETHOS showed its most consistent advantage in predicting one-year outcomes after office visits among returning and held-out patients. At shorter horizons and at CDH, relative performance varied by outcome.

At discharge, the estimated probability of readmission may help a physician decide whom to follow closely, but it offers little guidance on what to address at follow-up. We found that the same trajectories generated to estimate this probability also provided information about the diagnoses associated with readmission. ETHOS anticipated some diagnoses even when the code had not appeared in the patient's available history, although the underlying condition may already have been present.

Consider two patients with similar readmission risks. Simulated readmissions may frequently involve heart failure for one patient and respiratory infections for the other. This information could help physicians tailor discharge counseling and decide which symptoms to reassess. Similarly, following an office visit, the distribution of diagnoses in simulated ED visits could help identify patients for whom earlier outpatient contact warrants investigation. A prospective study could examine whether providing summaries of simulated events alongside risk estimates affects follow-up decisions.

In our previous work, we illustrated how a patient's risk evolved during hospitalization \citep{Renc_2025}. Here, we used ETHOS-ARES to follow changes in risk as individual findings from an office visit entered the record (Supplementary Fig.~3). An ED visit on the first day, for example, counts as an outcome at visit start but becomes part of the patient's history at the update. For the 30-day composite, comparing the two predictions over the same follow-up period reduced the apparent gain in discrimination for both models. Even with identical follow-up windows, ETHOS discrimination improved across all office tasks, although the magnitude and precision of the improvement varied.

The choice of comparator influenced the apparent benefit of ETHOS. For unplanned readmission or death, both ETHOS and Mix6 discriminated better than MGB-Epic in all three cohorts, even when we restricted the comparison to scores available by discharge. The difference between ETHOS and Mix6 was considerably smaller. For office visits, few patients had a registry update within 24 hours, and the update could incorporate information recorded after the initial predictions. Before replacing an existing score, we would need to compare predictions at the intended decision time and evaluate the consequences of acting on them \citep{Wong_2021}.

Clinical notes and images may contain information about a patient's prognosis that is absent from structured records. For example, a discharge note may describe concerns about a patient's ability to manage at home. In a separate study at MGB, \citet{Zhang_2026_APOLLO} trained APOLLO on records from approximately 5.37 million patients spanning 28 modalities, including clinical notes and images. They reported an AUC of 0.670 for 30-day readmission. Using structured records from 3.36 million patients, ETHOS achieved AUCs of 0.780 to 0.843 across the three cohorts for all-cause readmission or death within 30 days (Supplementary Table~2). Differences in patient selection, evaluation design and outcome definitions preclude a direct comparison. An important next step is to measure what each modality adds by evaluating ETHOS with and without it in the same patients, at the same prediction times and with identical outcomes.

We envision the primary application of ETHOS in the care of returning patients at MGB sites represented in training. For most office tasks, discrimination declined more for ETHOS than for Mix6 at CDH relative to returning patients, whereas the reverse was true for hospital admission from the ED. Differences in case mix, referral patterns, documentation and care practices could contribute to this variation. Patients at CDH more often lived in ZIP codes with lower median household incomes (Supplementary Table~1c). This measure describes neighborhoods, and we could not determine whether socioeconomic differences contributed to the observed variation in performance. These findings support local validation for each intended use, even within the same health system.

Calibration is critical whenever a fixed risk threshold governs eligibility for a clinical intervention \citep{VanCalster_2019}. In this study, we intentionally evaluated ETHOS using raw, uncalibrated empirical probabilities taken directly from simulated trajectories to isolate the out-of-the-box behavior of a single zero-shot model across 43 tasks. Even without recalibration, raw ETHOS estimates closely tracked observed event rates for several acute care outcomes. At one year after office visits, however, raw ETHOS probabilities substantially overestimated absolute risk across all three cohorts, so applying an unadjusted threshold would over-identify patients for intervention. ETHOS maintained calibration slopes near 1.0 across office visit tasks in all cohorts (0.86 to 1.20; Supplementary Table 3), demonstrating that the discrepancy is largely a calibration-in-the-large offset rather than a breakdown in risk ordering or spread. In clinical deployment—where a health system operationalizes a specific endpoint and decision threshold—raw trajectory frequencies can be readily mapped to local event rates using lightweight post-hoc recalibration (such as a two-parameter logistic update fitted on a small local validation sample, which also corrects slope shrinkage observed in external-site readmissions at CDH) without retraining the foundation model or regenerating trajectories. Evaluating the stability of such local recalibration prospectively will be an important component of live deployment.

An important consideration in modeling longitudinal EHRs is that patients may receive care outside MGB that is not documented in the available records. ETHOS explicitly models the intervals between successive recorded events, allowing it to learn patterns of healthcare utilization, including prolonged gaps and subsequent returns to care. For example, a patient may regularly attend specialist appointments at MGB while receiving primary care elsewhere. Although these patterns may carry prognostic information, a gap in the record cannot reliably distinguish an absence of care from care received elsewhere. Incomplete outcome ascertainment may therefore contribute to overestimation, particularly over longer follow-up periods. Linkage with other healthcare systems and insurance claims could improve both the information available at prediction and the ascertainment of subsequent outcomes \citep{Riley_2024,Finlayson_2021}.

We assessed diagnosis agreement only among patients who returned for care and had evaluable codes. Among returning patients, 23.2\% of unplanned readmissions with an identifiable encounter end lacked a marked primary code. Excluded patients had higher predicted risks of readmission or death, so agreement may differ in the broader readmitted population (Supplementary Note~3). We did not estimate diagnosis-specific risks for all patients at discharge or compare ETHOS with a model trained for that purpose. The NYU categories describe diagnoses and cannot establish whether an individual ED visit was preventable. We examined several settings before selecting the ED analysis. Independent temporal validation is needed to establish whether these associations persist.

For each clinical event, we selected a timestamp that reflects when the information would become available to a prediction system integrated into the EHR. Some endpoints required completed encounters, and local coding practices influenced the classification of unplanned admissions. Few events limited the precision of estimates for some outcomes and subgroups, and comparisons across tasks were correlated.

We envision individual health care systems training ETHOS on their own longitudinal records and periodically updating the model as medications, procedures and care pathways change. An important question for generalizability is whether other institutions can achieve comparable performance using local data. Smaller health systems with fewer patients may benefit from models trained at larger institutions. Our evaluation at CDH partially addressed this question, although CDH belongs to MGB and its patients could also receive care at other MGB sites.

A natural next step is a prospective silent trial in the live EHR to assess whether predictions are reliable, well calibrated and available when clinicians need them. Interventional studies would then be needed to determine whether access to these predictions improves clinical decisions and patient outcomes. Our analyses of diagnoses illustrate a broader opportunity for generative models. The same patient trajectories simulated to estimate risk can be revisited to address clinical questions that were not anticipated at the time of prediction.

\pdfbookmark[1]{Methods}{04_Methods}
\section*{Methods}

\subsection*{Study design and governance}

We conducted a retrospective study of structured EHRs at MGB. ETHOS is intended to help clinicians reassess acute care risk as new information becomes available. The institutional review board approved the study and waived informed consent. No study prediction was displayed to clinicians or used to direct care. We replayed the records in chronological order to emulate silent deployment, with training ending on 31 December 2024 and evaluation beginning in 2025.

\brief{Data partitions.} We withheld records from Cooley Dickinson Hospital (CDH) and assigned patients outside CDH to mutually exclusive training, validation, and test partitions using random seed 1. We defined returning patients as those assigned to the training partition and evaluated after the cutoff. This designation required neither a pre-cutoff visit nor inclusion in training. Held-out patients were assigned to the test partition and excluded from training. CDH was a site-level holdout. Patients treated at CDH could therefore have records at other MGB sites. We analyzed the three cohorts separately. Supplementary Table 1 distinguishes the training population from post-cutoff study entries.

\brief{Prediction times and sampling.} We selected the first eligible prediction per patient on or after 1 January, 1 February and 1 April 2025 in three separate studies. We sorted by prediction time and patient identifier, retaining up to 10,000 patients for each task and cohort in each study. Accrual could extend beyond the starting month. Patients could contribute to more than one task or study and could contribute the same encounter at multiple starts. We reconstructed these samples from the union of selected patient--time pairs and verified that the three samples together recovered the entire export. We matched ETHOS and Mix6 on patient and exact prediction time, required label agreement and did not replace patients with missing scores.

\brief{Timing of clinical information.} We selected timestamps to approximate when information became available in the EHR and restricted model inputs to records timestamped at or before prediction. For laboratory measurements, we used the recorded result time. We did not substitute the order or specimen collection time when the result time was missing. For encounter diagnoses, we used audit timestamps for diagnosis entry and role assignment rather than the encounter date. For some events, including diagnosis-related groups (DRGs), we used the end of the period summarized by the record (Supplementary Note~1). We did not reconstruct when individual records reached the live EHR.

\brief{Outcome ascertainment.} We derived binary labels from timestamps, encounter identifiers and death records with the ETHOS adaptation of ACES. We excluded patients who had died at or before the prediction time. For fixed prediction horizons, we excluded events at the prediction time and included events at the end of the follow-up window. The evaluation calendar for fixed windows ended on 24 September 2026, before the October extraction. We did not require a minimum duration of prior history or subsequent contact. For eligible follow-up windows, we assigned a negative label if no qualifying event was recorded. Encounter-bounded tasks required the episode links specified below. We distinguished negative observed labels from simulated trajectories for which the outcome could not be determined.

\subsection*{Clinical tasks}

\brief{Office visits.} We included in-person office visits. Telephone, telemedicine and other outpatient encounters, hospital outpatient services, observation and emergency department (ED) visits could appear in the history but did not serve as office index events. We estimated risk at visit start and 24 hours later. At each time we evaluated four outcomes over 30, 90, 180 and 365 days. The outcomes were an ED visit, hospital admission, either of these events, and an ED visit or unplanned admission. We used ED registration to identify ED visits. All four composite outcomes included death. Unplanned admissions had emergency or urgent admission status. We retained urgent admissions for childbirth under this definition. For the updated predictions, follow-up began at 24 hours. Patients alive at the update remained eligible regardless of events during the first day.

\brief{Hospital and intensive care.} At live hospital discharge, we predicted any or unplanned readmission to a different hospitalization, or death, within 30 or 90 days. At hospital admission we predicted death by matched discharge and, separately, subsequent intensive care unit (ICU) admission before discharge or death by discharge. Both tasks required a later discharge. We excluded prior or simultaneous ICU admission in the same hospitalization from the ICU-admission task. A valid ICU stay required a matched, strictly later ICU discharge. At ICU admission the outcome was death by ICU discharge. At the first valid ICU discharge strictly inside the hospitalization, we predicted a subsequent valid ICU admission in that hospitalization before discharge and before death. We excluded simultaneous readmissions. Death before or at a subsequent ICU admission counted as negative for ICU readmission.

\brief{Emergency care.} We predicted linked inpatient admission strictly after ED arrival and excluded inconsistent links. Death alone did not qualify. We defined the ED critical outcome as ICU admission in the same hospitalization or death within 12 hours of ED arrival, bounded by hospital discharge if present, otherwise by ED discharge if present. We excluded existing or simultaneous ICU stays in the linked hospitalization. At live ED discharge without a linked inpatient admission we predicted ED re-presentation (a new ED encounter) or death within 72 hours.

\subsection*{Learning and sampling patient timelines}

\brief{Representation.} We used MEDS-Extract and MEDS-Transforms to convert structured records from 2000 onward to the Medical Event Data Standard (MEDS) described by \citet{McDermott_2026_MEDS} and \citet{Arnrich_2024}. We removed dated clinical events before age 18, retained birth and undated information, restricted medications to administrations and placed date-only observations after precisely timed events that day. We retained training timelines with at least 50 tokens. Vocabulary, numeric quantiles and interval durations were estimated using training data only. Supplementary Note 1 describes the 8,387-token vocabulary.

\brief{Model and input.} ETHOS is a 98-million-parameter decoder-only transformer trained to predict successive timeline tokens \citep{Renc_2024,Renc_2025}. We selected checkpoint \texttt{0330dcad} from among those with the lowest validation losses during training and used it with an 8,192-token context and fixed parameters across all tasks. The input contained up to 2,048 tokens, including ten static context tokens and any intervals appended for delayed predictions. We retained the most recent timeline tokens. For returning patients, we measured the span from the earliest available and the earliest retained timeline token to prediction, including gaps. Truncation meant that at least one earlier token had been discarded, even if its timestamp was retained elsewhere.

\brief{Simulation length.} We limited each simulated future to 4,096 tokens to balance computational cost and simulated follow-up duration. Because the frequency of recorded events varies across care settings, the same number of tokens can span months of outpatient care but only a few days of intensive care. A simulation could therefore reach the generation limit before the end of the prediction window or hospital stay.

\brief{Estimating risk.} We simulated patient trajectories at a sampling temperature of 1.0 and converted generated interval tokens to elapsed time using their training means. A single trajectory could inform multiple outcomes. For each outcome, we classified a trajectory as positive if the event occurred within the specified window, negative if the window or relevant encounter ended without the event, and unresolved if generation terminated before outcome ascertainment or the endpoint was ambiguous. We used up to 256 simulated futures per assessment from the 16 December 2026 analysis snapshot. We estimated the probability of each event conditional on resolution of that outcome in the simulation. For $P$ positive and $N$ negative trajectories, the estimate was $P/(P+N)$ when $P+N>0$ and missing otherwise. The denominator could vary across outcomes and horizons for the same patient. For example, a simulated ED visit on day 10 established a positive outcome at both 30 and 90 days. A trajectory ending on day 45 without an ED visit or death established a negative outcome at 30 days but left the 90-day outcome unresolved.

In a sensitivity analysis, we treated unresolved trajectories as event-free by dividing $P$ by the total number of simulated trajectories. We summarized the unresolved fraction within each assessment before averaging across assessments and study starts.

\subsection*{Comparators}

\brief{Tabular models.} MEDS-Tab AutoML summarized the history into counts, numeric summaries over look-back windows and static features \citep{McDermott_2026_MEDS,Oufattole_2024}. We compared logistic regression, random forests, XGBoost, LightGBM, MEDSBoost and MEDSBoost Mix6 (Mix6) where available. Mix6 is an ensemble of six MEDSBoost models fitted separately for each task. Its prediction is the arithmetic mean of their predicted probabilities \citep{McDermott_2026_MEDSTAB_Software}. The validation export contained 235 task--model combinations, with five candidates on 23 tasks and six on 20. We selected Mix6 because it had the highest validation AUC on the most tasks and chose its learning rate separately for each task. We retained Mix6 for the seven tasks on which MEDSBoost had the highest validation AUC. We used a random 10\% of eligible training prediction times for the office tasks and all eligible times for other settings. Individuals could contribute more than once during fitting. Pre-cutoff events established positive training labels. An event-free window could be negative if it ended before 2025, irrespective of last contact. We excluded unresolved event-free training windows extending beyond that cutoff. We used the fitted models without further tuning in the three study cohorts. To make use of the most recent clinical data, we chose to retain positive MEDS-Tab training and validation examples whenever the outcome was observed before the cutoff, while requiring the full prediction horizon to elapse before assigning a negative label. This choice may enrich the training population for positive outcomes and affect calibration, particularly at longer horizons. This trade-off arises because conventional fixed-horizon binary classifiers require explicit outcome labels. ETHOS, trained through next-token prediction, can incorporate recent clinical observations without this outcome-dependent selection.

\brief{MGB-Epic risk scores.} MGB adopted two Epic risk models and adapted them to its patient population. We refer to the resulting scores for unplanned readmission and for hospital admission or an ED visit as MGB-Epic scores. We converted Epic timestamps from UTC to US Eastern time and verified the observed label at each matched patient and prediction time. For readmission we matched the hospitalization ending at discharge, favoring the longest stay and then encounter identifier in ties. We selected the nearest same-stay filing within 12 hours on either side of discharge, favoring the earlier filing at equal distances and the lowest simultaneous score. In a secondary analysis, we excluded scores recorded after discharge without substituting an earlier score.

For office visits we used the first numeric registry update at or after visit start within 24 hours, extending to 7 or 30 days in sensitivity analyses. Conflicting values at that instant counted as missing. The principal comparison retained the original window even when the filing followed the decision or an early event. We separately compared the 24-hour study scores with the MGB-Epic score available by that time, using outcomes starting at the update. We required all three models on the same assessments. The separate registry-based analysis in Supplementary Note 2 began at score filing.

\subsection*{Statistical analysis}

\brief{Estimand.} For each task and patient cohort, we computed a metric $M$ within each start-date sample and reported $(M_{\mathrm{Jan}}+M_{\mathrm{Feb}}+M_{\mathrm{Apr}})/3$. Each study contributed equally, irrespective of sample size. We calculated differences before rounding. For a descriptive summary in returning patients, we averaged the AUC differences (ETHOS minus Mix6) across all 11 tasks outside the office setting, giving each task equal weight. Counts sum study entries unless described as distinct. For distinct binary assessments we counted each patient, time, task and cohort once. Patients and simulations can recur across tasks. We compared models on the same scored entries within each start. When matched visits were available only in January, we reported estimates for that study alone.

\brief{Discrimination and calibration.} In calculating the AUC, we assigned a weight of one-half to ties between patients with and without the outcome. Average precision summed increments in recall times precision at each distinct score threshold. We calculated observed frequencies, mean predicted risks, their ratios, and Brier scores (mean squared error). For calibration slopes, we fitted logistic regression with an intercept to the outcome against predicted log odds after bounding probabilities to $[1/256,255/256]$ for both models. This bound applied only to the slope. We formed model-specific deciles within each study, allocating tied scores proportionally at boundaries, then averaged corresponding decile means across starts.

\brief{Calibration by risk decile.} For the eight tasks with decile estimates, we took the absolute difference between the averaged predicted risk and observed frequency in each decile. We averaged these gaps equally over deciles and then cohorts. For Figure~3, we selected post hoc the two tasks with the smallest mean absolute gaps for ETHOS and the task with the largest gap for both models. Supplementary Fig.~4 reports all eight tasks.

\brief{Uncertainty.} For each comparison, we sampled patients with replacement from the combined set of unique patients across studies. A selected patient retained all entries across dates with the same multiplicity for each score and time. We recomputed within-study AUCs and their paired differences, then averaged across starts in each replicate. We used percentile 95\% confidence intervals from 2,000 replicates for model comparisons, 1,000 for visit updates and 500 for subgroups. Replicates with an undefined AUC at any required start were omitted. Intervals condition on the fitted models, saved simulations and selected dates. We made no adjustment for multiple comparisons except for the NYU association tests described below. Counts of intervals excluding zero are descriptive.

\brief{Within-visit changes.} Within each study, we independently selected assessments at each time point, matched them by patient exactly 24 hours apart, and required both scores at both times. We subtracted the initial AUC from the updated AUC, first using each score's own window and then using the updated outcome for both. We calculated individual risk changes separately for patients with and without an event in the updated window. In the separate ETHOS-ARES series, we extended each prompt in record order and simulated new trajectories after each addition \citep{Renc_2025}. The 20 visits had been selected for large changes in one-year risk of an ED visit, unplanned admission or death. These examples were excluded from estimates of the frequency of such changes.

\brief{Subgroups.} We considered age in completed years at each office visit (18--39, 40--54, 55--64, 65--74, 75--84 and 85 or older), recorded sex, the combined race and ethnicity field, residential ZIP-code median income deciles from training and input length. We used the static sex field, the most recent known race or ethnicity and income at or before prediction, and retained unknown values separately. For the 30-day and one-year office composites, subgroup AUCs required at least ten events and ten non-events per study. We compared models within each subgroup and did not test for interactions.

\brief{Diagnoses in simulated trajectories.} In exploratory analyses, we reused the trajectories generated at office visit start, 24 hours later and at hospital discharge. We examined ED visits within 30 and 90 days of visit start and within 90 days of the update. We selected the 90-day analysis at 24 hours after examining results across these windows and all three cohorts. We examined unplanned readmissions within 30 days of discharge. For each task we retained the earliest assessment per patient with a positive outcome and required an observed qualifying encounter and a marked primary diagnosis in both observed and simulated encounters. We linked ED visits to inpatient admissions using the same 12-hour transfer window for recorded and simulated visits. For readmission, we compared the five most frequent simulated ICD-10-CM codes with the five most recent distinct codes and the five most frequent codes in the recent and full discharge histories. We also constructed retrospective rankings from diagnoses recorded at readmission in other returning patients. We resampled patients 5,000 times, keeping predictions from all methods together for each patient, to obtain percentile intervals. We also permuted observed codes within study start and predicted risk decile. We applied the NYU ED algorithm to primary diagnoses from ED visits and compared observed category weights across quartiles of simulated weights \citep{Billings_2000,Johnston_2017}. For each bootstrap sample we reconstructed risk deciles and quartiles within study start. We applied a Bonferroni correction to the 45 NYU association tests across five categories, three windows and three cohorts. Supplementary Note~3 describes encounter selection, statistical comparisons and sensitivity analyses.

\brief{Diagnosis-related groups (DRGs).} The input ended immediately before the recorded code, even when tokens shared a timestamp. We normalized the next-token probabilities across 795 DRG candidates and ranked them. We report the proportion of distinct target positions with the observed code among the top one, three, five or ten candidates. We counted separate target positions at the same patient and timestamp separately. This descriptive analysis used the union of targets once each.

\section*{Data availability}

The MGB patient-level data contain protected health information (PHI) and cannot be publicly released. The ETHOS model weights also cannot be publicly released because they were trained on these protected records. Qualified researchers may request access to MGB data through institutional governance, including the \href{https://rc.partners.org/research-apps-services/identify-subjects-request-data}{Mass General Brigham Research Patient Data Registry}, subject to institutional approval, an approved institutional review board protocol and a data use agreement. Aggregate performance estimates and figure data accompany the Supplementary Information.

\section*{Code availability}

The ETHOS framework, including an example using MIMIC-IV, is available at \url{https://github.com/ipolharvard/ethos-ares}. Institutional restrictions preclude public release of the MGB-specific implementation, patient records and model weights trained on those records.

\section*{Acknowledgments}

We thank Yelena Z. Sulkin and the MGB Research Data team for their assistance in understanding the data and their prompt responses to our inquiries, as well as the Digital CDS team and all of MGB Digital for their support. We thank Cindy Zhang and Alejandro Muñoz del Río of Epic for helpful discussions and guidance on navigating Epic’s risk scoring environment.

\clearpage\pdfbookmark[1]{References}{references}\begingroup\small\setlength{\parskip}{0pt}\setlength{\bibsep}{4pt}
\endgroup
\clearpage
\pdfbookmark[1]{Supplementary Information}{05_Supplement}
\section*{Supplementary Information}
\subsection*{Contents}
\begingroup
\small
\setlength{\parskip}{2pt}
\makeatletter
\@starttoc{toc}
\makeatother
\endgroup
\clearpage
\subsection*{Supplementary Note 1. From structured records to model inputs}\addcontentsline{toc}{subsection}{Supplementary Note 1 and Fig. 1. From structured records to model inputs}

MEDS records contain a patient identifier, timestamp, code and optional numeric or text values (\citealp{McDermott_2026_MEDS}; \citealp{Arnrich_2024}). Source events covered demographics, diagnoses, procedures, medications, measurements and encounters. We used MEDS-Extract 0.7.0, MEDS-Transforms 0.7.1 and the MGB tokenization configuration. Infusion-rate records and start and stop markers were removed. Vocabulary statistics were frozen before transformation of the evaluation partitions.

\medskip
\noindent\includegraphics[width=\linewidth]{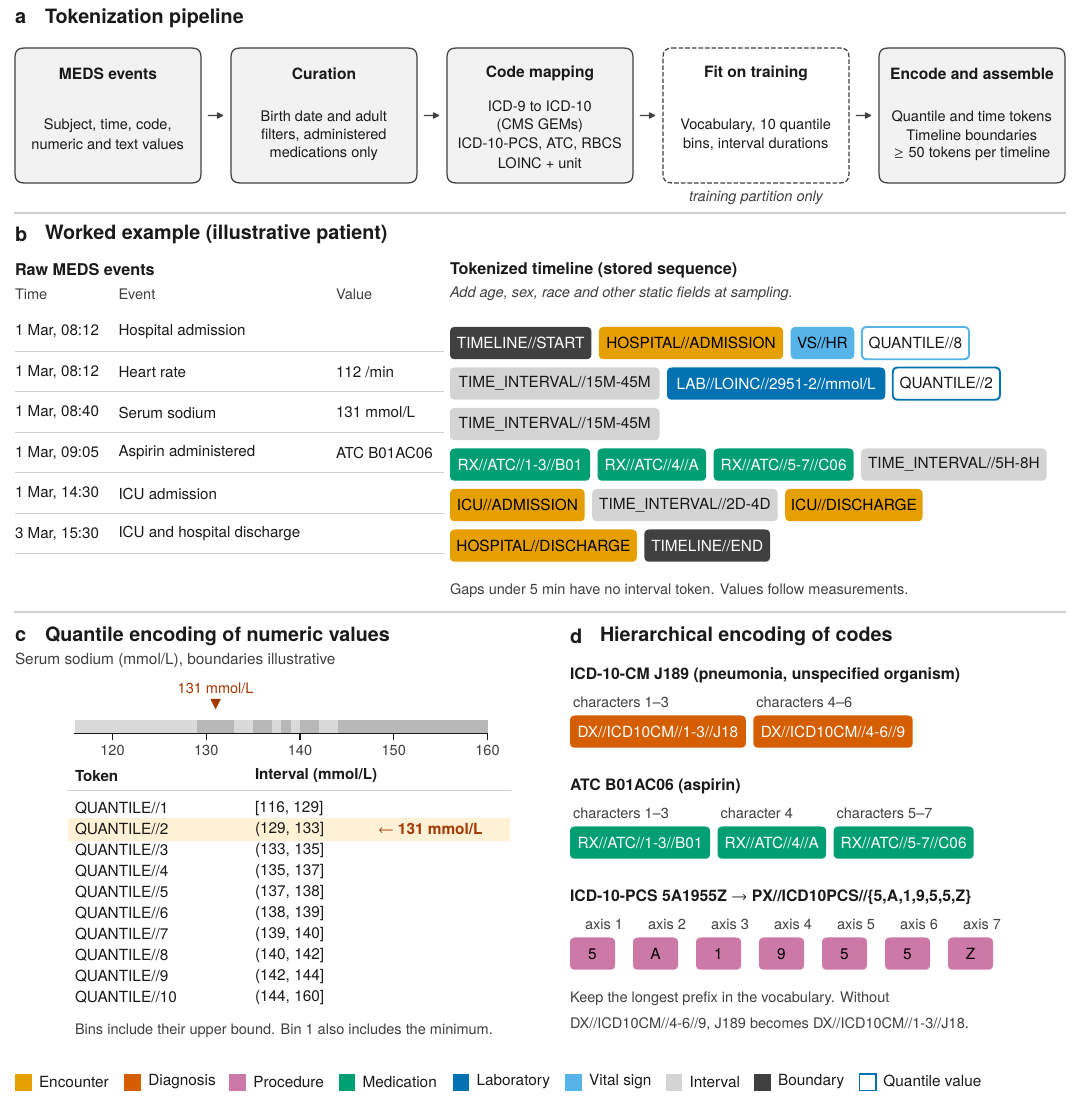}\par
\smallskip
{\small\textbf{Supplementary Fig. 1. Representing patient histories.} The pipeline estimates statistics in the training partition. The worked history illustrates the order of interval, clinical and value tokens. Quantile boundaries in the illustration are examples. The static prefix is added at sampling.\par}

\clearpage
\subsection*{Clinical codes, time and laboratory results}\addcontentsline{toc}{subsection}{Supplementary Fig. 2. Clinical codes, time and laboratory results}

ICD-10-CM diagnoses were divided into character positions 1--3, 4--6 and 7. We converted ICD-9-CM codes with the applicable CMS general equivalence mappings and reserved a token for unmappable diagnoses. ICD-10-PCS codes used one token per axis. CPT and HCPCS procedures used category, subcategory and family tokens from the CMS Restructured BETOS Classification System. Anatomical Therapeutic Chemical codes used three segments. We retained the longest supported prefix and dropped an unsupported initial segment. Numeric observations were retained as complete identity--value pairs.

Laboratory identities combined LOINC code and harmonized unit. Tests with fewer than 1,000 training observations were excluded. We encoded bounded results separately. Vital signs included heart rate, respiratory rate, temperature, oxygen saturation, blood pressure and pain. For each identity we used training deciles estimated with a KLL quantile sketch ($k=3{,}200$). Pain used fixed bins. Encounter tokens included admissions, discharges, transfers, triage acuity, and DRGs. We assigned DRGs to the later of the hospital account discharge and the last linked contact discharge. This timestamp marks the end of the care summarized by the DRG and does not establish when the billing code became available.

Age in five-year groups, sex, race, marital status, language, religion, veteran status, ZIP-code median household income and body mass index supplied static context. We used the most recent available values or an unknown token. Calendar time used half-year anchors through 2024, with subsequent times assigned to the last anchor. Body mass index and income also appeared as dated events. Static context remained fixed during generation.

Nineteen interval tokens represented time gaps beginning at five minutes. Gaps below five minutes had no interval token. Gaps of 180 days or more could use repeated six-month intervals. We stored the training mean duration for each interval and used it to reconstruct time in generated histories. Start and end markers bounded each timeline.

In a separate sample of 100,000 office visits, 8,862 had linked laboratory results. Of 114,020 components, 483 preceded visit start and none coincided with it. Among 113,537 subsequent components, 98,247 (86.5\%) arrived within 12 hours, 101,843 (89.7\%) within 24 hours and 103,765 (91.4\%) within 48 hours. These percentages describe individual laboratory components and do not indicate whether all results were available for a given patient.

\begin{center}\includegraphics[width=\linewidth,height=.42\textheight,keepaspectratio]{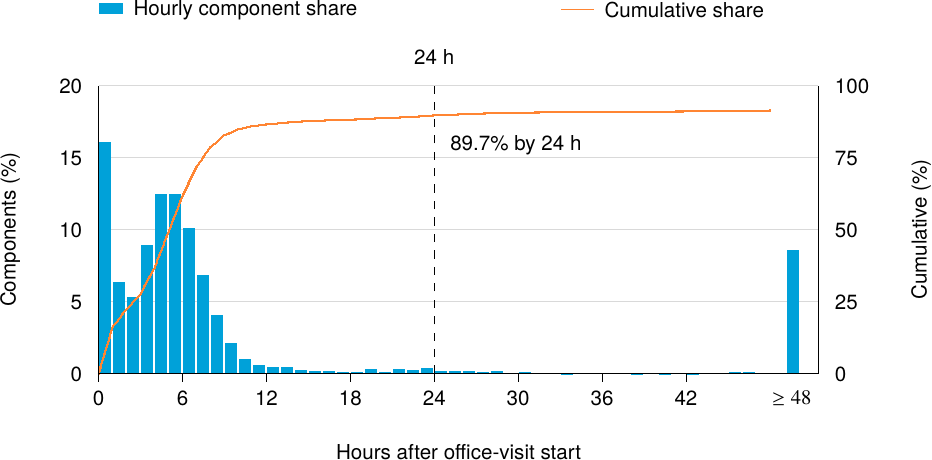}\end{center}
{\small\textbf{Supplementary Fig. 2. Laboratory result timing.} Blue bars show hourly percentages of post-start components. The last bar pools components arriving at or after 48 hours. The orange line gives the cumulative percentage through 48 hours. The vertical line marks the selected update.\par}

\clearpage
\subsection*{Supplementary Note 2. Follow-up from the time of MGB-Epic scoring}\addcontentsline{toc}{subsection}{Supplementary Note 2. Follow-up from the time of MGB-Epic scoring}

We selected the first eligible numeric score per patient in January--March 2025 (UTC), independently for the two tasks. The office registry rule was 700182307 and the readmission model was 7009134502. Each score had to map to one patient and each readmission score to one encounter. We excluded conflicting simultaneous registry values, retained the minimum simultaneous readmission score and broke encounter ties by identifier. A deterministic hash sampled up to 100,000 patients per task. We did not require later contact.

The window began at the registry update or filing, excluded that instant and included the endpoint. The annual outcome included ED registration or inpatient admission. Readmission required a distinct urgent or emergency admission in 30 days. We repeated each analysis counting death within the window. When death was ignored, patients dying without a qualifying encounter remained in the denominator as negatives.

\begin{center}\small
\begin{tabular*}{\linewidth}{@{\extracolsep{\fill}}llrrrr@{}}
\toprule
Outcome & Death & N & Events, n (\%) & AUC & Average precision\\
\midrule
ED visit or admission, 365 d & Ignored & 100,000 &21,733 (21.73\%) &0.668&0.418\\
                       & Included &100,000 &22,747 (22.75\%)&0.668&0.432\\
Unplanned readmission, 30 d & Ignored &40,509&4,562 (11.26\%)&0.670&0.206\\
                             & Included &40,509&5,666 (13.99\%)&0.699&0.265\\
\bottomrule
\end{tabular*}
\end{center}

For readmission scores recorded before discharge, follow-up began earlier than in the discharge-based analysis. For patients with multiple hospitalizations, the two analyses could also include different hospital stays. In a separate analysis selecting one score per patient by deterministic hash of patient, timestamp and encounter, AUC for readmission or death was 0.752, compared with 0.699 at the first score. The corresponding event frequencies were 10.81\% and 13.99\%. These samples cannot isolate the effect of scoring earlier in the same stay. Their AUCs should not be compared directly with the three-model results in Fig.~4a.

\sheading{Supplementary Note 3. Diagnoses in simulated and observed encounters}

\brief{Selection and coding.} We examined the first qualifying encounter within each prediction window, using the earliest positive assessment per patient for each task. The comparisons on this page use 30-day windows starting at discharge or at the start of an office visit. Death alone did not provide a diagnosis for comparison. We assigned assessments shared across study starts to the earliest eligible start. For unplanned readmission, we identified the first urgent or emergency admission after discharge. We included a preceding ED encounter when the admission occurred during the ED visit or within 12 hours of ED discharge without an intervening hospitalization. A primary diagnosis may be recorded before the formal inpatient admission time. For ED visits, we followed transfers through the associated hospitalization. We required ED discharge, hospital discharge or death to close the encounter before a new visit or the end of the timeline. We used the first explicitly marked primary code in timeline order for the observed encounter and for each completed simulated encounter. We removed decimal points before comparing complete ICD-10-CM codes.

\brief{Readmission coverage.} Among returning patients, held-out patients and patients at CDH, respectively, 4,668, 260 and 958 distinct patients had a positive outcome. We identified readmissions in 4,102, 222 and 766 patients. We extracted an observed primary code in 2,940 (71.7\%), 155 (69.8\%) and 407 (53.1\%) of these patients. Six returning patients lacked a corresponding simulated code. Analyses therefore describe patients with evaluable encounters.

\brief{Exact agreement.} We ranked distinct simulated codes by frequency for each patient, breaking ties in alphanumeric order. We compared the recorded code with the most frequent code, the five most frequent codes and all simulated codes. The latter comparison depends on the number of simulated encounters. We randomly reassigned observed codes 5,000 times within each cohort, study start and decile of predicted outcome risk, preserving each patient's simulated codes. We calculated one-sided permutation $P$ values by adding one to the number of permutations at least as extreme as observed and dividing by 5,001. All analyses were exploratory. Only the NYU association tests were adjusted for multiplicity.

\begin{center}
\small
\begin{tabular*}{\linewidth}{@{\extracolsep{\fill}}lrrrr@{}}
\toprule
Cohort & Patients & Top 1 & Top 5 & Any match \\
\midrule
\multicolumn{5}{l}{\textbf{Unplanned readmission after discharge}}\\
Returning patients & 2,934 & 14.3 / 1.4 & 31.4 / 5.7 & 51.6 / 17.3\\
Held-out patients & 155 & 20.6 / 4.3 & 31.6 / 8.1 & 53.5 / 19.5\\
CDH & 407 & 18.2 / 3.2 & 35.6 / 9.4 & 55.8 / 22.1\\
\midrule
\multicolumn{5}{l}{\textbf{Readmission with a code absent from the index primary diagnoses}}\\
Returning patients & 904 & 9.7 / 1.5 & 24.2 / 6.1 & 45.4 / 18.7\\
Held-out patients & 43 & 25.6 / 11.0 & 32.6 / 16.3 & 55.8 / 28.7\\
CDH & 46 & 15.2 / 5.3 & 37.0 / 19.3 & 56.5 / 36.6\\
\midrule
\multicolumn{5}{l}{\textbf{ED visit after an office visit}}\\
Returning patients & 860 & 6.0 / 1.3 & 14.3 / 4.2 & 26.2 / 13.1\\
Held-out patients & 340 & 3.8 / 1.2 & 11.5 / 3.6 & 19.7 / 9.1\\
CDH & 971 & 4.0 / 1.3 & 11.3 / 4.5 & 24.4 / 12.7\\
\midrule
\multicolumn{5}{l}{\textbf{ED visit or unplanned admission after an office visit}}\\
Returning patients & 921 & 7.3 / 1.3 & 16.2 / 4.1 & 27.6 / 12.4\\
Held-out patients & 373 & 4.3 / 0.9 & 12.3 / 3.3 & 20.4 / 8.5\\
CDH & 991 & 3.7 / 1.3 & 10.9 / 4.4 & 23.9 / 12.6\\
\bottomrule
\end{tabular*}
\end{center}
{\small Values are percentages of patients with an exact match (observed / mean after permutation). All top-five comparisons yielded $P<0.001$. The ED-only analysis required a code mapped by the NYU algorithm. The index comparison required at least one marked primary code during the index hospitalization (1,000, 54 and 55 patients, respectively). A different code could have appeared earlier in the record.\par}

\clearpage
\subsection*{Supplementary Note 3 continued. Diagnosis history and selection}

\brief{History comparisons.} At discharge, we extracted all ICD-10-CM diagnosis codes in timeline order, including secondary diagnoses. We used up to 2,038 recent timeline tokens to approximate the clinical portion of the ETHOS input after allowing for ten static tokens. We ranked distinct codes by last occurrence or by frequency, resolving frequency ties in alphanumeric order. We repeated both comparisons using the entire available timeline through discharge. For each method, agreement required the first marked primary code at the subsequent encounter to appear among up to five distinct codes. We resampled patients with their predictions from all methods together.

\begin{center}
\small
\begin{tabular*}{\linewidth}{@{\extracolsep{\fill}}lrrr@{}}
\toprule
Top-five agreement (\%) & Returning patients & Held-out patients & CDH\\
\midrule
Evaluable patients & 2,934 & 155 & 407\\
ETHOS & 31.4 & 31.6 & 35.6\\
Recent codes & 16.9 & 21.3 & 20.1\\
Frequent codes & 13.3 & 14.2 & 15.0\\
Recent codes, full history & 20.0 & 23.9 & 20.6\\
Frequent codes, full history & 14.2 & 16.1 & 13.8\\
\midrule
\multicolumn{4}{l}{\textbf{Paired difference in percentage points (95\% CI), ETHOS minus history comparison}}\\
Recent codes & 14.5 (12.8 to 16.2) & 10.3 (2.6 to 17.4) & 15.5 (10.8 to 20.1)\\
Frequent codes & 18.1 (16.4 to 19.8) & 17.4 (9.7 to 25.2) & 20.6 (15.7 to 25.6)\\
Recent codes, full history & 11.3 (9.5 to 13.1) & 7.7 (0.0 to 14.8) & 15.0 (10.6 to 19.7)\\
\midrule
\multicolumn{4}{l}{\textbf{ETHOS matches among patients whose recorded code was absent from history}}\\
Recent timeline & 464/2,253 (20.6\%) & 24/115 (20.9\%) & 57/281 (20.3\%)\\
Full timeline & 243/1,540 (15.8\%) & 17/82 (20.7\%) & 36/222 (16.2\%)\\
\bottomrule
\end{tabular*}
\end{center}

\brief{Selection and admission pathway.} Patients without a completed encounter or without a usable code in the recorded or simulated encounters were excluded from the agreement analysis. We compared estimated risk at discharge and the number of available timeline tokens before truncation. We classified a readmission as linked to an ED visit using the transfer rule described above.

\begin{center}
\small
\begin{tabular*}{\linewidth}{@{\extracolsep{\fill}}lrrr@{}}
\toprule
Measure & Returning patients & Held-out patients & CDH\\
\midrule
Identified readmissions & 4,102 & 222 & 766\\
Without an identifiable end & 275 & 19 & 5\\
Completed without a primary code & 887/3,827 & 48/203 & 354/761\\
\midrule
\multicolumn{4}{l}{\textbf{Mean at discharge, included / excluded patients}}\\
Readmission or death risk (\%) & 37.0 / 56.1 & 35.2 / 52.7 & 35.1 / 48.4\\
Timeline tokens & 23,232 / 17,119 & 12,900 / 10,218 & 7,204 / 7,031\\
\midrule
\multicolumn{4}{l}{\textbf{Top-five agreement by pathway among evaluable patients}}\\
Linked ED visit & 726/2,298 (31.6\%) & 34/119 (28.6\%) & 134/352 (38.1\%)\\
No linked ED visit & 195/636 (30.7\%) & 15/36 (41.7\%) & 11/55 (20.0\%)\\
\bottomrule
\end{tabular*}
\end{center}

\clearpage
\subsection*{Supplementary Note 3 continued. Readmission comparisons}

\brief{Retrospective comparisons.} We used evaluable readmissions in returning patients as a reference for all three cohorts, excluding the patient under evaluation. The first ranking counted readmission codes among patients with the same first three characters of the first primary diagnosis of the index admission. If that diagnosis was missing, we used the most recent diagnosis in the recent history, grouping patients with neither code together. The second ranking weighted each reference patient's readmission code by the squared Jaccard similarity of the two sets of recent diagnosis codes (intersection divided by union, with zero weight for no overlap). Both rankings resolved ties by overall reference frequency and then alphanumerically. These comparisons could include later readmissions in other patients and therefore do not represent prospective predictions.

\begin{center}
\small
\begin{tabular*}{\linewidth}{@{\extracolsep{\fill}}lrrr@{}}
\toprule
Top-five matches & Returning patients & Held-out patients & CDH\\
\midrule
\multicolumn{4}{l}{\textbf{All evaluable linked encounters}}\\
ETHOS & 921/2,934 & 49/155 & 145/407\\
Index diagnosis & 437/2,934 & 29/155 & 59/407\\
History similarity & 511/2,934 & 29/155 & 102/407\\
\midrule
\multicolumn{4}{l}{\textbf{Recorded code absent from the entire available history}}\\
ETHOS & 243/1,540 & 17/82 & 36/222\\
Index diagnosis & 158/1,540 & 8/82 & 15/222\\
History similarity & 151/1,540 & 12/82 & 27/222\\
\bottomrule
\end{tabular*}
\end{center}

\brief{Sensitivity to missing codes.} Across all identified readmissions, assigning every excluded patient first a mismatch and then a match gave bounds of 22.5--50.9\%, 22.1--52.3\% and 18.9--65.8\% for ETHOS. To eliminate the observed difference across all readmissions, full-history recency would have to exceed ETHOS among excluded patients by 28.5, 17.9 and 17.0 percentage points, respectively. Assuming instead a 10-point advantage for recency among excluded patients yielded overall differences of 5.3, 2.4 and 3.3 points in favor of ETHOS. These scenarios illustrate sensitivity to unobserved agreement and do not correct for selection.

\brief{Additional restrictions.} When the linked encounter had only one recorded primary code, top-five agreement was 32.1\%, 36.5\% and 39.2\% (2,079, 115 and 332 patients). Using the first ED impression when a primary code was absent in an observed or simulated encounter added 11, 0 and 1 evaluable patients, respectively. Top-five agreement was 31.2\%, 31.6\% and 35.5\%.

\clearpage
\subsection*{Supplementary Note 3 continued. Emergency care after office visits}

\brief{NYU classification.} We applied version 5.5 of the NYU ED algorithm to the first marked primary diagnosis in each qualifying encounter \citep{Billings_2000,Johnston_2017}. The weight for ED care needed sums the potentially preventable and nonpreventable categories. We averaged weights over mapped simulated encounters for each patient and applied the same classification to the recorded diagnosis. We required a mapped code on both sides. The weights describe diagnoses and do not adjudicate the clinical need for an individual visit.

\brief{Risk stratification.} Within each study start and decile of predicted risk of an ED visit or death, we selected the lowest and highest quarters by simulated category weight, breaking ties randomly. We rounded group sizes down and omitted strata with fewer than four patients. Lower and upper are mean observed weights (\%). To estimate percentile intervals for differences in percentage points, we resampled patients within study starts 5,000 times, reconstructing deciles, quartiles and random tie breaks. Across all evaluable patients, we tested the sum of products of centered simulated weights and observed weights by permuting observed weights within strata 5,000 times. We adjusted one-sided $P$ values for 45 NYU association tests using Bonferroni correction. Intervals are unadjusted.

\begin{center}
\small
\begin{tabular*}{\linewidth}{@{\extracolsep{\fill}}lrrrrr@{}}
\toprule
Cohort & Per group & Lower & Upper & Difference (95\% CI) & Adjusted $P$\\
\midrule
\multicolumn{6}{l}{\textbf{ED care needed, 30 days at visit start}}\\
Returning patients & 203 & 20.7 & 35.2 & 14.5 (5.9 to 19.4) & 0.009\\
Held-out patients & 78 & 21.8 & 33.9 & 12.1 ($-1.6$ to 19.8) & 1.000\\
CDH & 233 & 20.5 & 36.1 & 15.6 (7.9 to 20.9) & 0.009\\
\midrule
\multicolumn{6}{l}{\textbf{ED care needed, 90 days at visit start}}\\
Returning patients & 478 & 19.1 & 30.4 & 11.2 (7.6 to 16.1) & 0.009\\
Held-out patients & 151 & 20.2 & 31.8 & 11.6 (5.1 to 19.9) & 0.009\\
CDH & 474 & 20.6 & 35.2 & 14.7 (10.9 to 19.8) & 0.009\\
\midrule
\multicolumn{6}{l}{\textbf{ED care needed, 90 days at the 24-hour update}}\\
Returning patients & 467 & 18.2 & 35.3 & 17.1 (12.5 to 21.3) & 0.009\\
Held-out patients & 142 & 15.1 & 37.3 & 22.2 (10.9 to 25.5) & 0.009\\
CDH & 439 & 22.9 & 36.5 & 13.6 (8.5 to 18.2) & 0.009\\
\midrule
\multicolumn{6}{l}{\textbf{Potentially preventable or avoidable ED care, 30 days at visit start}}\\
Returning patients & 203 & 4.7 & 10.1 & 5.4 (1.0 to 9.0) & 0.036\\
Held-out patients & 78 & 3.4 & 6.5 & 3.1 ($-0.8$ to 8.6) & 0.027\\
CDH & 233 & 7.7 & 11.4 & 3.7 (0.2 to 8.8) & 0.027\\
\midrule
\multicolumn{6}{l}{\textbf{Potentially preventable or avoidable ED care, 90 days at visit start}}\\
Returning patients & 478 & 3.3 & 8.6 & 5.3 (2.6 to 7.4) & 0.009\\
Held-out patients & 151 & 2.0 & 6.2 & 4.2 (1.3 to 8.1) & 0.018\\
CDH & 474 & 4.6 & 11.2 & 6.7 (3.9 to 9.5) & 0.009\\
\midrule
\multicolumn{6}{l}{\textbf{Potentially preventable or avoidable ED care, 90 days at the 24-hour update}}\\
Returning patients & 467 & 1.8 & 9.8 & 8.0 (5.6 to 10.3) & 0.009\\
Held-out patients & 142 & 2.1 & 7.3 & 5.2 (0.8 to 8.3) & 0.090\\
CDH & 439 & 4.0 & 11.4 & 7.4 (4.8 to 10.6) & 0.009\\
\bottomrule
\end{tabular*}
\end{center}

\brief{Coverage at the 24-hour update.} Among 2,105 returning patients, 710 held-out patients and 1,963 patients at CDH with a positive 90-day outcome, 1,923, 626 and 1,834 had a marked primary diagnosis. Of these, 1,912, 616 and 1,813 had a mapped code. Requiring a mapped simulated diagnosis left 1,910, 615 and 1,812 patients.

\clearpage
\subsection*{Supplementary Note 3 continued. Additional exploratory comparisons}

The following comparisons use the same risk strata and resampling procedures. We ranked patients separately for each category. The final category combines the NYU weights for non-emergent and emergent but primary care treatable visits.

\begin{center}
\small
\begin{tabular*}{\linewidth}{@{\extracolsep{\fill}}lrrrrr@{}}
\toprule
Cohort & Per group & Lower & Upper & Difference (95\% CI) & Adjusted $P$\\
\midrule
\multicolumn{6}{l}{\textbf{Nonpreventable ED care, 30 days at visit start}}\\
Returning patients & 203 & 14.5 & 28.9 & 14.4 (6.5 to 19.0) & 0.009\\
Held-out patients & 78 & 14.0 & 24.1 & 10.1 ($-1.1$ to 19.0) & 1.000\\
CDH & 233 & 14.7 & 27.8 & 13.1 (6.8 to 18.8) & 0.009\\
\midrule
\multicolumn{6}{l}{\textbf{Nonpreventable ED care, 90 days at visit start}}\\
Returning patients & 478 & 12.7 & 25.1 & 12.4 (7.9 to 15.9) & 0.009\\
Held-out patients & 151 & 14.0 & 28.5 & 14.5 (6.9 to 21.2) & 0.009\\
CDH & 474 & 15.8 & 28.5 & 12.8 (9.1 to 17.3) & 0.009\\
\midrule
\multicolumn{6}{l}{\textbf{Nonpreventable ED care, 90 days at the 24-hour update}}\\
Returning patients & 467 & 13.7 & 29.1 & 15.4 (10.7 to 19.4) & 0.009\\
Held-out patients & 142 & 11.8 & 29.0 & 17.1 (8.7 to 23.1) & 0.009\\
CDH & 439 & 17.2 & 27.8 & 10.5 (4.9 to 13.9) & 0.009\\
\midrule
\multicolumn{6}{l}{\textbf{Injury, 30 days at visit start}}\\
Returning patients & 203 & 8.9 & 12.8 & 3.9 ($-0.5$ to 12.2) & 1.000\\
Held-out patients & 78 & 6.4 & 15.4 & 9.0 (0.0 to 20.0) & 1.000\\
CDH & 233 & 11.6 & 21.0 & 9.4 (3.5 to 16.9) & 0.054\\
\midrule
\multicolumn{6}{l}{\textbf{Injury, 90 days at visit start}}\\
Returning patients & 478 & 7.1 & 19.0 & 11.9 (6.5 to 15.4) & 0.009\\
Held-out patients & 151 & 6.0 & 15.2 & 9.3 (2.0 to 16.4) & 0.018\\
CDH & 474 & 10.5 & 22.6 & 12.0 (6.7 to 16.6) & 0.009\\
\midrule
\multicolumn{6}{l}{\textbf{Injury, 90 days at the 24-hour update}}\\
Returning patients & 467 & 9.6 & 21.2 & 11.6 (6.7 to 16.1) & 0.009\\
Held-out patients & 142 & 7.0 & 16.9 & 9.9 (1.4 to 15.5) & 0.171\\
CDH & 439 & 10.7 & 26.9 & 16.2 (10.4 to 20.4) & 0.009\\
\midrule
\multicolumn{6}{l}{\textbf{Non-emergent or primary care treatable, 30 days at visit start}}\\
Returning patients & 203 & 30.6 & 41.9 & 11.3 (1.9 to 17.4) & 0.702\\
Held-out patients & 78 & 31.1 & 44.5 & 13.3 (0.7 to 25.1) & 0.090\\
CDH & 233 & 29.6 & 41.5 & 11.9 (2.7 to 16.9) & 0.279\\
\midrule
\multicolumn{6}{l}{\textbf{Non-emergent or primary care treatable, 90 days at visit start}}\\
Returning patients & 478 & 32.4 & 42.6 & 10.2 (6.6 to 16.9) & 0.009\\
Held-out patients & 151 & 26.9 & 47.8 & 21.0 (10.1 to 27.5) & 0.009\\
CDH & 474 & 30.5 & 41.8 & 11.3 (6.3 to 16.4) & 0.009\\
\midrule
\multicolumn{6}{l}{\textbf{Non-emergent or primary care treatable, 90 days at the 24-hour update}}\\
Returning patients & 467 & 29.8 & 42.3 & 12.5 (8.4 to 18.4) & 0.009\\
Held-out patients & 142 & 24.3 & 46.9 & 22.5 (12.1 to 30.1) & 0.009\\
CDH & 439 & 27.1 & 39.3 & 12.2 (7.9 to 18.2) & 0.009\\
\bottomrule
\end{tabular*}
\end{center}

\clearpage
\subsection*{Supplementary Note 3 continued. Timing and diagnostic agreement}

\brief{Timing of prediction.} We assessed the first ED visit within each window. The visit-start and updated samples differ because patients were selected separately at each time and the follow-up windows shifted by one day. The table gives the number of patients at each step and the proportion of evaluable patients whose recorded primary code ranked among their five most frequent simulated codes.

\begin{center}
\small
\begin{tabular*}{\linewidth}{@{\extracolsep{\fill}}lrrrrr@{}}
\toprule
Cohort & Positive & Primary & Mapped & Evaluable & Top five (\%)\\
\midrule
\multicolumn{6}{l}{\textbf{30 days at visit start}}\\
Returning patients & 940 & 870 & 866 & 860 & 14.3\\
Held-out patients & 384 & 350 & 345 & 340 & 11.5\\
CDH & 1,060 & 994 & 981 & 971 & 11.3\\
\midrule
\multicolumn{6}{l}{\textbf{90 days at visit start}}\\
Returning patients & 2,149 & 1,966 & 1,953 & 1,953 & 16.1\\
Held-out patients & 754 & 667 & 656 & 656 & 14.0\\
CDH & 2,101 & 1,972 & 1,947 & 1,946 & 13.8\\
\midrule
\multicolumn{6}{l}{\textbf{90 days at the 24-hour update}}\\
Returning patients & 2,105 & 1,923 & 1,912 & 1,910 & 18.3\\
Held-out patients & 710 & 626 & 616 & 615 & 16.4\\
CDH & 1,963 & 1,834 & 1,813 & 1,812 & 15.0\\
\bottomrule
\end{tabular*}
\end{center}
{\small Positive includes patients with an ED visit or death. Primary and mapped refer to the observed encounter. The evaluable sample also required a mapped simulated diagnosis.\par}

\brief{Paired comparison.} For patients evaluable at 24 hours with simulated diagnoses at both times for the same office visit, we compared both rankings against the first recorded primary code in the updated 90-day window. We resampled paired observations 5,000 times. Among 661 returning patients, agreement increased from 110 to 112 matches (difference 0.3 percentage points, 95\% CI $-2.3$ to 2.9). Among 610 held-out patients the change was from 84 to 100 matches (2.6 points, $-0.3$ to 5.6). At CDH, the change was from 242 to 253 matches among 1,701 patients (0.6 points, $-1.0$ to 2.3).

\brief{Sensitivity to exact matches and multiple codes.} At 24 hours, the mean observed weight for ED care needed was higher in the upper group at all three study starts in each cohort. After removing patients whose observed diagnosis appeared among their simulated diagnoses, the differences between the original groups decreased to 5.1, 7.6 and 3.3 percentage points in returning patients, held-out patients and patients at CDH, respectively. Restricting the analysis to visits with a single observed primary diagnosis and reconstructing the groups yielded differences of 16.3, 22.3 and 14.2 percentage points. The attenuation after removing exact matches suggests that agreement on specific codes contributed to the separation between groups.

\clearpage
\subsection*{Tracing changes in an individual prediction}\addcontentsline{toc}{subsection}{Supplementary Fig. 3. Tracing changes in an individual prediction}
\begin{center}\includegraphics[width=.96\linewidth,height=.73\textheight,keepaspectratio]{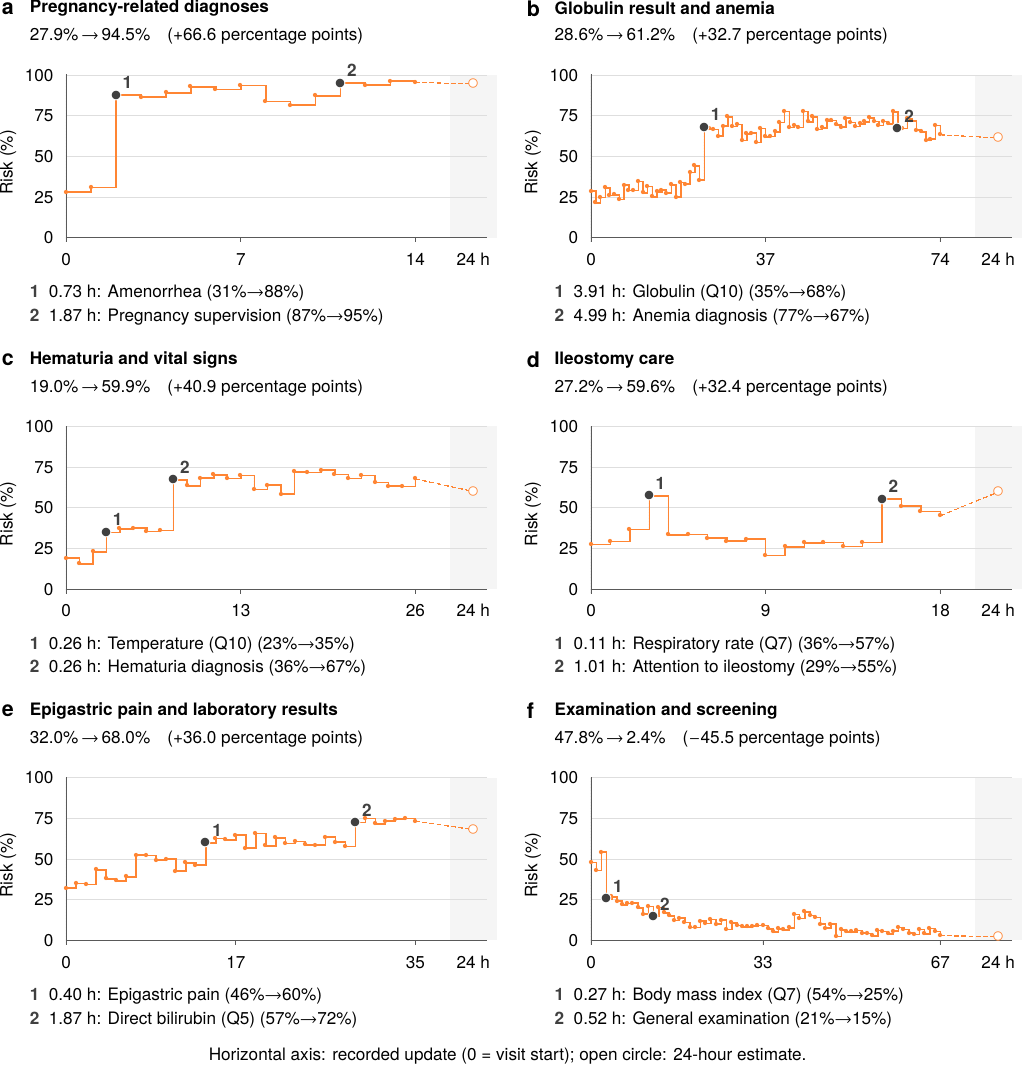}\end{center}
{\small\textbf{Supplementary Fig. 3. Six selected ETHOS-ARES examples.} Estimates follow the recorded order of findings over 24 hours. The target is an ED visit, urgent or emergency admission, or death within one year. Open circles mark final estimates. Q denotes a training quantile. The 20 selected visits contributed 1,053 estimates. Nineteen showed an increase and one a decrease. Five increases and the decrease are shown. The series was selected for large changes and cannot estimate how often such changes occur. The timing of the changes does not establish causality.\par}

\subsection*{Supplementary Note 4. Ranking diagnosis-related group codes}\addcontentsline{toc}{subsection}{Supplementary Note 4. Ranking diagnosis-related group codes}
Across 43,813 target positions, the recorded diagnosis-related group (DRG) code ranked first for 48.0\% of targets among returning patients, 46.4\% among held-out patients and 54.1\% at CDH. It ranked among the top five for 79.9\%, 79.9\% and 86.8\%, respectively (Supplementary Table 6). This prediction used the history immediately before the code was recorded.

\clearpage
\subsection*{Calibration across clinical tasks}\addcontentsline{toc}{subsection}{Supplementary Fig. 4. Calibration across clinical tasks}
\begin{center}\includegraphics[width=.92\linewidth,height=.46\textheight,keepaspectratio]{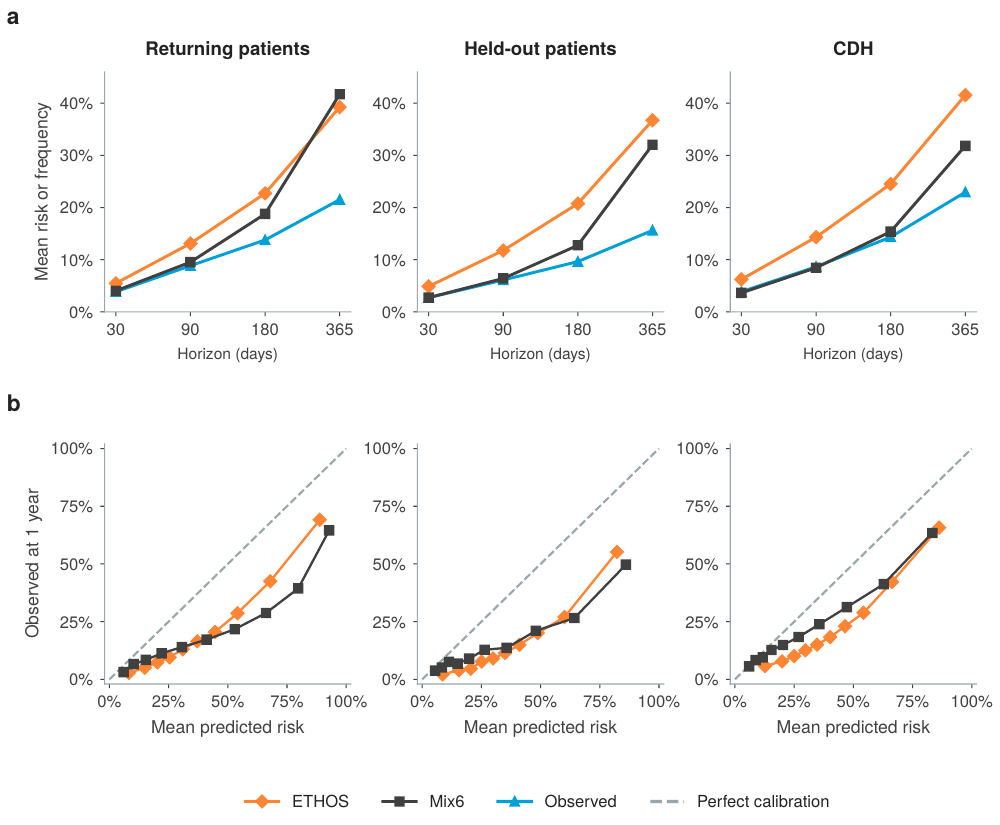}\end{center}
{\small\textbf{Supplementary Fig. 4. Office risk estimates and calibration across eight tasks.}
\textbf{a}, Mean predicted risk and observed frequency of an ED visit, hospital admission or death by horizon. The four horizons are equally spaced for display.
\textbf{b}, Each point represents one decile of predicted one-year risk, formed separately for each model and study and averaged across studies. Points below the dashed line indicate overprediction. The two models can assign different patients to corresponding deciles.
\par\medskip
\textbf{c}, Mean absolute gaps between predicted and observed risks across deciles, in percentage points.\par}
\par\noindent\begingroup\setlength{\tabcolsep}{2pt}\renewcommand{\arraystretch}{1.2}\fontsize{8.5}{10.05}\selectfont
\begin{tabular*}{\linewidth}{@{\extracolsep{\fill}}lrrrrrrrr@{}}\toprule
\textbf{Outcome} & \textbf{R E} & \textbf{R M} & \textbf{H E} & \textbf{H M} & \textbf{C E} & \textbf{C M} & \textbf{Mean E} & \textbf{Mean M} \\
\midrule
ED critical outcome, 12 h & 0.24 & \textbf{0.14} & \textbf{0.57} & 0.73 & \textbf{0.08} & 0.39 & \textbf{0.29} & 0.42 \\
In-hospital mortality & 0.58 & \textbf{0.24} & 0.46 & 0.46 & \textbf{0.27} & 0.70 & \textbf{0.44} & 0.47 \\
ICU mortality & \textbf{1.04} & 1.08 & \textbf{1.83} & 3.99 & \textbf{1.56} & 2.36 & \textbf{1.48} & 2.48 \\
Hospital admission from ED & 2.28 & \textbf{0.94} & 2.21 & \textbf{1.27} & \textbf{1.28} & 3.26 & 1.92 & \textbf{1.82} \\
Office composite, 30 d & 1.66 & \textbf{0.29} & 2.22 & \textbf{0.34} & 2.43 & \textbf{0.37} & 2.10 & \textbf{0.33} \\
Unplanned readmission, 30 d & 5.11 & \textbf{0.96} & 4.41 & \textbf{2.48} & 11.20 & \textbf{2.66} & 6.91 & \textbf{2.04} \\
Admission after office visit, 365 d & \textbf{9.29} & 12.82 & 10.65 & \textbf{8.81} & 13.01 & \textbf{7.42} & 10.98 & \textbf{9.68} \\
Office composite, 365 d & \textbf{17.73} & 20.20 & 21.09 & \textbf{16.40} & 18.60 & \textbf{8.88} & 19.14 & \textbf{15.16} \\
\bottomrule\end{tabular*}\par\endgroup

{\footnotesize R, returning patients. H, held-out patients. C, CDH. E, ETHOS. M, Mix6. Means give each cohort equal weight. Bold marks the smaller displayed gap in each model pair regardless of statistical significance. Ties are unmarked. Rows are ordered by the ETHOS mean. Figure~3 shows the first two rows and the last row. Outcome definitions follow Supplementary Table~2. Supplementary Table~3 reports calibration slopes and predicted and observed risks for all 43 tasks.\par}

\clearpage
\phantomsection
\addcontentsline{toc}{subsection}{Supplementary Fig. 5. Discrimination by patient subgroup at office visit start}
\label{supp:subgroup-figure}
\begingroup
\noindent\begin{minipage}{\linewidth}
\centering
\includegraphics[width=\linewidth,height=.817\textheight,keepaspectratio]{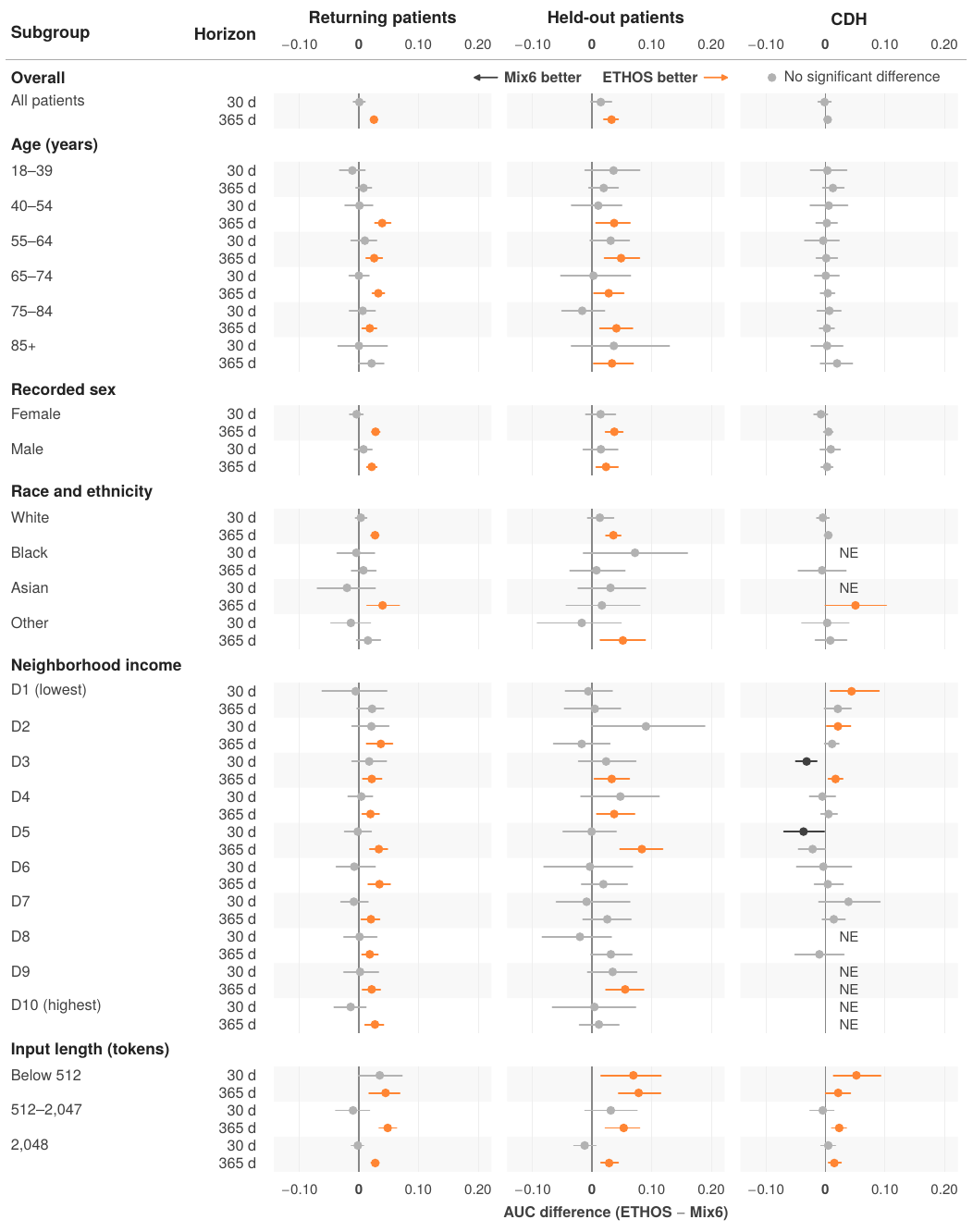}\par
\smallskip
\raggedright\small
\textbf{Supplementary Fig. 5. Discrimination by patient subgroup at office visit start.}
The outcome was an ED visit, hospital admission or death within 30 or 365 days. Points show the mean AUC difference (ETHOS minus Mix6) across the three study starts. Lines show 95\% CIs from 500 paired patient bootstrap replicates. Gray indicates intervals that include zero. NE indicates fewer than ten events or fewer than ten non-events in any study. D1--D10 denote ZIP-code median household income deciles. CDH, Cooley Dickinson Hospital. Subgroups without estimates in any cohort at either horizon are omitted. Supplementary Tables~5a--c report event counts, model AUCs and paired differences.\par
\smallskip
Patients aged 85 years or older had the highest one-year event rate and the lowest one-year ETHOS AUC in each cohort. At one year, paired 95\% confidence intervals for the AUC difference excluded zero in four age groups among returning patients and five among held-out patients. All six intervals at CDH and all 18 intervals at 30 days included zero.\par
\end{minipage}\par
\endgroup

\sheading{Supplementary Table 1. Study populations and sampling}
\brief{a. Pre-cutoff data.} Records through 31 December 2024. We trained ETHOS only on records from the training partition.
\par\noindent\begingroup\setlength{\tabcolsep}{2pt}\renewcommand{\arraystretch}{1.08}\fontsize{9}{10.55}\selectfont
\begin{tabular*}{\linewidth}{@{\extracolsep{\fill}}lrrrr@{}}\toprule
\textbf{Partition} & \textbf{Patients} & \textbf{Timeline tokens} & \textbf{Median tokens} & \textbf{90th percentile} \\
\midrule
Training & 3,362,562 & 8,072,254,286 & 621 & 5,807 \\
Validation & 12,272 & 29,497,826 & 616 & 5,780 \\
Test & 30,588 & 74,008,399 & 625 & 5,906 \\
CDH & 170,941 & 172,665,908 & 328 & 2,385 \\
\bottomrule\end{tabular*}\par\endgroup
\brief{b. Binary evaluation.} Entries include repetitions across starts. Assessments count distinct combinations of patient, prediction time and task within each cohort.
\par\noindent\begingroup\setlength{\tabcolsep}{2pt}\renewcommand{\arraystretch}{1.08}\fontsize{9}{10.55}\selectfont
\begin{tabular*}{\linewidth}{@{\extracolsep{\fill}}lrrr@{}}\toprule
\textbf{Cohort} & \textbf{Entries} & \textbf{Assessments} & \textbf{Unscored} \\
\midrule
Returning patients & 1,290,000 & 1,258,047 & 4 \\
Held-out patients & 1,009,334 & 572,221 & 0 \\
CDH & 1,172,816 & 1,057,425 & 0 \\
\bottomrule\end{tabular*}\par\endgroup
{\footnotesize Unscored assessments had no resolved outcome. Compatible tasks can use the same simulations.\par}
\brief{c. One-year office composite at visit start.} Each patient could enter once per study. Age is reported as median (interquartile range) across entries with known age.
\par\noindent\begingroup\setlength{\tabcolsep}{2pt}\renewcommand{\arraystretch}{1.0}\fontsize{8.5}{10.05}\selectfont
\begin{tabular*}{\linewidth}{@{\extracolsep{\fill}}lrrr@{}}\toprule
\textbf{Characteristic} & \textbf{Returning patients} & \textbf{Held-out patients} & \textbf{CDH} \\
\midrule
N & 30,000 & 28,748 & 30,000 \\
People & 29,333 & 10,549 & 23,741 \\
Events, n (\%) & 6,454 (21.5\%) & 4,489 (15.6\%) & 6,883 (22.9\%) \\
Missing age & 0 & 0 & 0 \\
Age, years & 61.7 (45.2--72.4) & 58.7 (40.9--71.1) & 62.9 (44.9--73.7) \\
\addlinespace[2pt]\multicolumn{4}{@{}l}{\textit{Recorded sex}}\\[1pt]
Female & 17,698 (59.0\%) & 17,011 (59.2\%) & 18,370 (61.2\%) \\
Male & 12,302 (41.0\%) & 11,737 (40.8\%) & 11,630 (38.8\%) \\
Unknown & $<25$ & $<25$ & $<25$ \\
\addlinespace[2pt]\multicolumn{4}{@{}l}{\textit{Recorded race and ethnicity}}\\[1pt]
White & 23,878 (79.6\%) & 22,122 (77.0\%) & 24,980 (83.3\%) \\
Black & 1,471 (4.9\%) & 1,347 (4.7\%) & 545 (1.8\%) \\
Asian & 1,265 (4.2\%) & 1,403 (4.9\%) & 560 (1.9\%) \\
Hispanic & 84 (0.3\%) & 80 (0.3\%) & $<25$ \\
Other & 1,566 (5.2\%) & 1,481 (5.2\%) & 987 (3.3\%) \\
Unknown & 1,736 (5.8\%) & 2,315 (8.1\%) & 2,919 (9.7\%) \\
\addlinespace[2pt]\multicolumn{4}{@{}l}{\textit{Prompt tokens}}\\[1pt]
Below 512 & 5,186 (17.3\%) & 7,727 (26.9\%) & 8,897 (29.7\%) \\
512--2,047 & 7,103 (23.7\%) & 8,251 (28.7\%) & 11,901 (39.7\%) \\
2,048 & 17,711 (59.0\%) & 12,770 (44.4\%) & 9,202 (30.7\%) \\
\addlinespace[2pt]\multicolumn{4}{@{}l}{\textit{ZIP-code median household income, n (\%)}}\\[1pt]
Unknown & 697 & 1,143 & 1,096 \\
Known & 29,303 & 27,605 & 28,904 \\
D1 (lowest) & 1,253 (4.3\%) & 1,266 (4.6\%) & 3,039 (10.5\%) \\
D2 & 1,718 (5.9\%) & 1,696 (6.1\%) & 6,392 (22.1\%) \\
D3 & 2,549 (8.7\%) & 2,565 (9.3\%) & 6,612 (22.9\%) \\
D4 & 2,911 (9.9\%) & 2,670 (9.7\%) & 4,959 (17.2\%) \\
D5 & 2,833 (9.7\%) & 2,676 (9.7\%) & 2,472 (8.6\%) \\
D6 & 2,963 (10.1\%) & 2,773 (10.0\%) & 2,145 (7.4\%) \\
D7 & 3,010 (10.3\%) & 2,844 (10.3\%) & 2,346 (8.1\%) \\
D8 & 3,834 (13.1\%) & 3,537 (12.8\%) & 641 (2.2\%) \\
D9 & 3,891 (13.3\%) & 3,827 (13.9\%) & 222 (0.8\%) \\
D10 (highest) & 4,341 (14.8\%) & 3,751 (13.6\%) & 76 (0.3\%) \\
Lowest three (D1--D3) & 5,520 (18.8\%) & 5,527 (20.0\%) & 16,043 (55.5\%) \\
Highest two (D9--D10) & 8,232 (28.1\%) & 7,578 (27.5\%) & 298 (1.0\%) \\
\bottomrule\end{tabular*}\par\endgroup
{\footnotesize Income deciles use training data cutoffs. Decile percentages use entries with known income. Other percentages use all entries across starts (N). Counts below 25 are suppressed.\par}
\sheading{Supplementary Table 2a. Discrimination (Returning patients)}
\par\noindent\begingroup\setlength{\tabcolsep}{2pt}\renewcommand{\arraystretch}{1.16}\fontsize{8.35}{9.9}\selectfont
\begin{tabular*}{\linewidth}{@{\extracolsep{\fill}}lrrrrrrr@{}}\toprule
\textbf{Outcome} & \textbf{N} & \textbf{Events, n (\%)} & \textbf{ETHOS} & \textbf{Mix6} & \textbf{AUC difference (95\% CI)} & \textbf{AP E} & \textbf{AP M} \\
\midrule
\addlinespace[2pt]\multicolumn{8}{@{}l}{\textit{Emergency and hospital care}}\\[1pt]
Hospital admission from ED & 30,000 & 6,164 (20.5\%) & \textbf{0.890} & 0.875 & $0.015$ ($0.011$, $0.018$) & \textbf{0.700} & 0.692 \\
ED critical outcome, 12 h & 30,000 & 541 (1.8\%) & \textbf{0.935} & 0.898 & $0.037$ ($0.025$, $0.049$) & \textbf{0.548} & 0.410 \\
ED re-presentation, 72 h & 30,000 & 1,640 (5.5\%) & \textbf{0.751} & 0.749 & $0.001$ ($-0.010$, $0.013$) & \textbf{0.282} & 0.250 \\
In-hospital mortality & 30,000 & 563 (1.9\%) & \textbf{0.930} & 0.919 & $0.012$ ($0.003$, $0.020$) & \textbf{0.423} & 0.385 \\
ICU admission & 30,000 & 2,203 (7.3\%) & \textbf{0.915} & 0.902 & $0.014$ ($0.008$, $0.019$) & \textbf{0.642} & 0.624 \\
ICU mortality & 30,000 & 1,889 (6.3\%) & \textbf{0.891} & 0.880 & $0.012$ ($0.003$, $0.021$) & \textbf{0.409} & 0.389 \\
ICU readmission & 30,000 & 5,563 (18.5\%) & \textbf{0.924} & 0.895 & $0.029$ ($0.022$, $0.036$) & \textbf{0.852} & 0.799 \\
All-cause readmission, 30 d & 29,998 & 6,428 (21.4\%) & \textbf{0.829} & 0.824 & $0.006$ ($0.002$, $0.010$) & \textbf{0.625} & 0.612 \\
All-cause readmission, 90 d & 29,998 & 9,472 (31.6\%) & \textbf{0.828} & 0.827 & $<0.001$ ($-0.003$, $0.004$) & \textbf{0.706} & 0.704 \\
Unplanned readmission, 30 d & 30,000 & 5,156 (17.2\%) & \textbf{0.816} & 0.813 & $0.002$ ($-0.002$, $0.007$) & \textbf{0.543} & 0.536 \\
Unplanned readmission, 90 d & 30,000 & 8,055 (26.9\%) & 0.824 & \textbf{0.826} & $-0.002$ ($-0.005$, $0.002$) & 0.651 & \textbf{0.652} \\
\addlinespace[2pt]\multicolumn{8}{@{}l}{\textit{Office visit at start}}\\[1pt]
ED visit or admission, 30 d & 30,000 & 1,157 (3.9\%) & 0.816 & 0.816 & $<0.001$ ($-0.009$, $0.010$) & \textbf{0.272} & 0.269 \\
ED visit or admission, 90 d & 30,000 & 2,656 (8.9\%) & 0.817 & \textbf{0.818} & $>-0.001$ ($-0.006$, $0.005$) & 0.407 & \textbf{0.410} \\
ED visit or admission, 180 d & 30,000 & 4,135 (13.8\%) & 0.808 & \textbf{0.809} & $-0.001$ ($-0.006$, $0.003$) & 0.488 & \textbf{0.489} \\
ED visit or admission, 365 d & 30,000 & 6,454 (21.5\%) & \textbf{0.802} & 0.776 & $0.025$ ($0.020$, $0.031$) & \textbf{0.577} & 0.536 \\
ED visit, 30 d & 30,000 & 946 (3.2\%) & 0.801 & \textbf{0.807} & $-0.007$ ($-0.017$, $0.004$) & 0.195 & \textbf{0.208} \\
ED visit, 90 d & 30,000 & 2,200 (7.3\%) & 0.808 & \textbf{0.813} & $-0.005$ ($-0.011$, $<0.001$) & 0.328 & \textbf{0.345} \\
ED visit, 180 d & 30,000 & 3,500 (11.7\%) & 0.800 & \textbf{0.805} & $-0.005$ ($-0.010$, $>-0.001$) & 0.405 & \textbf{0.426} \\
ED visit, 365 d & 30,000 & 5,610 (18.7\%) & \textbf{0.801} & 0.779 & $0.022$ ($0.017$, $0.027$) & \textbf{0.520} & 0.495 \\
Hospital admission, 30 d & 30,000 & 559 (1.9\%) & \textbf{0.893} & 0.885 & $0.009$ ($-0.002$, $0.019$) & \textbf{0.317} & 0.282 \\
Hospital admission, 90 d & 30,000 & 1,308 (4.4\%) & \textbf{0.888} & 0.880 & $0.008$ ($0.002$, $0.014$) & \textbf{0.428} & 0.407 \\
Hospital admission, 180 d & 30,000 & 2,038 (6.8\%) & \textbf{0.880} & 0.872 & $0.008$ ($0.003$, $0.013$) & \textbf{0.489} & 0.475 \\
Hospital admission, 365 d & 30,000 & 3,254 (10.8\%) & \textbf{0.865} & 0.842 & $0.023$ ($0.018$, $0.028$) & \textbf{0.543} & 0.486 \\
ED visit or unplanned admission, 30 d & 30,000 & 1,028 (3.4\%) & 0.811 & \textbf{0.816} & $-0.005$ ($-0.015$, $0.004$) & 0.246 & \textbf{0.257} \\
ED visit or unplanned admission, 90 d & 30,000 & 2,365 (7.9\%) & 0.816 & \textbf{0.821} & $-0.005$ ($-0.011$, $<0.001$) & 0.382 & \textbf{0.396} \\
ED visit or unplanned admission, 180 d & 30,000 & 3,741 (12.5\%) & 0.807 & \textbf{0.811} & $-0.004$ ($-0.008$, $0.001$) & 0.460 & \textbf{0.470} \\
ED visit or unplanned admission, 365 d & 30,000 & 5,957 (19.9\%) & \textbf{0.804} & 0.779 & $0.025$ ($0.020$, $0.030$) & \textbf{0.555} & 0.513 \\
\addlinespace[2pt]\multicolumn{8}{@{}l}{\textit{Office visit at 24 hours}}\\[1pt]
ED visit or admission, 30 d & 30,000 & 1,131 (3.8\%) & 0.849 & \textbf{0.852} & $-0.003$ ($-0.011$, $0.004$) & \textbf{0.307} & 0.294 \\
ED visit or admission, 90 d & 30,000 & 2,626 (8.8\%) & \textbf{0.831} & 0.830 & $0.001$ ($-0.004$, $0.006$) & \textbf{0.423} & 0.420 \\
ED visit or admission, 180 d & 30,000 & 4,223 (14.1\%) & \textbf{0.821} & 0.820 & $<0.001$ ($-0.004$, $0.005$) & 0.508 & 0.508 \\
ED visit or admission, 365 d & 30,000 & 6,562 (21.9\%) & \textbf{0.810} & 0.791 & $0.019$ ($0.014$, $0.024$) & \textbf{0.593} & 0.559 \\
ED visit, 30 d & 30,000 & 912 (3.0\%) & 0.827 & \textbf{0.836} & $-0.009$ ($-0.018$, $>-0.001$) & \textbf{0.208} & 0.204 \\
ED visit, 90 d & 30,000 & 2,158 (7.2\%) & 0.819 & \textbf{0.825} & $-0.006$ ($-0.012$, $>-0.001$) & 0.336 & \textbf{0.351} \\
ED visit, 180 d & 30,000 & 3,590 (12.0\%) & 0.810 & \textbf{0.816} & $-0.005$ ($-0.010$, $>-0.001$) & 0.428 & \textbf{0.446} \\
ED visit, 365 d & 30,000 & 5,698 (19.0\%) & \textbf{0.805} & 0.791 & $0.014$ ($0.009$, $0.019$) & \textbf{0.528} & 0.522 \\
Hospital admission, 30 d & 30,000 & 585 (1.9\%) & \textbf{0.920} & 0.913 & $0.007$ ($-0.001$, $0.016$) & \textbf{0.361} & 0.319 \\
Hospital admission, 90 d & 30,000 & 1,365 (4.5\%) & \textbf{0.906} & 0.895 & $0.011$ ($0.006$, $0.016$) & \textbf{0.456} & 0.430 \\
Hospital admission, 180 d & 30,000 & 2,155 (7.2\%) & \textbf{0.893} & 0.884 & $0.009$ ($0.005$, $0.014$) & \textbf{0.520} & 0.497 \\
Hospital admission, 365 d & 30,000 & 3,446 (11.5\%) & \textbf{0.875} & 0.856 & $0.018$ ($0.013$, $0.023$) & \textbf{0.570} & 0.525 \\
ED visit or unplanned admission, 30 d & 30,000 & 996 (3.3\%) & 0.839 & \textbf{0.846} & $-0.007$ ($-0.015$, $0.001$) & \textbf{0.264} & 0.263 \\
ED visit or unplanned admission, 90 d & 30,000 & 2,337 (7.8\%) & 0.827 & \textbf{0.833} & $-0.005$ ($-0.011$, $>-0.001$) & 0.392 & \textbf{0.402} \\
ED visit or unplanned admission, 180 d & 30,000 & 3,853 (12.8\%) & 0.819 & \textbf{0.823} & $-0.004$ ($-0.009$, $<0.001$) & 0.484 & \textbf{0.492} \\
ED visit or unplanned admission, 365 d & 30,000 & 6,077 (20.3\%) & \textbf{0.810} & 0.797 & $0.013$ ($0.008$, $0.017$) & \textbf{0.568} & 0.550 \\
\bottomrule\end{tabular*}\par\endgroup
{\footnotesize Columns show paired entries, events, mean AUCs, ETHOS minus Mix6 with paired 95\% confidence intervals and average precision (AP) for ETHOS (E) and Mix6 (M). Death also counts for all office outcomes, ED re-presentation, ICU admission and readmission after hospital discharge. The ED critical outcome is ICU admission or death within 12 hours of ED arrival. Event percentages use all N paired entries across starts, including repeats. AUC and AP weight starts equally. Differences use unrounded values. Bold marks the higher displayed AUC or AP regardless of statistical significance. Ties are unmarked.\par}
\sheading{Supplementary Table 2b. Discrimination (Held-out patients)}
\par\noindent\begingroup\setlength{\tabcolsep}{2pt}\renewcommand{\arraystretch}{1.16}\fontsize{8.35}{9.9}\selectfont
\begin{tabular*}{\linewidth}{@{\extracolsep{\fill}}lrrrrrrr@{}}\toprule
\textbf{Outcome} & \textbf{N} & \textbf{Events, n (\%)} & \textbf{ETHOS} & \textbf{Mix6} & \textbf{AUC difference (95\% CI)} & \textbf{AP E} & \textbf{AP M} \\
\midrule
\addlinespace[2pt]\multicolumn{8}{@{}l}{\textit{Emergency and hospital care}}\\[1pt]
Hospital admission from ED & 10,931 & 1,851 (16.9\%) & \textbf{0.875} & 0.845 & $0.030$ ($0.017$, $0.042$) & \textbf{0.629} & 0.598 \\
ED critical outcome, 12 h & 10,922 & 137 (1.3\%) & \textbf{0.941} & 0.899 & $0.042$ ($>-0.001$, $0.082$) & \textbf{0.544} & 0.438 \\
ED re-presentation, 72 h & 9,520 & 444 (4.7\%) & 0.711 & \textbf{0.731} & $-0.020$ ($-0.062$, $0.019$) & 0.139 & \textbf{0.152} \\
In-hospital mortality & 4,771 & 52 (1.1\%) & \textbf{0.965} & 0.961 & $0.004$ ($-0.015$, $0.024$) & \textbf{0.246} & 0.215 \\
ICU admission & 4,652 & 327 (7.0\%) & \textbf{0.919} & 0.914 & $0.005$ ($-0.010$, $0.021$) & \textbf{0.655} & 0.638 \\
ICU mortality & 764 & 64 (8.4\%) & \textbf{0.879} & 0.827 & $0.052$ ($0.005$, $0.104$) & \textbf{0.396} & 0.249 \\
ICU readmission & 634 & 124 (19.6\%) & \textbf{0.913} & 0.893 & $0.020$ ($-0.025$, $0.066$) & \textbf{0.827} & 0.736 \\
All-cause readmission, 30 d & 4,512 & 821 (18.2\%) & \textbf{0.843} & 0.823 & $0.020$ ($0.002$, $0.039$) & \textbf{0.601} & 0.565 \\
All-cause readmission, 90 d & 4,100 & 1,072 (26.1\%) & 0.822 & \textbf{0.832} & $-0.010$ ($-0.026$, $0.006$) & 0.640 & \textbf{0.649} \\
Unplanned readmission, 30 d & 4,512 & 690 (15.3\%) & \textbf{0.827} & 0.816 & $0.011$ ($-0.008$, $0.031$) & \textbf{0.523} & 0.502 \\
Unplanned readmission, 90 d & 4,100 & 921 (22.5\%) & 0.825 & \textbf{0.831} & $-0.006$ ($-0.024$, $0.012$) & 0.587 & \textbf{0.597} \\
\addlinespace[2pt]\multicolumn{8}{@{}l}{\textit{Office visit at start}}\\[1pt]
ED visit or admission, 30 d & 30,000 & 819 (2.7\%) & \textbf{0.794} & 0.779 & $0.015$ ($-0.005$, $0.034$) & \textbf{0.205} & 0.197 \\
ED visit or admission, 90 d & 30,000 & 1,833 (6.1\%) & \textbf{0.798} & 0.794 & $0.004$ ($-0.007$, $0.016$) & 0.321 & \textbf{0.330} \\
ED visit or admission, 180 d & 30,000 & 2,894 (9.6\%) & \textbf{0.791} & 0.789 & $0.002$ ($-0.009$, $0.014$) & 0.400 & \textbf{0.403} \\
ED visit or admission, 365 d & 28,748 & 4,489 (15.6\%) & \textbf{0.786} & 0.753 & $0.033$ ($0.021$, $0.045$) & \textbf{0.483} & 0.431 \\
ED visit, 30 d & 30,000 & 687 (2.3\%) & \textbf{0.783} & 0.775 & $0.007$ ($-0.014$, $0.029$) & 0.134 & \textbf{0.145} \\
ED visit, 90 d & 30,000 & 1,542 (5.1\%) & \textbf{0.793} & 0.789 & $0.004$ ($-0.009$, $0.018$) & 0.236 & \textbf{0.263} \\
ED visit, 180 d & 30,000 & 2,472 (8.2\%) & \textbf{0.788} & 0.784 & $0.004$ ($-0.008$, $0.016$) & 0.328 & \textbf{0.345} \\
ED visit, 365 d & 28,748 & 3,873 (13.5\%) & \textbf{0.786} & 0.755 & $0.031$ ($0.019$, $0.044$) & \textbf{0.432} & 0.396 \\
Hospital admission, 30 d & 30,000 & 359 (1.2\%) & \textbf{0.884} & 0.874 & $0.010$ ($-0.010$, $0.030$) & \textbf{0.271} & 0.218 \\
Hospital admission, 90 d & 30,000 & 859 (2.9\%) & \textbf{0.878} & 0.871 & $0.007$ ($-0.006$, $0.021$) & \textbf{0.374} & 0.343 \\
Hospital admission, 180 d & 30,000 & 1,314 (4.4\%) & \textbf{0.880} & 0.869 & $0.011$ ($<0.001$, $0.022$) & \textbf{0.432} & 0.402 \\
Hospital admission, 365 d & 28,748 & 2,147 (7.5\%) & \textbf{0.851} & 0.824 & $0.028$ ($0.015$, $0.040$) & \textbf{0.457} & 0.402 \\
ED visit or unplanned admission, 30 d & 30,000 & 739 (2.5\%) & \textbf{0.789} & 0.782 & $0.007$ ($-0.012$, $0.027$) & \textbf{0.180} & 0.174 \\
ED visit or unplanned admission, 90 d & 30,000 & 1,664 (5.5\%) & \textbf{0.796} & 0.795 & $0.002$ ($-0.010$, $0.015$) & 0.302 & \textbf{0.317} \\
ED visit or unplanned admission, 180 d & 30,000 & 2,650 (8.8\%) & \textbf{0.792} & 0.790 & $0.002$ ($-0.009$, $0.013$) & 0.388 & \textbf{0.397} \\
ED visit or unplanned admission, 365 d & 28,748 & 4,201 (14.6\%) & \textbf{0.788} & 0.758 & $0.030$ ($0.018$, $0.041$) & \textbf{0.472} & 0.418 \\
\addlinespace[2pt]\multicolumn{8}{@{}l}{\textit{Office visit at 24 hours}}\\[1pt]
ED visit or admission, 30 d & 30,000 & 740 (2.5\%) & \textbf{0.838} & 0.823 & $0.015$ ($-0.002$, $0.033$) & \textbf{0.236} & 0.224 \\
ED visit or admission, 90 d & 30,000 & 1,747 (5.8\%) & \textbf{0.820} & 0.816 & $0.005$ ($-0.007$, $0.016$) & 0.346 & \textbf{0.349} \\
ED visit or admission, 180 d & 30,000 & 2,822 (9.4\%) & 0.804 & \textbf{0.808} & $-0.004$ ($-0.013$, $0.006$) & 0.416 & \textbf{0.417} \\
ED visit or admission, 365 d & 28,731 & 4,421 (15.4\%) & \textbf{0.794} & 0.768 & $0.026$ ($0.015$, $0.037$) & \textbf{0.491} & 0.443 \\
ED visit, 30 d & 30,000 & 602 (2.0\%) & \textbf{0.823} & 0.805 & $0.019$ ($-0.003$, $0.041$) & 0.142 & \textbf{0.161} \\
ED visit, 90 d & 30,000 & 1,446 (4.8\%) & \textbf{0.813} & 0.808 & $0.005$ ($-0.008$, $0.018$) & 0.252 & \textbf{0.274} \\
ED visit, 180 d & 30,000 & 2,393 (8.0\%) & 0.796 & \textbf{0.799} & $-0.002$ ($-0.013$, $0.009$) & 0.337 & \textbf{0.359} \\
ED visit, 365 d & 28,731 & 3,806 (13.2\%) & \textbf{0.790} & 0.766 & $0.023$ ($0.012$, $0.035$) & \textbf{0.431} & 0.411 \\
Hospital admission, 30 d & 30,000 & 341 (1.1\%) & \textbf{0.924} & 0.904 & $0.020$ ($0.001$, $0.041$) & \textbf{0.330} & 0.278 \\
Hospital admission, 90 d & 30,000 & 839 (2.8\%) & \textbf{0.898} & 0.889 & $0.010$ ($-0.002$, $0.022$) & \textbf{0.407} & 0.378 \\
Hospital admission, 180 d & 30,000 & 1,299 (4.3\%) & \textbf{0.893} & 0.885 & $0.008$ ($-0.001$, $0.017$) & \textbf{0.463} & 0.437 \\
Hospital admission, 365 d & 28,731 & 2,129 (7.4\%) & \textbf{0.865} & 0.844 & $0.022$ ($0.010$, $0.033$) & \textbf{0.485} & 0.427 \\
ED visit or unplanned admission, 30 d & 30,000 & 660 (2.2\%) & \textbf{0.834} & 0.818 & $0.015$ ($-0.004$, $0.035$) & 0.207 & 0.207 \\
ED visit or unplanned admission, 90 d & 30,000 & 1,576 (5.3\%) & \textbf{0.818} & 0.817 & $0.002$ ($-0.009$, $0.013$) & 0.326 & \textbf{0.336} \\
ED visit or unplanned admission, 180 d & 30,000 & 2,577 (8.6\%) & 0.803 & \textbf{0.805} & $-0.002$ ($-0.012$, $0.009$) & 0.401 & \textbf{0.410} \\
ED visit or unplanned admission, 365 d & 28,731 & 4,135 (14.4\%) & \textbf{0.795} & 0.776 & $0.019$ ($0.008$, $0.030$) & \textbf{0.477} & 0.446 \\
\bottomrule\end{tabular*}\par\endgroup
{\footnotesize Columns show paired entries, events, mean AUCs, ETHOS minus Mix6 with paired 95\% confidence intervals and average precision (AP) for ETHOS (E) and Mix6 (M). Death also counts for all office outcomes, ED re-presentation, ICU admission and readmission after hospital discharge. The ED critical outcome is ICU admission or death within 12 hours of ED arrival. Event percentages use all N paired entries across starts, including repeats. AUC and AP weight starts equally. Differences use unrounded values. Bold marks the higher displayed AUC or AP regardless of statistical significance. Ties are unmarked.\par}
\sheading{Supplementary Table 2c. Discrimination (CDH)}
\par\noindent\begingroup\setlength{\tabcolsep}{2pt}\renewcommand{\arraystretch}{1.16}\fontsize{8.35}{9.9}\selectfont
\begin{tabular*}{\linewidth}{@{\extracolsep{\fill}}lrrrrrrr@{}}\toprule
\textbf{Outcome} & \textbf{N} & \textbf{Events, n (\%)} & \textbf{ETHOS} & \textbf{Mix6} & \textbf{AUC difference (95\% CI)} & \textbf{AP E} & \textbf{AP M} \\
\midrule
\addlinespace[2pt]\multicolumn{8}{@{}l}{\textit{Emergency and hospital care}}\\[1pt]
Hospital admission from ED & 30,000 & 3,695 (12.3\%) & \textbf{0.879} & 0.817 & $0.062$ ($0.054$, $0.071$) & \textbf{0.570} & 0.503 \\
ED critical outcome, 12 h & 30,000 & 376 (1.3\%) & \textbf{0.937} & 0.872 & $0.065$ ($0.041$, $0.088$) & \textbf{0.445} & 0.249 \\
ED re-presentation, 72 h & 30,000 & 1,313 (4.4\%) & 0.666 & \textbf{0.673} & $-0.007$ ($-0.026$, $0.012$) & \textbf{0.089} & 0.083 \\
In-hospital mortality & 21,357 & 315 (1.5\%) & \textbf{0.943} & 0.936 & $0.007$ ($-0.015$, $0.031$) & \textbf{0.462} & 0.348 \\
ICU admission & 20,809 & 1,388 (6.7\%) & \textbf{0.913} & 0.896 & $0.017$ ($0.006$, $0.029$) & \textbf{0.640} & 0.578 \\
ICU mortality & 2,706 & 176 (6.5\%) & \textbf{0.894} & 0.811 & $0.083$ ($0.044$, $0.123$) & \textbf{0.423} & 0.319 \\
ICU readmission & 1,710 & 116 (6.8\%) & \textbf{0.832} & 0.749 & $0.083$ ($0.019$, $0.144$) & \textbf{0.613} & 0.326 \\
All-cause readmission, 30 d & 19,943 & 2,563 (12.9\%) & 0.780 & \textbf{0.781} & $>-0.001$ ($-0.013$, $0.011$) & 0.341 & \textbf{0.400} \\
All-cause readmission, 90 d & 18,174 & 3,872 (21.3\%) & 0.789 & \textbf{0.797} & $-0.008$ ($-0.017$, $0.003$) & 0.494 & \textbf{0.534} \\
Unplanned readmission, 30 d & 19,943 & 2,526 (12.7\%) & \textbf{0.787} & 0.786 & $0.002$ ($-0.010$, $0.013$) & 0.347 & \textbf{0.403} \\
Unplanned readmission, 90 d & 18,174 & 3,828 (21.1\%) & 0.794 & \textbf{0.803} & $-0.009$ ($-0.019$, $<0.001$) & 0.499 & \textbf{0.538} \\
\addlinespace[2pt]\multicolumn{8}{@{}l}{\textit{Office visit at start}}\\[1pt]
ED visit or admission, 30 d & 30,000 & 1,162 (3.9\%) & 0.751 & \textbf{0.752} & $-0.001$ ($-0.011$, $0.009$) & 0.168 & \textbf{0.169} \\
ED visit or admission, 90 d & 30,000 & 2,593 (8.6\%) & 0.764 & \textbf{0.768} & $-0.004$ ($-0.011$, $0.002$) & 0.307 & \textbf{0.314} \\
ED visit or admission, 180 d & 30,000 & 4,304 (14.3\%) & 0.761 & \textbf{0.769} & $-0.008$ ($-0.013$, $-0.002$) & 0.412 & \textbf{0.420} \\
ED visit or admission, 365 d & 30,000 & 6,883 (22.9\%) & \textbf{0.761} & 0.757 & $0.004$ ($-0.002$, $0.010$) & \textbf{0.537} & 0.518 \\
ED visit, 30 d & 30,000 & 1,126 (3.8\%) & 0.744 & \textbf{0.750} & $-0.006$ ($-0.015$, $0.004$) & 0.144 & \textbf{0.158} \\
ED visit, 90 d & 30,000 & 2,533 (8.4\%) & 0.762 & \textbf{0.770} & $-0.008$ ($-0.014$, $-0.001$) & 0.292 & \textbf{0.305} \\
ED visit, 180 d & 30,000 & 4,207 (14.0\%) & 0.761 & \textbf{0.769} & $-0.008$ ($-0.014$, $-0.003$) & 0.401 & \textbf{0.410} \\
ED visit, 365 d & 30,000 & 6,691 (22.3\%) & \textbf{0.764} & 0.756 & $0.007$ ($0.001$, $0.013$) & \textbf{0.531} & 0.506 \\
Hospital admission, 30 d & 30,000 & 292 (1.0\%) & 0.872 & \textbf{0.876} & $-0.004$ ($-0.018$, $0.010$) & \textbf{0.211} & 0.172 \\
Hospital admission, 90 d & 30,000 & 664 (2.2\%) & \textbf{0.886} & 0.876 & $0.010$ ($0.002$, $0.018$) & \textbf{0.303} & 0.259 \\
Hospital admission, 180 d & 30,000 & 1,155 (3.9\%) & \textbf{0.880} & 0.874 & $0.006$ ($>-0.001$, $0.012$) & \textbf{0.361} & 0.332 \\
Hospital admission, 365 d & 30,000 & 2,118 (7.1\%) & \textbf{0.867} & 0.848 & $0.018$ ($0.012$, $0.025$) & \textbf{0.437} & 0.374 \\
ED visit or unplanned admission, 30 d & 30,000 & 1,150 (3.8\%) & 0.748 & \textbf{0.754} & $-0.006$ ($-0.017$, $0.004$) & 0.164 & \textbf{0.175} \\
ED visit or unplanned admission, 90 d & 30,000 & 2,570 (8.6\%) & 0.764 & \textbf{0.772} & $-0.008$ ($-0.014$, $-0.001$) & 0.306 & \textbf{0.315} \\
ED visit or unplanned admission, 180 d & 30,000 & 4,271 (14.2\%) & 0.762 & \textbf{0.770} & $-0.008$ ($-0.014$, $-0.003$) & 0.412 & \textbf{0.420} \\
ED visit or unplanned admission, 365 d & 30,000 & 6,836 (22.8\%) & \textbf{0.763} & 0.755 & $0.008$ ($0.002$, $0.015$) & \textbf{0.538} & 0.508 \\
\addlinespace[2pt]\multicolumn{8}{@{}l}{\textit{Office visit at 24 hours}}\\[1pt]
ED visit or admission, 30 d & 30,000 & 1,033 (3.4\%) & 0.776 & \textbf{0.784} & $-0.007$ ($-0.017$, $0.003$) & 0.181 & 0.181 \\
ED visit or admission, 90 d & 30,000 & 2,453 (8.2\%) & 0.775 & \textbf{0.782} & $-0.008$ ($-0.014$, $>-0.001$) & 0.314 & \textbf{0.323} \\
ED visit or admission, 180 d & 30,000 & 4,171 (13.9\%) & 0.768 & \textbf{0.774} & $-0.006$ ($-0.012$, $>-0.001$) & 0.411 & \textbf{0.419} \\
ED visit or admission, 365 d & 30,000 & 6,785 (22.6\%) & \textbf{0.765} & 0.764 & $<0.001$ ($-0.005$, $0.007$) & \textbf{0.535} & 0.522 \\
ED visit, 30 d & 30,000 & 990 (3.3\%) & 0.768 & \textbf{0.782} & $-0.013$ ($-0.024$, $-0.002$) & 0.147 & \textbf{0.164} \\
ED visit, 90 d & 30,000 & 2,385 (8.0\%) & 0.772 & \textbf{0.784} & $-0.012$ ($-0.019$, $-0.005$) & 0.294 & \textbf{0.315} \\
ED visit, 180 d & 30,000 & 4,064 (13.5\%) & 0.766 & \textbf{0.777} & $-0.010$ ($-0.016$, $-0.004$) & 0.399 & \textbf{0.410} \\
ED visit, 365 d & 30,000 & 6,586 (22.0\%) & \textbf{0.767} & 0.765 & $0.002$ ($-0.004$, $0.008$) & \textbf{0.528} & 0.517 \\
Hospital admission, 30 d & 30,000 & 280 (0.9\%) & 0.896 & \textbf{0.899} & $-0.003$ ($-0.016$, $0.010$) & \textbf{0.247} & 0.188 \\
Hospital admission, 90 d & 30,000 & 652 (2.2\%) & \textbf{0.900} & 0.891 & $0.008$ ($<0.001$, $0.016$) & \textbf{0.334} & 0.265 \\
Hospital admission, 180 d & 30,000 & 1,148 (3.8\%) & \textbf{0.887} & 0.879 & $0.009$ ($0.003$, $0.015$) & \textbf{0.380} & 0.329 \\
Hospital admission, 365 d & 30,000 & 2,107 (7.0\%) & \textbf{0.873} & 0.857 & $0.016$ ($0.010$, $0.022$) & \textbf{0.454} & 0.393 \\
ED visit or unplanned admission, 30 d & 30,000 & 1,021 (3.4\%) & 0.775 & \textbf{0.785} & $-0.011$ ($-0.021$, $<0.001$) & 0.178 & \textbf{0.186} \\
ED visit or unplanned admission, 90 d & 30,000 & 2,429 (8.1\%) & 0.774 & \textbf{0.786} & $-0.012$ ($-0.019$, $-0.005$) & 0.310 & \textbf{0.328} \\
ED visit or unplanned admission, 180 d & 30,000 & 4,135 (13.8\%) & 0.768 & \textbf{0.778} & $-0.010$ ($-0.015$, $-0.004$) & 0.410 & \textbf{0.422} \\
ED visit or unplanned admission, 365 d & 30,000 & 6,733 (22.4\%) & 0.767 & \textbf{0.768} & $>-0.001$ ($-0.006$, $0.005$) & \textbf{0.537} & 0.528 \\
\bottomrule\end{tabular*}\par\endgroup
{\footnotesize Columns show paired entries, events, mean AUCs, ETHOS minus Mix6 with paired 95\% confidence intervals and average precision (AP) for ETHOS (E) and Mix6 (M). Death also counts for all office outcomes, ED re-presentation, ICU admission and readmission after hospital discharge. The ED critical outcome is ICU admission or death within 12 hours of ED arrival. Event percentages use all N paired entries across starts, including repeats. AUC and AP weight starts equally. Differences use unrounded values. Bold marks the higher displayed AUC or AP regardless of statistical significance. Ties are unmarked.\par}
\sheading{Supplementary Table 3a. Risk estimates and calibration (Returning patients)}
\par\noindent\begingroup\setlength{\tabcolsep}{2pt}\renewcommand{\arraystretch}{1.16}\fontsize{8.5}{10.05}\selectfont
\begin{tabular*}{\linewidth}{@{\extracolsep{\fill}}lrrrrrrrr@{}}\toprule
\textbf{Outcome} & \textbf{Obs.} & \textbf{Risk E} & \textbf{Risk M} & \textbf{BS E} & \textbf{BS M} & \textbf{Slope E} & \textbf{Slope M} & \textbf{Unres.} \\
\midrule
\addlinespace[2pt]\multicolumn{9}{@{}l}{\textit{Emergency and hospital care}}\\[1pt]
Hospital admission from ED & 20.5 & 18.3 & 20.7 & \textbf{0.102} & 0.104 & 0.97 & 1.08 & 0.15 \\
ED critical outcome, 12 h & 1.8 & 1.9 & 1.9 & \textbf{0.011} & 0.013 & 1.07 & 1.09 & 0.06 \\
ED re-presentation, 72 h & 5.5 & 8.2 & 5.5 & 0.047 & \textbf{0.046} & 0.99 & 1.05 & 0.17 \\
In-hospital mortality & 1.9 & 2.3 & 2.1 & 0.014 & 0.014 & 1.04 & 1.06 & 7.74 \\
ICU admission & 7.3 & 8.9 & 7.8 & \textbf{0.041} & 0.042 & 1.09 & 1.14 & 4.10 \\
ICU mortality & 6.3 & 7.2 & 7.4 & \textbf{0.046} & 0.047 & 1.01 & 1.02 & 16.82 \\
ICU readmission & 18.5 & 22.9 & 18.3 & \textbf{0.062} & 0.072 & 0.99 & 1.08 & 10.91 \\
All-cause readmission, 30 d & 21.4 & 26.0 & 21.6 & 0.123 & 0.123 & 0.96 & 1.12 & 2.50 \\
All-cause readmission, 90 d & 31.6 & 39.7 & 34.6 & 0.159 & \textbf{0.152} & 0.94 & 1.01 & 3.02 \\
Unplanned readmission, 30 d & 17.2 & 22.3 & 17.3 & 0.112 & \textbf{0.110} & 0.89 & 1.10 & 3.25 \\
Unplanned readmission, 90 d & 26.8 & 35.4 & 29.5 & 0.151 & \textbf{0.142} & 0.89 & 1.01 & 4.87 \\
\addlinespace[2pt]\multicolumn{9}{@{}l}{\textit{Office visit at start}}\\[1pt]
ED visit or admission, 30 d & 3.9 & 5.5 & 4.0 & 0.033 & \textbf{0.032} & 1.03 & 1.03 & 0.04 \\
ED visit or admission, 90 d & 8.9 & 13.1 & 9.5 & 0.068 & \textbf{0.066} & 1.07 & 1.02 & 0.19 \\
ED visit or admission, 180 d & 13.8 & 22.7 & 18.8 & 0.104 & \textbf{0.098} & 1.03 & 0.92 & 0.69 \\
ED visit or admission, 365 d & 21.5 & 39.2 & 41.7 & \textbf{0.165} & 0.195 & 0.93 & 0.68 & 3.16 \\
ED visit, 30 d & 3.2 & 4.6 & 3.2 & 0.028 & 0.028 & 1.02 & 1.03 & 0.23 \\
ED visit, 90 d & 7.3 & 11.2 & 8.1 & 0.060 & \textbf{0.057} & 1.06 & 1.02 & 0.89 \\
ED visit, 180 d & 11.7 & 19.8 & 16.2 & 0.095 & \textbf{0.088} & 1.01 & 0.91 & 2.19 \\
ED visit, 365 d & 18.7 & 35.0 & 38.6 & \textbf{0.151} & 0.185 & 0.91 & 0.67 & 6.39 \\
Hospital admission, 30 d & 1.9 & 2.2 & 2.0 & 0.015 & 0.015 & 1.04 & 1.05 & 0.05 \\
Hospital admission, 90 d & 4.4 & 5.8 & 4.7 & 0.032 & 0.032 & 1.02 & 1.03 & 0.25 \\
Hospital admission, 180 d & 6.8 & 10.6 & 8.8 & 0.049 & \textbf{0.048} & 1.01 & 1.08 & 1.04 \\
Hospital admission, 365 d & 10.8 & 20.1 & 23.7 & \textbf{0.083} & 0.107 & 0.92 & 0.77 & 5.32 \\
ED visit or unplanned admission, 30 d & 3.4 & 5.0 & 3.5 & 0.030 & \textbf{0.029} & 1.01 & 1.04 & 0.15 \\
ED visit or unplanned admission, 90 d & 7.9 & 11.9 & 8.7 & 0.062 & \textbf{0.059} & 1.05 & 1.02 & 0.61 \\
ED visit or unplanned admission, 180 d & 12.5 & 20.8 & 17.1 & 0.097 & \textbf{0.091} & 1.01 & 0.91 & 1.65 \\
ED visit or unplanned admission, 365 d & 19.9 & 36.6 & 40.5 & \textbf{0.155} & 0.194 & 0.91 & 0.64 & 5.35 \\
\addlinespace[2pt]\multicolumn{9}{@{}l}{\textit{Office visit at 24 hours}}\\[1pt]
ED visit or admission, 30 d & 3.8 & 6.2 & 3.9 & 0.032 & \textbf{0.031} & 1.10 & 1.06 & 0.09 \\
ED visit or admission, 90 d & 8.8 & 14.1 & 9.7 & 0.068 & \textbf{0.064} & 1.07 & 1.03 & 0.28 \\
ED visit or admission, 180 d & 14.1 & 23.8 & 18.7 & 0.105 & \textbf{0.097} & 1.03 & 0.93 & 0.91 \\
ED visit or admission, 365 d & 21.9 & 40.3 & 41.0 & \textbf{0.166} & 0.186 & 0.91 & 0.74 & 3.86 \\
ED visit, 30 d & 3.0 & 5.1 & 3.1 & 0.028 & \textbf{0.027} & 1.07 & 1.05 & 0.37 \\
ED visit, 90 d & 7.2 & 12.0 & 8.1 & 0.060 & \textbf{0.056} & 1.05 & 1.01 & 1.18 \\
ED visit, 180 d & 12.0 & 20.6 & 15.6 & 0.096 & \textbf{0.087} & 1.00 & 0.93 & 2.71 \\
ED visit, 365 d & 19.0 & 36.0 & 36.1 & \textbf{0.154} & 0.166 & 0.87 & 0.80 & 7.51 \\
Hospital admission, 30 d & 1.9 & 2.8 & 2.0 & \textbf{0.015} & 0.016 & 1.13 & 1.10 & 0.10 \\
Hospital admission, 90 d & 4.5 & 6.6 & 4.9 & 0.033 & 0.033 & 1.08 & 1.04 & 0.37 \\
Hospital admission, 180 d & 7.2 & 11.6 & 9.2 & 0.051 & \textbf{0.050} & 1.04 & 0.99 & 1.36 \\
Hospital admission, 365 d & 11.5 & 21.3 & 23.8 & \textbf{0.085} & 0.105 & 0.91 & 0.78 & 6.50 \\
ED visit or unplanned admission, 30 d & 3.3 & 5.6 & 3.4 & 0.029 & \textbf{0.028} & 1.06 & 1.06 & 0.26 \\
ED visit or unplanned admission, 90 d & 7.8 & 12.8 & 8.5 & 0.062 & \textbf{0.058} & 1.05 & 1.02 & 0.83 \\
ED visit or unplanned admission, 180 d & 12.8 & 21.7 & 17.0 & 0.098 & \textbf{0.090} & 1.01 & 0.93 & 2.07 \\
ED visit or unplanned admission, 365 d & 20.3 & 37.6 & 37.3 & \textbf{0.157} & 0.169 & 0.88 & 0.75 & 6.35 \\
\bottomrule\end{tabular*}\par\endgroup
{\footnotesize Observed frequency (Obs.) and predicted risks are percentages. BS, Brier score. Bold marks the lower displayed BS regardless of statistical significance. Ties are unmarked. E, ETHOS. M, Mix6. Slopes are from logistic calibration models. Unres., mean percentage of simulations per assessment with an unresolved outcome. Each statistic is averaged over study starts. Outcome definitions and paired denominators follow Supplementary Table 2.\par}
\sheading{Supplementary Table 3b. Risk estimates and calibration (Held-out patients)}
\par\noindent\begingroup\setlength{\tabcolsep}{2pt}\renewcommand{\arraystretch}{1.16}\fontsize{8.5}{10.05}\selectfont
\begin{tabular*}{\linewidth}{@{\extracolsep{\fill}}lrrrrrrrr@{}}\toprule
\textbf{Outcome} & \textbf{Obs.} & \textbf{Risk E} & \textbf{Risk M} & \textbf{BS E} & \textbf{BS M} & \textbf{Slope E} & \textbf{Slope M} & \textbf{Unres.} \\
\midrule
\addlinespace[2pt]\multicolumn{9}{@{}l}{\textit{Emergency and hospital care}}\\[1pt]
Hospital admission from ED & 16.9 & 14.9 & 17.9 & \textbf{0.096} & 0.100 & 0.89 & 0.98 & 0.13 \\
ED critical outcome, 12 h & 1.3 & 1.8 & 2.0 & \textbf{0.008} & 0.009 & 1.03 & 1.09 & 0.06 \\
ED re-presentation, 72 h & 4.7 & 7.6 & 4.7 & 0.045 & \textbf{0.043} & 0.77 & 0.93 & 0.19 \\
In-hospital mortality & 1.1 & 1.5 & 1.5 & 0.010 & 0.010 & 1.10 & 1.14 & 5.90 \\
ICU admission & 7.0 & 8.2 & 8.2 & \textbf{0.039} & 0.040 & 1.10 & 1.18 & 2.82 \\
ICU mortality & 8.4 & 7.8 & 7.1 & \textbf{0.063} & 0.071 & 0.93 & 0.80 & 19.27 \\
ICU readmission & 19.5 & 24.2 & 19.8 & \textbf{0.073} & 0.086 & 0.94 & 0.99 & 13.02 \\
All-cause readmission, 30 d & 18.2 & 22.6 & 17.4 & \textbf{0.108} & 0.113 & 0.96 & 1.12 & 2.37 \\
All-cause readmission, 90 d & 26.2 & 35.1 & 27.6 & 0.151 & \textbf{0.139} & 0.86 & 1.09 & 2.91 \\
Unplanned readmission, 30 d & 15.3 & 19.4 & 13.7 & \textbf{0.101} & 0.103 & 0.89 & 1.13 & 3.07 \\
Unplanned readmission, 90 d & 22.5 & 31.2 & 22.7 & 0.141 & \textbf{0.129} & 0.83 & 1.10 & 4.69 \\
\addlinespace[2pt]\multicolumn{9}{@{}l}{\textit{Office visit at start}}\\[1pt]
ED visit or admission, 30 d & 2.7 & 4.9 & 2.7 & 0.025 & \textbf{0.024} & 1.01 & 1.01 & 0.04 \\
ED visit or admission, 90 d & 6.1 & 11.8 & 6.4 & 0.054 & \textbf{0.049} & 1.05 & 1.02 & 0.18 \\
ED visit or admission, 180 d & 9.6 & 20.8 & 12.8 & 0.089 & \textbf{0.074} & 1.05 & 0.93 & 0.68 \\
ED visit or admission, 365 d & 15.6 & 36.7 & 32.0 & 0.158 & \textbf{0.156} & 0.98 & 0.66 & 3.27 \\
ED visit, 30 d & 2.3 & 4.2 & 2.2 & 0.022 & \textbf{0.021} & 0.97 & 0.98 & 0.19 \\
ED visit, 90 d & 5.1 & 9.9 & 5.4 & 0.048 & \textbf{0.043} & 1.03 & 0.99 & 0.83 \\
ED visit, 180 d & 8.2 & 17.6 & 10.9 & 0.077 & \textbf{0.066} & 1.04 & 0.90 & 2.18 \\
ED visit, 365 d & 13.5 & 31.8 & 28.9 & \textbf{0.136} & 0.144 & 0.98 & 0.64 & 6.75 \\
Hospital admission, 30 d & 1.2 & 1.7 & 1.2 & 0.010 & 0.010 & 1.13 & 1.14 & 0.04 \\
Hospital admission, 90 d & 2.9 & 4.8 & 2.9 & 0.023 & 0.023 & 1.08 & 1.07 & 0.23 \\
Hospital admission, 180 d & 4.4 & 9.1 & 5.7 & 0.037 & \textbf{0.033} & 1.10 & 1.13 & 0.96 \\
Hospital admission, 365 d & 7.5 & 18.1 & 16.3 & \textbf{0.071} & 0.074 & 0.99 & 0.77 & 5.23 \\
ED visit or unplanned admission, 30 d & 2.5 & 4.5 & 2.4 & 0.023 & \textbf{0.022} & 0.99 & 1.00 & 0.14 \\
ED visit or unplanned admission, 90 d & 5.5 & 10.5 & 5.8 & 0.049 & \textbf{0.045} & 1.03 & 1.00 & 0.64 \\
ED visit or unplanned admission, 180 d & 8.8 & 18.6 & 11.5 & 0.080 & \textbf{0.068} & 1.04 & 0.92 & 1.75 \\
ED visit or unplanned admission, 365 d & 14.6 & 33.6 & 30.7 & \textbf{0.143} & 0.153 & 0.97 & 0.62 & 5.78 \\
\addlinespace[2pt]\multicolumn{9}{@{}l}{\textit{Office visit at 24 hours}}\\[1pt]
ED visit or admission, 30 d & 2.5 & 5.3 & 2.4 & 0.023 & \textbf{0.021} & 1.08 & 1.06 & 0.07 \\
ED visit or admission, 90 d & 5.8 & 12.4 & 6.2 & 0.053 & \textbf{0.046} & 1.08 & 1.06 & 0.24 \\
ED visit or admission, 180 d & 9.4 & 21.4 & 12.4 & 0.089 & \textbf{0.071} & 1.05 & 0.96 & 0.79 \\
ED visit or admission, 365 d & 15.4 & 37.3 & 31.1 & 0.160 & \textbf{0.149} & 0.96 & 0.71 & 3.50 \\
ED visit, 30 d & 2.0 & 4.4 & 1.9 & 0.020 & \textbf{0.018} & 1.05 & 1.05 & 0.30 \\
ED visit, 90 d & 4.8 & 10.2 & 5.1 & 0.045 & \textbf{0.040} & 1.08 & 1.01 & 1.01 \\
ED visit, 180 d & 8.0 & 18.0 & 10.2 & 0.077 & \textbf{0.063} & 1.05 & 0.95 & 2.45 \\
ED visit, 365 d & 13.3 & 32.3 & 26.9 & 0.138 & \textbf{0.130} & 0.96 & 0.75 & 7.16 \\
Hospital admission, 30 d & 1.1 & 2.1 & 1.2 & 0.009 & 0.009 & 1.20 & 1.18 & 0.08 \\
Hospital admission, 90 d & 2.8 & 5.3 & 2.9 & 0.023 & \textbf{0.021} & 1.10 & 1.08 & 0.30 \\
Hospital admission, 180 d & 4.3 & 9.7 & 5.6 & 0.037 & \textbf{0.032} & 1.11 & 1.06 & 1.10 \\
Hospital admission, 365 d & 7.4 & 18.8 & 15.9 & 0.072 & \textbf{0.071} & 1.00 & 0.80 & 5.56 \\
ED visit or unplanned admission, 30 d & 2.2 & 4.7 & 2.1 & 0.021 & \textbf{0.019} & 1.08 & 1.08 & 0.22 \\
ED visit or unplanned admission, 90 d & 5.3 & 10.9 & 5.4 & 0.047 & \textbf{0.042} & 1.09 & 1.05 & 0.78 \\
ED visit or unplanned admission, 180 d & 8.6 & 19.0 & 11.1 & 0.079 & \textbf{0.065} & 1.06 & 0.95 & 1.98 \\
ED visit or unplanned admission, 365 d & 14.4 & 34.2 & 27.6 & 0.145 & \textbf{0.133} & 0.97 & 0.73 & 6.13 \\
\bottomrule\end{tabular*}\par\endgroup
{\footnotesize Observed frequency (Obs.) and predicted risks are percentages. BS, Brier score. Bold marks the lower displayed BS regardless of statistical significance. Ties are unmarked. E, ETHOS. M, Mix6. Slopes are from logistic calibration models. Unres., mean percentage of simulations per assessment with an unresolved outcome. Each statistic is averaged over study starts. Outcome definitions and paired denominators follow Supplementary Table 2.\par}
\sheading{Supplementary Table 3c. Risk estimates and calibration (CDH)}
\par\noindent\begingroup\setlength{\tabcolsep}{2pt}\renewcommand{\arraystretch}{1.16}\fontsize{8.5}{10.05}\selectfont
\begin{tabular*}{\linewidth}{@{\extracolsep{\fill}}lrrrrrrrr@{}}\toprule
\textbf{Outcome} & \textbf{Obs.} & \textbf{Risk E} & \textbf{Risk M} & \textbf{BS E} & \textbf{BS M} & \textbf{Slope E} & \textbf{Slope M} & \textbf{Unres.} \\
\midrule
\addlinespace[2pt]\multicolumn{9}{@{}l}{\textit{Emergency and hospital care}}\\[1pt]
Hospital admission from ED & 12.3 & 13.6 & 15.6 & \textbf{0.076} & 0.085 & 1.06 & 0.97 & 0.11 \\
ED critical outcome, 12 h & 1.3 & 1.2 & 1.6 & \textbf{0.009} & 0.011 & 1.26 & 1.05 & 0.05 \\
ED re-presentation, 72 h & 4.4 & 8.2 & 5.4 & 0.046 & \textbf{0.043} & 0.55 & 0.64 & 0.16 \\
In-hospital mortality & 1.5 & 1.6 & 0.9 & \textbf{0.010} & 0.012 & 1.18 & 1.45 & 2.77 \\
ICU admission & 6.7 & 6.6 & 5.5 & \textbf{0.037} & 0.042 & 1.08 & 1.21 & 1.31 \\
ICU mortality & 6.5 & 7.5 & 4.5 & \textbf{0.047} & 0.053 & 1.02 & 0.86 & 8.81 \\
ICU readmission & 6.8 & 11.3 & 13.0 & \textbf{0.042} & 0.063 & 0.89 & 0.78 & 5.75 \\
All-cause readmission, 30 d & 12.9 & 25.0 & 17.1 & 0.124 & \textbf{0.097} & 0.57 & 0.97 & 1.24 \\
All-cause readmission, 90 d & 21.3 & 39.6 & 26.2 & 0.180 & \textbf{0.136} & 0.66 & 1.08 & 1.62 \\
Unplanned readmission, 30 d & 12.7 & 23.9 & 15.3 & 0.119 & \textbf{0.094} & 0.58 & 1.01 & 1.39 \\
Unplanned readmission, 90 d & 21.1 & 37.7 & 23.9 & 0.172 & \textbf{0.132} & 0.67 & 1.09 & 2.30 \\
\addlinespace[2pt]\multicolumn{9}{@{}l}{\textit{Office visit at start}}\\[1pt]
ED visit or admission, 30 d & 3.9 & 6.2 & 3.6 & 0.036 & \textbf{0.035} & 0.89 & 0.94 & 0.02 \\
ED visit or admission, 90 d & 8.6 & 14.3 & 8.5 & 0.074 & \textbf{0.069} & 0.98 & 0.97 & 0.13 \\
ED visit or admission, 180 d & 14.3 & 24.5 & 15.4 & 0.117 & \textbf{0.104} & 0.96 & 0.91 & 0.54 \\
ED visit or admission, 365 d & 22.9 & 41.5 & 31.8 & 0.182 & \textbf{0.160} & 0.92 & 0.74 & 2.80 \\
ED visit, 30 d & 3.8 & 5.7 & 3.1 & 0.035 & \textbf{0.034} & 0.86 & 0.91 & 0.11 \\
ED visit, 90 d & 8.4 & 13.0 & 7.5 & 0.072 & \textbf{0.068} & 0.97 & 0.96 & 0.54 \\
ED visit, 180 d & 14.0 & 22.2 & 13.7 & 0.112 & \textbf{0.102} & 0.96 & 0.89 & 1.55 \\
ED visit, 365 d & 22.3 & 37.8 & 29.6 & 0.168 & \textbf{0.156} & 0.94 & 0.72 & 5.34 \\
Hospital admission, 30 d & 1.0 & 2.0 & 1.3 & 0.009 & 0.009 & 1.12 & 1.23 & 0.03 \\
Hospital admission, 90 d & 2.2 & 5.4 & 3.2 & 0.021 & \textbf{0.019} & 1.13 & 1.16 & 0.18 \\
Hospital admission, 180 d & 3.9 & 10.3 & 5.9 & 0.038 & \textbf{0.031} & 1.10 & 1.25 & 0.83 \\
Hospital admission, 365 d & 7.1 & 20.1 & 14.5 & 0.076 & \textbf{0.065} & 1.00 & 0.92 & 4.88 \\
ED visit or unplanned admission, 30 d & 3.8 & 5.9 & 3.2 & 0.036 & \textbf{0.034} & 0.87 & 0.95 & 0.08 \\
ED visit or unplanned admission, 90 d & 8.6 & 13.4 & 7.8 & 0.073 & \textbf{0.069} & 0.96 & 0.95 & 0.42 \\
ED visit or unplanned admission, 180 d & 14.2 & 22.8 & 14.3 & 0.113 & \textbf{0.103} & 0.95 & 0.89 & 1.29 \\
ED visit or unplanned admission, 365 d & 22.8 & 39.0 & 30.7 & 0.172 & \textbf{0.160} & 0.92 & 0.70 & 4.72 \\
\addlinespace[2pt]\multicolumn{9}{@{}l}{\textit{Office visit at 24 hours}}\\[1pt]
ED visit or admission, 30 d & 3.4 & 6.8 & 3.3 & 0.033 & \textbf{0.031} & 0.93 & 0.96 & 0.03 \\
ED visit or admission, 90 d & 8.2 & 15.0 & 8.0 & 0.073 & \textbf{0.065} & 0.99 & 0.96 & 0.15 \\
ED visit or admission, 180 d & 13.9 & 25.2 & 15.0 & 0.118 & \textbf{0.101} & 0.95 & 0.88 & 0.60 \\
ED visit or admission, 365 d & 22.6 & 42.2 & 30.9 & 0.184 & \textbf{0.156} & 0.91 & 0.77 & 2.97 \\
ED visit, 30 d & 3.3 & 6.1 & 2.8 & 0.032 & \textbf{0.030} & 0.90 & 0.94 & 0.14 \\
ED visit, 90 d & 8.0 & 13.5 & 7.0 & 0.070 & \textbf{0.064} & 0.98 & 0.94 & 0.60 \\
ED visit, 180 d & 13.5 & 22.8 & 13.1 & 0.111 & \textbf{0.099} & 0.95 & 0.89 & 1.70 \\
ED visit, 365 d & 22.0 & 38.4 & 27.7 & 0.170 & \textbf{0.148} & 0.92 & 0.79 & 5.61 \\
Hospital admission, 30 d & 0.9 & 2.3 & 1.2 & 0.009 & \textbf{0.008} & 1.19 & 1.21 & 0.04 \\
Hospital admission, 90 d & 2.2 & 5.9 & 3.1 & 0.021 & \textbf{0.018} & 1.19 & 1.15 & 0.20 \\
Hospital admission, 180 d & 3.8 & 10.8 & 6.0 & 0.039 & \textbf{0.031} & 1.12 & 1.09 & 0.91 \\
Hospital admission, 365 d & 7.0 & 20.6 & 14.2 & 0.078 & \textbf{0.063} & 1.01 & 0.93 & 5.13 \\
ED visit or unplanned admission, 30 d & 3.4 & 6.4 & 2.8 & 0.033 & \textbf{0.030} & 0.92 & 0.98 & 0.10 \\
ED visit or unplanned admission, 90 d & 8.1 & 13.9 & 7.2 & 0.071 & \textbf{0.064} & 0.97 & 0.96 & 0.47 \\
ED visit or unplanned admission, 180 d & 13.8 & 23.4 & 13.6 & 0.113 & \textbf{0.100} & 0.94 & 0.87 & 1.40 \\
ED visit or unplanned admission, 365 d & 22.4 & 39.6 & 28.0 & 0.174 & \textbf{0.149} & 0.91 & 0.78 & 4.96 \\
\bottomrule\end{tabular*}\par\endgroup
{\footnotesize Observed frequency (Obs.) and predicted risks are percentages. BS, Brier score. Bold marks the lower displayed BS regardless of statistical significance. Ties are unmarked. E, ETHOS. M, Mix6. Slopes are from logistic calibration models. Unres., mean percentage of simulations per assessment with an unresolved outcome. Each statistic is averaged over study starts. Outcome definitions and paired denominators follow Supplementary Table 2.\par}
\sheading{Supplementary Table 4a. Matched office visits (Returning patients)}
January alone contributed matched visits in this cohort.
\brief{ETHOS}
\par\noindent\begingroup\setlength{\tabcolsep}{2pt}\renewcommand{\arraystretch}{1.2}\fontsize{8.45}{10.0}\selectfont
\begin{tabular*}{\linewidth}{@{\extracolsep{\fill}}lrrrrr@{}}\toprule
\textbf{Outcome} & \textbf{N} & \textbf{Start} & \textbf{24 h} & \textbf{Change (95\% CI)} & \textbf{Common window (95\% CI)} \\
\midrule
ED visit or admission, 30 d & 10,000 & 0.810 & \textbf{0.833} & $0.024$ ($0.007$, $0.043$) & $0.008$ ($-0.006$, $0.023$) \\
ED visit or admission, 90 d & 10,000 & 0.814 & \textbf{0.819} & $0.006$ ($-0.003$, $0.014$) & $0.004$ ($-0.003$, $0.011$) \\
ED visit or admission, 180 d & 10,000 & 0.807 & \textbf{0.814} & $0.007$ ($0.002$, $0.012$) & $0.005$ ($<0.001$, $0.009$) \\
ED visit or admission, 365 d & 10,000 & 0.798 & \textbf{0.803} & $0.006$ ($0.002$, $0.009$) & $0.004$ ($0.001$, $0.007$) \\
ED visit, 30 d & 10,000 & 0.787 & \textbf{0.809} & $0.022$ ($0.003$, $0.043$) & $0.007$ ($-0.009$, $0.023$) \\
ED visit, 90 d & 10,000 & 0.805 & \textbf{0.807} & $0.003$ ($-0.006$, $0.012$) & $<0.001$ ($-0.006$, $0.007$) \\
ED visit, 180 d & 10,000 & 0.797 & \textbf{0.803} & $0.006$ ($<0.001$, $0.012$) & $0.003$ ($-0.001$, $0.008$) \\
ED visit, 365 d & 10,000 & 0.794 & \textbf{0.799} & $0.005$ ($0.001$, $0.008$) & $0.003$ ($>-0.001$, $0.006$) \\
Hospital admission, 30 d & 10,000 & 0.896 & \textbf{0.922} & $0.026$ ($0.010$, $0.043$) & $0.018$ ($0.004$, $0.034$) \\
Hospital admission, 90 d & 10,000 & 0.886 & \textbf{0.897} & $0.011$ ($0.002$, $0.020$) & $0.010$ ($0.002$, $0.018$) \\
Hospital admission, 180 d & 10,000 & 0.877 & \textbf{0.887} & $0.010$ ($0.005$, $0.015$) & $0.009$ ($0.004$, $0.013$) \\
Hospital admission, 365 d & 10,000 & 0.862 & \textbf{0.868} & $0.006$ ($0.002$, $0.010$) & $0.006$ ($0.002$, $0.009$) \\
ED visit or unplanned admission, 30 d & 10,000 & 0.798 & \textbf{0.820} & $0.022$ ($0.004$, $0.041$) & $0.006$ ($-0.008$, $0.021$) \\
ED visit or unplanned admission, 90 d & 10,000 & 0.811 & \textbf{0.816} & $0.005$ ($-0.004$, $0.013$) & $0.002$ ($-0.004$, $0.009$) \\
ED visit or unplanned admission, 180 d & 10,000 & 0.806 & \textbf{0.813} & $0.007$ ($0.002$, $0.012$) & $0.004$ ($>-0.001$, $0.008$) \\
ED visit or unplanned admission, 365 d & 10,000 & 0.798 & \textbf{0.803} & $0.006$ ($0.002$, $0.009$) & $0.004$ ($<0.001$, $0.007$) \\
\bottomrule\end{tabular*}\par\endgroup
\brief{Mix6}
\par\noindent\begingroup\setlength{\tabcolsep}{2pt}\renewcommand{\arraystretch}{1.2}\fontsize{8.45}{10.0}\selectfont
\begin{tabular*}{\linewidth}{@{\extracolsep{\fill}}lrrrrr@{}}\toprule
\textbf{Outcome} & \textbf{N} & \textbf{Start} & \textbf{24 h} & \textbf{Change (95\% CI)} & \textbf{Common window (95\% CI)} \\
\midrule
ED visit or admission, 30 d & 10,000 & 0.808 & \textbf{0.842} & $0.034$ ($0.020$, $0.048$) & $0.012$ ($0.001$, $0.023$) \\
ED visit or admission, 90 d & 10,000 & 0.808 & \textbf{0.822} & $0.014$ ($0.008$, $0.022$) & $0.007$ ($0.002$, $0.012$) \\
ED visit or admission, 180 d & 10,000 & 0.805 & \textbf{0.815} & $0.010$ ($0.005$, $0.015$) & $0.004$ ($<0.001$, $0.008$) \\
ED visit or admission, 365 d & 10,000 & 0.775 & \textbf{0.786} & $0.011$ ($0.008$, $0.014$) & $0.007$ ($0.004$, $0.010$) \\
ED visit, 30 d & 10,000 & 0.799 & \textbf{0.830} & $0.030$ ($0.018$, $0.045$) & $0.006$ ($-0.001$, $0.013$) \\
ED visit, 90 d & 10,000 & 0.810 & \textbf{0.820} & $0.010$ ($0.004$, $0.018$) & $<0.001$ ($-0.003$, $0.004$) \\
ED visit, 180 d & 10,000 & 0.803 & \textbf{0.812} & $0.009$ ($0.004$, $0.014$) & $0.002$ ($>-0.001$, $0.004$) \\
ED visit, 365 d & 10,000 & 0.777 & \textbf{0.787} & $0.010$ ($0.007$, $0.013$) & $0.005$ ($0.003$, $0.007$) \\
Hospital admission, 30 d & 10,000 & 0.873 & \textbf{0.909} & $0.036$ ($0.020$, $0.056$) & $0.023$ ($0.009$, $0.037$) \\
Hospital admission, 90 d & 10,000 & 0.869 & \textbf{0.885} & $0.016$ ($0.008$, $0.025$) & $0.013$ ($0.006$, $0.021$) \\
Hospital admission, 180 d & 10,000 & 0.865 & \textbf{0.876} & $0.011$ ($0.005$, $0.017$) & $0.009$ ($0.004$, $0.014$) \\
Hospital admission, 365 d & 10,000 & 0.839 & \textbf{0.851} & $0.012$ ($0.007$, $0.016$) & $0.011$ ($0.007$, $0.015$) \\
ED visit or unplanned admission, 30 d & 10,000 & 0.810 & \textbf{0.839} & $0.029$ ($0.016$, $0.044$) & $0.006$ ($-0.002$, $0.014$) \\
ED visit or unplanned admission, 90 d & 10,000 & 0.816 & \textbf{0.827} & $0.011$ ($0.004$, $0.018$) & $0.002$ ($-0.002$, $0.007$) \\
ED visit or unplanned admission, 180 d & 10,000 & 0.810 & \textbf{0.820} & $0.010$ ($0.006$, $0.014$) & $0.004$ ($0.001$, $0.007$) \\
ED visit or unplanned admission, 365 d & 10,000 & 0.780 & \textbf{0.794} & $0.014$ ($0.011$, $0.018$) & $0.010$ ($0.008$, $0.013$) \\
\bottomrule\end{tabular*}\par\endgroup
{\footnotesize N counts matched study entries. Start and 24 h are mean AUCs using the window beginning at each prediction. Change subtracts start from 24 h. The last column recomputes this change using the updated outcome window for both predictions. Both models were required at both times. All office outcomes count death. Intervals use 1,000 patient bootstrap replicates. Bold marks the higher displayed AUC regardless of statistical significance. Ties are unmarked.\par}
\sheading{Supplementary Table 4b. Matched office visits (Held-out patients)}
All three studies contributed matched visits in this cohort. Estimates weight starts equally.
\brief{ETHOS}
\par\noindent\begingroup\setlength{\tabcolsep}{2pt}\renewcommand{\arraystretch}{1.2}\fontsize{8.45}{10.0}\selectfont
\begin{tabular*}{\linewidth}{@{\extracolsep{\fill}}lrrrrr@{}}\toprule
\textbf{Outcome} & \textbf{N} & \textbf{Start} & \textbf{24 h} & \textbf{Change (95\% CI)} & \textbf{Common window (95\% CI)} \\
\midrule
ED visit or admission, 30 d & 29,638 & 0.793 & \textbf{0.837} & $0.044$ ($0.023$, $0.064$) & $0.032$ ($0.013$, $0.050$) \\
ED visit or admission, 90 d & 29,638 & 0.797 & \textbf{0.820} & $0.024$ ($0.013$, $0.034$) & $0.019$ ($0.010$, $0.028$) \\
ED visit or admission, 180 d & 29,638 & 0.791 & \textbf{0.803} & $0.013$ ($0.006$, $0.019$) & $0.010$ ($0.004$, $0.016$) \\
ED visit or admission, 365 d & 28,369 & 0.786 & \textbf{0.793} & $0.008$ ($0.003$, $0.013$) & $0.007$ ($0.002$, $0.011$) \\
ED visit, 30 d & 29,638 & 0.781 & \textbf{0.822} & $0.041$ ($0.019$, $0.062$) & $0.034$ ($0.014$, $0.053$) \\
ED visit, 90 d & 29,638 & 0.792 & \textbf{0.813} & $0.021$ ($0.011$, $0.030$) & $0.015$ ($0.007$, $0.024$) \\
ED visit, 180 d & 29,638 & 0.788 & \textbf{0.796} & $0.008$ ($0.003$, $0.015$) & $0.006$ ($<0.001$, $0.012$) \\
ED visit, 365 d & 28,369 & 0.786 & \textbf{0.789} & $0.003$ ($-0.001$, $0.008$) & $0.002$ ($-0.002$, $0.007$) \\
Hospital admission, 30 d & 29,638 & 0.883 & \textbf{0.923} & $0.040$ ($0.014$, $0.065$) & $0.033$ ($0.007$, $0.057$) \\
Hospital admission, 90 d & 29,638 & 0.877 & \textbf{0.898} & $0.021$ ($0.007$, $0.034$) & $0.019$ ($0.006$, $0.031$) \\
Hospital admission, 180 d & 29,638 & 0.879 & \textbf{0.892} & $0.013$ ($0.005$, $0.021$) & $0.011$ ($0.003$, $0.018$) \\
Hospital admission, 365 d & 28,369 & 0.850 & \textbf{0.864} & $0.014$ ($0.009$, $0.020$) & $0.013$ ($0.008$, $0.019$) \\
ED visit or unplanned admission, 30 d & 29,638 & 0.787 & \textbf{0.833} & $0.045$ ($0.026$, $0.065$) & $0.036$ ($0.018$, $0.055$) \\
ED visit or unplanned admission, 90 d & 29,638 & 0.795 & \textbf{0.818} & $0.023$ ($0.013$, $0.033$) & $0.018$ ($0.009$, $0.027$) \\
ED visit or unplanned admission, 180 d & 29,638 & 0.792 & \textbf{0.803} & $0.012$ ($0.006$, $0.018$) & $0.009$ ($0.003$, $0.015$) \\
ED visit or unplanned admission, 365 d & 28,369 & 0.788 & \textbf{0.795} & $0.007$ ($0.002$, $0.011$) & $0.006$ ($0.001$, $0.010$) \\
\bottomrule\end{tabular*}\par\endgroup
\brief{Mix6}
\par\noindent\begingroup\setlength{\tabcolsep}{2pt}\renewcommand{\arraystretch}{1.2}\fontsize{8.45}{10.0}\selectfont
\begin{tabular*}{\linewidth}{@{\extracolsep{\fill}}lrrrrr@{}}\toprule
\textbf{Outcome} & \textbf{N} & \textbf{Start} & \textbf{24 h} & \textbf{Change (95\% CI)} & \textbf{Common window (95\% CI)} \\
\midrule
ED visit or admission, 30 d & 29,638 & 0.778 & \textbf{0.822} & $0.043$ ($0.026$, $0.062$) & $0.028$ ($0.016$, $0.042$) \\
ED visit or admission, 90 d & 29,638 & 0.793 & \textbf{0.816} & $0.023$ ($0.014$, $0.032$) & $0.014$ ($0.007$, $0.021$) \\
ED visit or admission, 180 d & 29,638 & 0.788 & \textbf{0.808} & $0.020$ ($0.014$, $0.026$) & $0.013$ ($0.007$, $0.019$) \\
ED visit or admission, 365 d & 28,369 & 0.753 & \textbf{0.768} & $0.015$ ($0.010$, $0.019$) & $0.012$ ($0.008$, $0.016$) \\
ED visit, 30 d & 29,638 & 0.774 & \textbf{0.804} & $0.030$ ($0.011$, $0.050$) & $0.018$ ($0.006$, $0.031$) \\
ED visit, 90 d & 29,638 & 0.788 & \textbf{0.807} & $0.020$ ($0.011$, $0.029$) & $0.010$ ($0.004$, $0.017$) \\
ED visit, 180 d & 29,638 & 0.783 & \textbf{0.799} & $0.015$ ($0.009$, $0.021$) & $0.008$ ($0.004$, $0.013$) \\
ED visit, 365 d & 28,369 & 0.755 & \textbf{0.766} & $0.011$ ($0.007$, $0.015$) & $0.008$ ($0.005$, $0.011$) \\
Hospital admission, 30 d & 29,638 & 0.873 & \textbf{0.903} & $0.030$ ($0.010$, $0.050$) & $0.020$ ($0.006$, $0.038$) \\
Hospital admission, 90 d & 29,638 & 0.870 & \textbf{0.888} & $0.018$ ($0.007$, $0.029$) & $0.013$ ($0.004$, $0.023$) \\
Hospital admission, 180 d & 29,638 & 0.868 & \textbf{0.884} & $0.016$ ($0.007$, $0.024$) & $0.012$ ($0.005$, $0.019$) \\
Hospital admission, 365 d & 28,369 & 0.822 & \textbf{0.843} & $0.021$ ($0.013$, $0.029$) & $0.018$ ($0.012$, $0.025$) \\
ED visit or unplanned admission, 30 d & 29,638 & 0.780 & \textbf{0.817} & $0.037$ ($0.020$, $0.056$) & $0.024$ ($0.012$, $0.038$) \\
ED visit or unplanned admission, 90 d & 29,638 & 0.794 & \textbf{0.816} & $0.022$ ($0.014$, $0.031$) & $0.014$ ($0.008$, $0.021$) \\
ED visit or unplanned admission, 180 d & 29,638 & 0.790 & \textbf{0.805} & $0.015$ ($0.010$, $0.021$) & $0.009$ ($0.004$, $0.014$) \\
ED visit or unplanned admission, 365 d & 28,369 & 0.758 & \textbf{0.776} & $0.018$ ($0.015$, $0.022$) & $0.015$ ($0.012$, $0.019$) \\
\bottomrule\end{tabular*}\par\endgroup
{\footnotesize N counts matched study entries. Start and 24 h are mean AUCs using the window beginning at each prediction. Change subtracts start from 24 h. The last column recomputes this change using the updated outcome window for both predictions. Both models were required at both times. All office outcomes count death. Intervals use 1,000 patient bootstrap replicates. Bold marks the higher displayed AUC regardless of statistical significance. Ties are unmarked.\par}
\sheading{Supplementary Table 4c. Matched office visits (CDH)}
All three studies contributed matched visits in this cohort. Estimates weight starts equally.
\brief{ETHOS}
\par\noindent\begingroup\setlength{\tabcolsep}{2pt}\renewcommand{\arraystretch}{1.2}\fontsize{8.45}{10.0}\selectfont
\begin{tabular*}{\linewidth}{@{\extracolsep{\fill}}lrrrrr@{}}\toprule
\textbf{Outcome} & \textbf{N} & \textbf{Start} & \textbf{24 h} & \textbf{Change (95\% CI)} & \textbf{Common window (95\% CI)} \\
\midrule
ED visit or admission, 30 d & 27,629 & 0.750 & \textbf{0.779} & $0.029$ ($0.018$, $0.040$) & $0.018$ ($0.009$, $0.028$) \\
ED visit or admission, 90 d & 27,629 & 0.764 & \textbf{0.774} & $0.011$ ($0.005$, $0.016$) & $0.006$ ($0.002$, $0.011$) \\
ED visit or admission, 180 d & 27,629 & 0.762 & \textbf{0.767} & $0.005$ ($0.002$, $0.009$) & $0.003$ ($>-0.001$, $0.006$) \\
ED visit or admission, 365 d & 27,629 & 0.761 & \textbf{0.764} & $0.003$ ($<0.001$, $0.005$) & $0.001$ ($-0.001$, $0.003$) \\
ED visit, 30 d & 27,629 & 0.744 & \textbf{0.770} & $0.026$ ($0.014$, $0.037$) & $0.016$ ($0.006$, $0.026$) \\
ED visit, 90 d & 27,629 & 0.762 & \textbf{0.771} & $0.009$ ($0.004$, $0.015$) & $0.005$ ($<0.001$, $0.010$) \\
ED visit, 180 d & 27,629 & 0.761 & \textbf{0.766} & $0.005$ ($<0.001$, $0.008$) & $0.003$ ($>-0.001$, $0.006$) \\
ED visit, 365 d & 27,629 & 0.764 & \textbf{0.766} & $0.002$ ($>-0.001$, $0.005$) & $<0.001$ ($-0.001$, $0.003$) \\
Hospital admission, 30 d & 27,629 & 0.871 & \textbf{0.896} & $0.025$ ($0.005$, $0.043$) & $0.021$ ($0.003$, $0.039$) \\
Hospital admission, 90 d & 27,629 & 0.890 & \textbf{0.900} & $0.010$ ($0.002$, $0.018$) & $0.009$ ($0.002$, $0.017$) \\
Hospital admission, 180 d & 27,629 & 0.882 & \textbf{0.887} & $0.006$ ($<0.001$, $0.011$) & $0.005$ ($<0.001$, $0.009$) \\
Hospital admission, 365 d & 27,629 & 0.868 & \textbf{0.874} & $0.006$ ($0.003$, $0.009$) & $0.005$ ($0.003$, $0.009$) \\
ED visit or unplanned admission, 30 d & 27,629 & 0.747 & \textbf{0.776} & $0.029$ ($0.017$, $0.040$) & $0.019$ ($0.009$, $0.028$) \\
ED visit or unplanned admission, 90 d & 27,629 & 0.764 & \textbf{0.774} & $0.010$ ($0.005$, $0.016$) & $0.006$ ($0.001$, $0.011$) \\
ED visit or unplanned admission, 180 d & 27,629 & 0.762 & \textbf{0.767} & $0.005$ ($<0.001$, $0.008$) & $0.003$ ($>-0.001$, $0.006$) \\
ED visit or unplanned admission, 365 d & 27,629 & 0.763 & \textbf{0.766} & $0.003$ ($<0.001$, $0.005$) & $0.001$ ($>-0.001$, $0.004$) \\
\bottomrule\end{tabular*}\par\endgroup
\brief{Mix6}
\par\noindent\begingroup\setlength{\tabcolsep}{2pt}\renewcommand{\arraystretch}{1.2}\fontsize{8.45}{10.0}\selectfont
\begin{tabular*}{\linewidth}{@{\extracolsep{\fill}}lrrrrr@{}}\toprule
\textbf{Outcome} & \textbf{N} & \textbf{Start} & \textbf{24 h} & \textbf{Change (95\% CI)} & \textbf{Common window (95\% CI)} \\
\midrule
ED visit or admission, 30 d & 27,629 & 0.752 & \textbf{0.786} & $0.034$ ($0.026$, $0.043$) & $0.016$ ($0.010$, $0.022$) \\
ED visit or admission, 90 d & 27,629 & 0.767 & \textbf{0.782} & $0.014$ ($0.010$, $0.019$) & $0.007$ ($0.003$, $0.010$) \\
ED visit or admission, 180 d & 27,629 & 0.769 & \textbf{0.774} & $0.005$ ($0.002$, $0.008$) & $>-0.001$ ($-0.002$, $0.002$) \\
ED visit or admission, 365 d & 27,629 & 0.757 & \textbf{0.763} & $0.007$ ($0.005$, $0.008$) & $0.003$ ($0.002$, $0.005$) \\
ED visit, 30 d & 27,629 & 0.751 & \textbf{0.784} & $0.033$ ($0.024$, $0.043$) & $0.015$ ($0.009$, $0.021$) \\
ED visit, 90 d & 27,629 & 0.770 & \textbf{0.783} & $0.014$ ($0.009$, $0.018$) & $0.006$ ($0.003$, $0.009$) \\
ED visit, 180 d & 27,629 & 0.769 & \textbf{0.777} & $0.008$ ($0.005$, $0.011$) & $0.003$ ($<0.001$, $0.005$) \\
ED visit, 365 d & 27,629 & 0.756 & \textbf{0.764} & $0.009$ ($0.007$, $0.011$) & $0.005$ ($0.004$, $0.007$) \\
Hospital admission, 30 d & 27,629 & 0.871 & \textbf{0.900} & $0.028$ ($0.015$, $0.043$) & $0.025$ ($0.013$, $0.039$) \\
Hospital admission, 90 d & 27,629 & 0.877 & \textbf{0.893} & $0.016$ ($0.009$, $0.024$) & $0.015$ ($0.009$, $0.021$) \\
Hospital admission, 180 d & 27,629 & 0.874 & \textbf{0.880} & $0.005$ ($<0.001$, $0.010$) & $0.005$ ($<0.001$, $0.009$) \\
Hospital admission, 365 d & 27,629 & 0.849 & \textbf{0.857} & $0.008$ ($0.005$, $0.011$) & $0.008$ ($0.005$, $0.011$) \\
ED visit or unplanned admission, 30 d & 27,629 & 0.755 & \textbf{0.788} & $0.033$ ($0.023$, $0.043$) & $0.014$ ($0.008$, $0.020$) \\
ED visit or unplanned admission, 90 d & 27,629 & 0.772 & \textbf{0.786} & $0.015$ ($0.011$, $0.019$) & $0.006$ ($0.004$, $0.009$) \\
ED visit or unplanned admission, 180 d & 27,629 & 0.770 & \textbf{0.778} & $0.008$ ($0.005$, $0.011$) & $0.002$ ($<0.001$, $0.005$) \\
ED visit or unplanned admission, 365 d & 27,629 & 0.754 & \textbf{0.767} & $0.013$ ($0.011$, $0.015$) & $0.009$ ($0.008$, $0.011$) \\
\bottomrule\end{tabular*}\par\endgroup
{\footnotesize N counts matched study entries. Start and 24 h are mean AUCs using the window beginning at each prediction. Change subtracts start from 24 h. The last column recomputes this change using the updated outcome window for both predictions. Both models were required at both times. All office outcomes count death. Intervals use 1,000 patient bootstrap replicates. Bold marks the higher displayed AUC regardless of statistical significance. Ties are unmarked.\par}
\sheading{Supplementary Table 5a. Office composite by subgroup (Returning patients)}
\begingroup\setlength{\tabcolsep}{1.5pt}\renewcommand{\arraystretch}{1.03}\fontsize{8.4}{9.8}\selectfont
\noindent\begin{tabular*}{\linewidth}{@{\extracolsep{\fill}}llrrrrr@{}}\toprule
\multicolumn{4}{l}{} & \multicolumn{2}{c}{\textbf{AUC}} & \multicolumn{1}{c}{\textbf{AUC difference}} \\
\cmidrule(lr){5-6}\cmidrule(l){7-7}
\textbf{Characteristic} & \textbf{Group} & \textbf{N} & \textbf{Events, n (\%)} & \textbf{ETHOS} & \textbf{Mix6} & \textbf{ETHOS $-$ Mix6 (95\% CI)} \\
\midrule\multicolumn{7}{@{}l}{\textbf{30 days}}\\[1pt]
\textbf{Age (years)} & 18--39 & 5,781 & 221 (3.8\%) & 0.829 & \textbf{0.840} & $-0.011$ ($-0.032$, $0.010$) \\
 & 40--54 & 5,603 & 162 (2.9\%) & \textbf{0.796} & 0.795 & $0.001$ ($-0.023$, $0.023$) \\
 & 55--64 & 5,688 & 230 (4.0\%) & \textbf{0.837} & 0.827 & $0.010$ ($-0.013$, $0.030$) \\
 & 65--74 & 7,233 & 261 (3.6\%) & 0.826 & 0.826 & $<0.001$ ($-0.016$, $0.017$) \\
 & 75--84 & 4,612 & 204 (4.4\%) & \textbf{0.780} & 0.773 & $0.006$ ($-0.016$, $0.027$) \\
 & 85+ & 1,083 & 79 (7.3\%) & 0.750 & 0.750 & $<0.001$ ($-0.035$, $0.048$) \\
\addlinespace[3pt]
\textbf{Recorded sex} & Female & 17,698 & 673 (3.8\%) & 0.817 & \textbf{0.821} & $-0.004$ ($-0.015$, $0.007$) \\
 & Male & 12,302 & 484 (3.9\%) & \textbf{0.816} & 0.808 & $0.008$ ($-0.007$, $0.022$) \\
\addlinespace[3pt]
\textbf{Race/ethnicity} & White & 23,878 & 880 (3.7\%) & \textbf{0.821} & 0.818 & $0.003$ ($-0.006$, $0.013$) \\
 & Black & 1,471 & 95 (6.5\%) & 0.782 & \textbf{0.786} & $-0.004$ ($-0.036$, $0.026$) \\
 & Asian & 1,265 & 43 (3.4\%) & 0.792 & \textbf{0.812} & $-0.020$ ($-0.069$, $0.027$) \\
 & Other & 1,566 & 92 (5.9\%) & 0.774 & \textbf{0.788} & $-0.013$ ($-0.047$, $0.019$) \\
\addlinespace[3pt]
\textbf{ZIP income} & D1 (lowest) & 1,253 & 72 (5.7\%) & 0.796 & \textbf{0.801} & $-0.005$ ($-0.062$, $0.047$) \\
 & D2 & 1,718 & 95 (5.5\%) & \textbf{0.782} & 0.761 & $0.021$ ($-0.012$, $0.050$) \\
 & D3 & 2,549 & 110 (4.3\%) & \textbf{0.838} & 0.820 & $0.017$ ($-0.011$, $0.046$) \\
 & D4 & 2,911 & 136 (4.7\%) & \textbf{0.832} & 0.828 & $0.004$ ($-0.018$, $0.023$) \\
 & D5 & 2,833 & 138 (4.9\%) & 0.841 & \textbf{0.842} & $-0.002$ ($-0.024$, $0.021$) \\
 & D6 & 2,963 & 105 (3.5\%) & 0.801 & \textbf{0.809} & $-0.008$ ($-0.038$, $0.027$) \\
 & D7 & 3,010 & 93 (3.1\%) & 0.846 & \textbf{0.855} & $-0.008$ ($-0.030$, $0.016$) \\
 & D8 & 3,834 & 145 (3.8\%) & \textbf{0.799} & 0.798 & $0.001$ ($-0.025$, $0.030$) \\
 & D9 & 3,891 & 135 (3.5\%) & \textbf{0.806} & 0.804 & $0.002$ ($-0.025$, $0.033$) \\
 & D10 (highest) & 4,341 & 106 (2.4\%) & 0.795 & \textbf{0.808} & $-0.014$ ($-0.041$, $0.012$) \\
\addlinespace[3pt]
\textbf{Input tokens} & Below 512 & 5,186 & 112 (2.2\%) & \textbf{0.788} & 0.753 & $0.035$ ($>-0.001$, $0.072$) \\
 & 512--2,047 & 7,103 & 138 (1.9\%) & 0.806 & \textbf{0.816} & $-0.010$ ($-0.038$, $0.018$) \\
 & 2,048 & 17,711 & 907 (5.1\%) & 0.802 & \textbf{0.804} & $-0.002$ ($-0.012$, $0.008$) \\
\midrule\multicolumn{7}{@{}l}{\textbf{One year}}\\[1pt]
\textbf{Age (years)} & 18--39 & 5,781 & 1,091 (18.9\%) & \textbf{0.787} & 0.779 & $0.008$ ($-0.005$, $0.021$) \\
 & 40--54 & 5,603 & 920 (16.4\%) & \textbf{0.795} & 0.756 & $0.039$ ($0.027$, $0.053$) \\
 & 55--64 & 5,688 & 1,149 (20.2\%) & \textbf{0.806} & 0.780 & $0.026$ ($0.012$, $0.039$) \\
 & 65--74 & 7,233 & 1,586 (21.9\%) & \textbf{0.796} & 0.763 & $0.033$ ($0.023$, $0.043$) \\
 & 75--84 & 4,612 & 1,296 (28.1\%) & \textbf{0.785} & 0.767 & $0.018$ ($0.006$, $0.030$) \\
 & 85+ & 1,083 & 412 (38.0\%) & \textbf{0.776} & 0.755 & $0.021$ ($>-0.001$, $0.042$) \\
\addlinespace[3pt]
\textbf{Recorded sex} & Female & 17,698 & 3,842 (21.7\%) & \textbf{0.803} & 0.775 & $0.028$ ($0.022$, $0.035$) \\
 & Male & 12,302 & 2,612 (21.2\%) & \textbf{0.800} & 0.778 & $0.022$ ($0.013$, $0.030$) \\
\addlinespace[3pt]
\textbf{Race/ethnicity} & White & 23,878 & 5,035 (21.1\%) & \textbf{0.802} & 0.775 & $0.027$ ($0.020$, $0.033$) \\
 & Black & 1,471 & 488 (33.2\%) & \textbf{0.768} & 0.760 & $0.008$ ($-0.012$, $0.029$) \\
 & Asian & 1,265 & 205 (16.2\%) & \textbf{0.786} & 0.747 & $0.040$ ($0.014$, $0.068$) \\
 & Other & 1,566 & 460 (29.4\%) & \textbf{0.813} & 0.798 & $0.015$ ($-0.004$, $0.036$) \\
\addlinespace[3pt]
\textbf{ZIP income} & D1 (lowest) & 1,253 & 360 (28.7\%) & \textbf{0.820} & 0.798 & $0.022$ ($-0.003$, $0.042$) \\
 & D2 & 1,718 & 480 (27.9\%) & \textbf{0.796} & 0.759 & $0.037$ ($0.013$, $0.056$) \\
 & D3 & 2,549 & 647 (25.4\%) & \textbf{0.798} & 0.777 & $0.022$ ($0.007$, $0.038$) \\
 & D4 & 2,911 & 678 (23.3\%) & \textbf{0.813} & 0.794 & $0.020$ ($0.006$, $0.034$) \\
 & D5 & 2,833 & 603 (21.3\%) & \textbf{0.846} & 0.813 & $0.034$ ($0.018$, $0.048$) \\
 & D6 & 2,963 & 605 (20.4\%) & \textbf{0.794} & 0.759 & $0.035$ ($0.016$, $0.053$) \\
 & D7 & 3,010 & 620 (20.6\%) & \textbf{0.793} & 0.773 & $0.020$ ($0.004$, $0.035$) \\
 & D8 & 3,834 & 781 (20.4\%) & \textbf{0.781} & 0.763 & $0.018$ ($0.005$, $0.032$) \\
 & D9 & 3,891 & 769 (19.8\%) & \textbf{0.796} & 0.775 & $0.022$ ($0.006$, $0.036$) \\
 & D10 (highest) & 4,341 & 807 (18.6\%) & \textbf{0.789} & 0.762 & $0.027$ ($0.010$, $0.041$) \\
\addlinespace[3pt]
\textbf{Input tokens} & Below 512 & 5,186 & 470 (9.1\%) & \textbf{0.748} & 0.703 & $0.045$ ($0.017$, $0.068$) \\
 & 512--2,047 & 7,103 & 874 (12.3\%) & \textbf{0.767} & 0.719 & $0.048$ ($0.034$, $0.063$) \\
 & 2,048 & 17,711 & 5,110 (28.9\%) & \textbf{0.780} & 0.753 & $0.028$ ($0.021$, $0.034$) \\
\bottomrule\end{tabular*}\par\endgroup
{\footnotesize Age is measured at visit start. D1--D10 are ZIP-code median income deciles. N counts entries across starts. AUCs give equal weight to each study start. Bold marks the higher displayed AUC regardless of statistical significance. Ties are unmarked. Paired intervals use 500 patient bootstrap replicates without multiplicity adjustment. No interactions were tested.\par}
\sheading{Supplementary Table 5b. Office composite by subgroup (Held-out patients)}
\begingroup\setlength{\tabcolsep}{1.5pt}\renewcommand{\arraystretch}{1.03}\fontsize{8.4}{9.8}\selectfont
\noindent\begin{tabular*}{\linewidth}{@{\extracolsep{\fill}}llrrrrr@{}}\toprule
\multicolumn{4}{l}{} & \multicolumn{2}{c}{\textbf{AUC}} & \multicolumn{1}{c}{\textbf{AUC difference}} \\
\cmidrule(lr){5-6}\cmidrule(l){7-7}
\textbf{Characteristic} & \textbf{Group} & \textbf{N} & \textbf{Events, n (\%)} & \textbf{ETHOS} & \textbf{Mix6} & \textbf{ETHOS $-$ Mix6 (95\% CI)} \\
\midrule\multicolumn{7}{@{}l}{\textbf{30 days}}\\[1pt]
\textbf{Age (years)} & 18--39 & 7,213 & 172 (2.4\%) & \textbf{0.766} & 0.730 & $0.036$ ($-0.012$, $0.080$) \\
 & 40--54 & 5,985 & 151 (2.5\%) & \textbf{0.820} & 0.809 & $0.010$ ($-0.034$, $0.050$) \\
 & 55--64 & 5,459 & 171 (3.1\%) & \textbf{0.819} & 0.787 & $0.031$ ($-0.003$, $0.063$) \\
 & 65--74 & 6,085 & 141 (2.3\%) & \textbf{0.787} & 0.785 & $0.002$ ($-0.052$, $0.064$) \\
 & 75--84 & 4,054 & 136 (3.4\%) & 0.776 & \textbf{0.792} & $-0.017$ ($-0.050$, $0.021$) \\
 & 85+ & 1,204 & 48 (4.0\%) & \textbf{0.800} & 0.763 & $0.037$ ($-0.034$, $0.130$) \\
\addlinespace[3pt]
\textbf{Recorded sex} & Female & 17,732 & 448 (2.5\%) & \textbf{0.807} & 0.792 & $0.014$ ($-0.011$, $0.039$) \\
 & Male & 12,268 & 371 (3.0\%) & \textbf{0.776} & 0.762 & $0.015$ ($-0.015$, $0.043$) \\
\addlinespace[3pt]
\textbf{Race/ethnicity} & White & 23,044 & 609 (2.6\%) & \textbf{0.798} & 0.785 & $0.013$ ($-0.007$, $0.036$) \\
 & Black & 1,412 & 58 (4.1\%) & \textbf{0.851} & 0.779 & $0.072$ ($-0.014$, $0.160$) \\
 & Asian & 1,464 & 37 (2.5\%) & \textbf{0.796} & 0.765 & $0.031$ ($-0.023$, $0.090$) \\
 & Other & 1,536 & 67 (4.4\%) & 0.792 & \textbf{0.810} & $-0.017$ ($-0.091$, $0.049$) \\
\addlinespace[3pt]
\textbf{ZIP income} & D1 (lowest) & 1,325 & 48 (3.6\%) & 0.783 & \textbf{0.789} & $-0.006$ ($-0.045$, $0.034$) \\
 & D2 & 1,779 & 60 (3.4\%) & \textbf{0.825} & 0.734 & $0.090$ ($>-0.001$, $0.189$) \\
 & D3 & 2,670 & 97 (3.6\%) & \textbf{0.833} & 0.810 & $0.024$ ($-0.023$, $0.073$) \\
 & D4 & 2,771 & 93 (3.4\%) & \textbf{0.787} & 0.739 & $0.047$ ($-0.019$, $0.112$) \\
 & D5 & 2,793 & 69 (2.5\%) & 0.812 & 0.812 & $>-0.001$ ($-0.049$, $0.040$) \\
 & D6 & 2,887 & 61 (2.1\%) & 0.838 & \textbf{0.841} & $-0.004$ ($-0.081$, $0.068$) \\
 & D7 & 2,975 & 88 (3.0\%) & 0.821 & \textbf{0.831} & $-0.009$ ($-0.060$, $0.063$) \\
 & D8 & 3,687 & 86 (2.3\%) & 0.762 & \textbf{0.783} & $-0.020$ ($-0.084$, $0.032$) \\
 & D9 & 4,002 & 101 (2.5\%) & \textbf{0.827} & 0.792 & $0.035$ ($-0.008$, $0.075$) \\
 & D10 (highest) & 3,899 & 83 (2.1\%) & \textbf{0.688} & 0.684 & $0.004$ ($-0.066$, $0.073$) \\
\addlinespace[3pt]
\textbf{Input tokens} & Below 512 & 8,262 & 174 (2.1\%) & \textbf{0.752} & 0.683 & $0.069$ ($0.015$, $0.116$) \\
 & 512--2,047 & 8,630 & 142 (1.6\%) & \textbf{0.762} & 0.730 & $0.031$ ($-0.012$, $0.075$) \\
 & 2,048 & 13,108 & 503 (3.8\%) & 0.804 & \textbf{0.816} & $-0.012$ ($-0.030$, $0.006$) \\
\midrule\multicolumn{7}{@{}l}{\textbf{One year}}\\[1pt]
\textbf{Age (years)} & 18--39 & 6,842 & 1,031 (15.1\%) & \textbf{0.770} & 0.750 & $0.020$ ($-0.005$, $0.044$) \\
 & 40--54 & 5,719 & 692 (12.1\%) & \textbf{0.783} & 0.746 & $0.037$ ($0.007$, $0.064$) \\
 & 55--64 & 5,231 & 761 (14.5\%) & \textbf{0.796} & 0.747 & $0.049$ ($0.021$, $0.080$) \\
 & 65--74 & 5,862 & 873 (14.9\%) & \textbf{0.777} & 0.749 & $0.028$ ($0.003$, $0.053$) \\
 & 75--84 & 3,916 & 768 (19.6\%) & \textbf{0.781} & 0.740 & $0.041$ ($0.013$, $0.068$) \\
 & 85+ & 1,178 & 364 (30.9\%) & \textbf{0.759} & 0.726 & $0.033$ ($0.003$, $0.069$) \\
\addlinespace[3pt]
\textbf{Recorded sex} & Female & 17,011 & 2,632 (15.5\%) & \textbf{0.797} & 0.760 & $0.037$ ($0.023$, $0.052$) \\
 & Male & 11,737 & 1,857 (15.8\%) & \textbf{0.770} & 0.746 & $0.023$ ($0.007$, $0.044$) \\
\addlinespace[3pt]
\textbf{Race/ethnicity} & White & 22,122 & 3,423 (15.5\%) & \textbf{0.791} & 0.755 & $0.036$ ($0.023$, $0.048$) \\
 & Black & 1,347 & 333 (24.7\%) & \textbf{0.770} & 0.763 & $0.007$ ($-0.037$, $0.055$) \\
 & Asian & 1,403 & 171 (12.2\%) & \textbf{0.798} & 0.781 & $0.016$ ($-0.043$, $0.080$) \\
 & Other & 1,481 & 311 (21.0\%) & \textbf{0.781} & 0.729 & $0.052$ ($0.014$, $0.089$) \\
\addlinespace[3pt]
\textbf{ZIP income} & D1 (lowest) & 1,266 & 276 (21.8\%) & \textbf{0.780} & 0.776 & $0.005$ ($-0.046$, $0.048$) \\
 & D2 & 1,696 & 282 (16.6\%) & 0.746 & \textbf{0.764} & $-0.017$ ($-0.064$, $0.030$) \\
 & D3 & 2,565 & 551 (21.5\%) & \textbf{0.791} & 0.757 & $0.033$ ($0.004$, $0.062$) \\
 & D4 & 2,670 & 512 (19.2\%) & \textbf{0.803} & 0.766 & $0.037$ ($0.008$, $0.072$) \\
 & D5 & 2,676 & 419 (15.7\%) & \textbf{0.788} & 0.705 & $0.084$ ($0.047$, $0.118$) \\
 & D6 & 2,773 & 393 (14.2\%) & \textbf{0.790} & 0.771 & $0.019$ ($-0.018$, $0.059$) \\
 & D7 & 2,844 & 409 (14.4\%) & \textbf{0.797} & 0.771 & $0.026$ ($-0.015$, $0.065$) \\
 & D8 & 3,537 & 512 (14.5\%) & \textbf{0.766} & 0.734 & $0.032$ ($-0.002$, $0.067$) \\
 & D9 & 3,827 & 534 (14.0\%) & \textbf{0.799} & 0.743 & $0.055$ ($0.023$, $0.087$) \\
 & D10 (highest) & 3,751 & 482 (12.8\%) & \textbf{0.783} & 0.772 & $0.011$ ($-0.021$, $0.045$) \\
\addlinespace[3pt]
\textbf{Input tokens} & Below 512 & 7,727 & 688 (8.9\%) & \textbf{0.719} & 0.641 & $0.078$ ($0.045$, $0.115$) \\
 & 512--2,047 & 8,251 & 863 (10.5\%) & \textbf{0.760} & 0.707 & $0.053$ ($0.023$, $0.080$) \\
 & 2,048 & 12,770 & 2,938 (23.0\%) & \textbf{0.779} & 0.751 & $0.029$ ($0.015$, $0.044$) \\
\bottomrule\end{tabular*}\par\endgroup
{\footnotesize Age is measured at visit start. D1--D10 are ZIP-code median income deciles. N counts entries across starts. AUCs give equal weight to each study start. Bold marks the higher displayed AUC regardless of statistical significance. Ties are unmarked. Paired intervals use 500 patient bootstrap replicates without multiplicity adjustment. No interactions were tested.\par}
\sheading{Supplementary Table 5c. Office composite by subgroup (CDH)}
\begingroup\setlength{\tabcolsep}{1.5pt}\renewcommand{\arraystretch}{1.03}\fontsize{8.4}{9.8}\selectfont
\noindent\begin{tabular*}{\linewidth}{@{\extracolsep{\fill}}llrrrrr@{}}\toprule
\multicolumn{4}{l}{} & \multicolumn{2}{c}{\textbf{AUC}} & \multicolumn{1}{c}{\textbf{AUC difference}} \\
\cmidrule(lr){5-6}\cmidrule(l){7-7}
\textbf{Characteristic} & \textbf{Group} & \textbf{N} & \textbf{Events, n (\%)} & \textbf{ETHOS} & \textbf{Mix6} & \textbf{ETHOS $-$ Mix6 (95\% CI)} \\
\midrule\multicolumn{7}{@{}l}{\textbf{30 days}}\\[1pt]
\textbf{Age (years)} & 18--39 & 5,893 & 168 (2.9\%) & \textbf{0.734} & 0.730 & $0.003$ ($-0.025$, $0.036$) \\
 & 40--54 & 5,269 & 151 (2.9\%) & \textbf{0.742} & 0.737 & $0.006$ ($-0.025$, $0.037$) \\
 & 55--64 & 5,117 & 167 (3.3\%) & 0.735 & \textbf{0.738} & $-0.003$ ($-0.034$, $0.023$) \\
 & 65--74 & 7,275 & 255 (3.5\%) & \textbf{0.763} & 0.762 & $<0.001$ ($-0.018$, $0.023$) \\
 & 75--84 & 5,126 & 292 (5.7\%) & \textbf{0.726} & 0.719 & $0.007$ ($-0.013$, $0.026$) \\
 & 85+ & 1,320 & 129 (9.8\%) & \textbf{0.688} & 0.685 & $0.003$ ($-0.024$, $0.029$) \\
\addlinespace[3pt]
\textbf{Recorded sex} & Female & 18,370 & 714 (3.9\%) & 0.749 & \textbf{0.756} & $-0.007$ ($-0.019$, $0.004$) \\
 & Male & 11,630 & 448 (3.9\%) & \textbf{0.756} & 0.746 & $0.009$ ($-0.008$, $0.025$) \\
\addlinespace[3pt]
\textbf{Race/ethnicity} & White & 24,980 & 1,004 (4.0\%) & 0.759 & \textbf{0.763} & $-0.004$ ($-0.014$, $0.006$) \\
 & Black & 545 & --- & --- & --- & --- \\
 & Asian & 560 & --- & --- & --- & --- \\
 & Other & 987 & 42 (4.3\%) & \textbf{0.767} & 0.764 & $0.003$ ($-0.039$, $0.039$) \\
\addlinespace[3pt]
\textbf{ZIP income} & D1 (lowest) & 3,039 & 79 (2.6\%) & \textbf{0.833} & 0.788 & $0.044$ ($0.009$, $0.090$) \\
 & D2 & 6,392 & 263 (4.1\%) & \textbf{0.770} & 0.749 & $0.021$ ($0.002$, $0.042$) \\
 & D3 & 6,612 & 284 (4.3\%) & 0.760 & \textbf{0.791} & $-0.031$ ($-0.049$, $-0.014$) \\
 & D4 & 4,959 & 229 (4.6\%) & 0.738 & \textbf{0.743} & $-0.005$ ($-0.026$, $0.017$) \\
 & D5 & 2,472 & 97 (3.9\%) & 0.670 & \textbf{0.707} & $-0.036$ ($-0.069$, $-0.002$) \\
 & D6 & 2,145 & 60 (2.8\%) & 0.800 & \textbf{0.803} & $-0.003$ ($-0.048$, $0.044$) \\
 & D7 & 2,346 & 79 (3.4\%) & \textbf{0.734} & 0.695 & $0.039$ ($-0.011$, $0.092$) \\
 & D8 & 641 & --- & --- & --- & --- \\
 & D9 & 222 & --- & --- & --- & --- \\
 & D10 (highest) & 76 & --- & --- & --- & --- \\
\addlinespace[3pt]
\textbf{Input tokens} & Below 512 & 8,897 & 169 (1.9\%) & \textbf{0.688} & 0.636 & $0.052$ ($0.014$, $0.093$) \\
 & 512--2,047 & 11,901 & 354 (3.0\%) & 0.706 & \textbf{0.711} & $-0.004$ ($-0.025$, $0.014$) \\
 & 2,048 & 9,202 & 639 (6.9\%) & \textbf{0.752} & 0.747 & $0.005$ ($-0.007$, $0.017$) \\
\midrule\multicolumn{7}{@{}l}{\textbf{One year}}\\[1pt]
\textbf{Age (years)} & 18--39 & 5,893 & 1,027 (17.4\%) & \textbf{0.743} & 0.730 & $0.013$ ($-0.004$, $0.031$) \\
 & 40--54 & 5,269 & 886 (16.8\%) & \textbf{0.745} & 0.742 & $0.003$ ($-0.016$, $0.020$) \\
 & 55--64 & 5,117 & 900 (17.6\%) & \textbf{0.729} & 0.728 & $0.002$ ($-0.015$, $0.020$) \\
 & 65--74 & 7,275 & 1,650 (22.7\%) & \textbf{0.744} & 0.740 & $0.004$ ($-0.008$, $0.016$) \\
 & 75--84 & 5,126 & 1,737 (33.9\%) & \textbf{0.738} & 0.735 & $0.003$ ($-0.009$, $0.015$) \\
 & 85+ & 1,320 & 683 (51.7\%) & \textbf{0.713} & 0.693 & $0.020$ ($-0.008$, $0.045$) \\
\addlinespace[3pt]
\textbf{Recorded sex} & Female & 18,370 & 4,217 (23.0\%) & \textbf{0.762} & 0.757 & $0.005$ ($-0.003$, $0.013$) \\
 & Male & 11,630 & 2,666 (22.9\%) & \textbf{0.761} & 0.758 & $0.003$ ($-0.007$, $0.012$) \\
\addlinespace[3pt]
\textbf{Race/ethnicity} & White & 24,980 & 5,961 (23.9\%) & \textbf{0.767} & 0.762 & $0.005$ ($-0.001$, $0.011$) \\
 & Black & 545 & 140 (25.7\%) & 0.757 & \textbf{0.762} & $-0.005$ ($-0.045$, $0.035$) \\
 & Asian & 560 & 107 (19.1\%) & \textbf{0.765} & 0.714 & $0.051$ ($<0.001$, $0.102$) \\
 & Other & 987 & 233 (23.6\%) & \textbf{0.785} & 0.777 & $0.008$ ($-0.017$, $0.036$) \\
\addlinespace[3pt]
\textbf{ZIP income} & D1 (lowest) & 3,039 & 451 (14.8\%) & \textbf{0.799} & 0.778 & $0.021$ ($-0.001$, $0.043$) \\
 & D2 & 6,392 & 1,637 (25.6\%) & \textbf{0.754} & 0.743 & $0.011$ ($-0.001$, $0.023$) \\
 & D3 & 6,612 & 1,693 (25.6\%) & \textbf{0.770} & 0.752 & $0.017$ ($0.005$, $0.029$) \\
 & D4 & 4,959 & 1,258 (25.4\%) & \textbf{0.759} & 0.753 & $0.005$ ($-0.007$, $0.020$) \\
 & D5 & 2,472 & 559 (22.6\%) & 0.741 & \textbf{0.762} & $-0.021$ ($-0.045$, $<0.001$) \\
 & D6 & 2,145 & 417 (19.4\%) & \textbf{0.760} & 0.756 & $0.004$ ($-0.018$, $0.030$) \\
 & D7 & 2,346 & 519 (22.1\%) & \textbf{0.765} & 0.751 & $0.014$ ($-0.005$, $0.033$) \\
 & D8 & 641 & 139 (21.7\%) & 0.802 & \textbf{0.812} & $-0.010$ ($-0.051$, $0.031$) \\
 & D9 & 222 & --- & --- & --- & --- \\
 & D10 (highest) & 76 & --- & --- & --- & --- \\
\addlinespace[3pt]
\textbf{Input tokens} & Below 512 & 8,897 & 986 (11.1\%) & \textbf{0.666} & 0.644 & $0.022$ ($<0.001$, $0.042$) \\
 & 512--2,047 & 11,901 & 2,170 (18.2\%) & \textbf{0.709} & 0.685 & $0.023$ ($0.011$, $0.035$) \\
 & 2,048 & 9,202 & 3,727 (40.5\%) & \textbf{0.735} & 0.719 & $0.015$ ($0.005$, $0.026$) \\
\bottomrule\end{tabular*}\par\endgroup
{\footnotesize Age is measured at visit start. D1--D10 are ZIP-code median income deciles. N counts entries across starts. AUCs give equal weight to each study start. Bold marks the higher displayed AUC regardless of statistical significance. Ties are unmarked. Paired intervals use 500 patient bootstrap replicates without multiplicity adjustment. No interactions were tested.\par}
{\footnotesize Dashes indicate fewer than ten events or ten non-events in at least one study.\par}
\sheading{Supplementary Table 6. Retained history and DRG ranking}
\brief{a. History at prediction.} For returning patients, measurements include each selected task and target position once. Tasks with identical summaries at the same prediction time are represented by one row.
\par\noindent\begingroup\setlength{\tabcolsep}{2pt}\renewcommand{\arraystretch}{1.3}\fontsize{8.9}{10.450000000000001}\selectfont
\begin{tabular*}{\linewidth}{@{\extracolsep{\fill}}lrrrrrr@{}}\toprule
\textbf{Prediction point} & \textbf{Targets} & \textbf{Truncated} & \textbf{Input} & \textbf{Available} & \textbf{Input days} & \textbf{Full days} \\
\midrule
Office start & 30,000 & 59.0\% & 2,048 & 2,843.0 & 1,384.2 & 4,063.8 \\
Office update & 30,000 & 59.9\% & 2,048 & 2,904.5 & 1,366.9 & 4,074.8 \\
ED arrival & 30,000 & 53.6\% & 2,048 & 2,479.5 & 831.5 & 3,694.8 \\
ED discharge & 30,000 & 48.4\% & 1,877 & 1,867.0 & 926.5 & 3,613.4 \\
In-hospital mortality & 30,000 & 71.1\% & 2,048 & 5,319.5 & 306.3 & 3,817.3 \\
ICU admission risk & 30,000 & 71.2\% & 2,048 & 5,312.0 & 316.3 & 3,820.8 \\
ICU admission & 14,476 & 77.7\% & 2,048 & 6,222.5 & 37.8 & 3,798.9 \\
ICU discharge & 13,571 & 90.4\% & 2,048 & 8,718.0 & 3.1 & 3,832.4 \\
Hospital discharge & 30,000 & 83.6\% & 2,048 & 7,067.5 & 43.9 & 3,796.0 \\
Before DRG & 30,000 & 86.6\% & 2,048 & 7,860.0 & 26.4 & 3,864.0 \\
\bottomrule\end{tabular*}\par\endgroup
{\footnotesize Input and available lengths are median numbers of prompt and pre-prediction timeline tokens. Input includes ten static tokens. Time spans are medians in days and include intervals without encounters. The in-hospital mortality and ICU admission risk rows both refer to prediction at hospital admission. Truncation requires an omitted token.\par}
\brief{b. Ranking diagnosis-related groups.} Each target is a position in the timeline. Several codes can be recorded for the same patient at the same instant. The predictions use the prefix before each target position.
\par\noindent\begingroup\setlength{\tabcolsep}{2pt}\renewcommand{\arraystretch}{1.3}\fontsize{8.6}{10.15}\selectfont
\begin{tabular*}{\linewidth}{@{\extracolsep{\fill}}lrrrrrrrr@{}}\toprule
\textbf{Cohort} & \textbf{Targets} & \textbf{Patient--times} & \textbf{Patients} & \textbf{Codes} & \textbf{Top 1} & \textbf{Top 3} & \textbf{Top 5} & \textbf{Top 10} \\
\midrule
Returning patients & 30,000 & 29,976 & 26,098 & 715 & 48.0 & 72.7 & 79.9 & 87.2 \\
Held-out patients & 2,636 & 2,633 & 1,663 & 452 & 46.4 & 71.9 & 79.9 & 87.2 \\
CDH & 11,177 & 11,173 & 7,632 & 476 & 54.1 & 80.3 & 86.8 & 92.7 \\
\bottomrule\end{tabular*}\par\endgroup
{\footnotesize Codes is the number of distinct observed DRG tokens in the cohort. Top columns give percentages of targets whose recorded code appeared within each rank cutoff among 795 candidates. Each target contributes once.\par}
\brief{c. Interpretation.} Target positions are distinct even when a timestamp is shared. The model can see information recorded during the hospitalization before coding. This task measures recovery of the recorded token and provides no estimate of admission-time coding accuracy. We did not compare these proportions with binary AUCs.
\sheading{Supplementary Table 7. Matching windows for MGB-Epic scores}
\par\noindent\begingroup\setlength{\tabcolsep}{2pt}\renewcommand{\arraystretch}{1.21}\fontsize{8.7}{10.25}\selectfont
\begin{tabular*}{\linewidth}{@{\extracolsep{\fill}}lrrrrr@{}}\toprule
\textbf{Cohort} & \textbf{N} & \textbf{Events, n (\%)} & \textbf{ETHOS} & \textbf{Mix6} & \textbf{MGB-Epic} \\
\midrule
\addlinespace[2pt]\multicolumn{6}{@{}l}{\textit{One-year office composite, registry update within 24 hours}}\\[1pt]
Returning patients & 1,757 & 439 (25.0\%) & \textbf{0.779} & 0.767 & 0.681 \\
Held-out patients & 2,461 & 395 (16.1\%) & \textbf{0.751} & 0.733 & 0.712 \\
CDH & 2,550 & 589 (23.1\%) & 0.718 & \textbf{0.752} & 0.647 \\
\addlinespace[2pt]\multicolumn{6}{@{}l}{\textit{One-year office composite, registry update within seven days}}\\[1pt]
Returning patients & 2,775 & 878 (31.6\%) & \textbf{0.789} & 0.775 & 0.694 \\
Held-out patients & 3,338 & 762 (22.8\%) & \textbf{0.778} & 0.751 & 0.707 \\
CDH & 3,359 & 1,002 (29.8\%) & 0.742 & \textbf{0.775} & 0.679 \\
\addlinespace[2pt]\multicolumn{6}{@{}l}{\textit{One-year office composite, registry update within 30 days}}\\[1pt]
Returning patients & 5,416 & 2,088 (38.6\%) & \textbf{0.797} & 0.778 & 0.703 \\
Held-out patients & 5,253 & 1,523 (29.0\%) & \textbf{0.776} & 0.754 & 0.704 \\
CDH & 5,630 & 2,149 (38.2\%) & 0.748 & \textbf{0.767} & 0.692 \\
\addlinespace[2pt]\multicolumn{6}{@{}l}{\textit{One-year composite from 24 hours, registry score available by the update}}\\[1pt]
Returning patients$^*$ & 563 & 135 (24.0\%) & \textbf{0.801} & 0.796 & 0.643 \\
Held-out patients & 2,440 & 320 (13.1\%) & \textbf{0.812} & 0.789 & 0.686 \\
CDH & 2,354 & 446 (18.9\%) & 0.758 & \textbf{0.793} & 0.642 \\
\bottomrule\end{tabular*}\par\endgroup
{\footnotesize $^*$ January only. All other rows average the three starts. Bold marks the highest displayed AUC regardless of statistical significance. Ties are unmarked. Event percentages use all N matched entries across starts. The first three blocks keep visit-start predictions and windows while allowing a later registry score. The final block requires the same visit in both samples and compares all models on outcomes starting at the 24-hour update. These analyses concern different subsets.\par}
\brief{Filing delays.} The median delays among 24-hour matches were 3.4, 4.7 and 4.8 hours for returning patients, held-out patients and CDH. The earliest registry update may incorporate information unavailable at the original visit start. A longer matching window changes both the interval available for documentation and the case mix.
\sheading{Supplementary Table 8. Selection of the tabular comparator}
\par\noindent\begingroup\setlength{\tabcolsep}{2pt}\renewcommand{\arraystretch}{1.16}\fontsize{8.5}{10.05}\selectfont
\begin{tabular*}{\linewidth}{@{\extracolsep{\fill}}lrrrrrr@{}}\toprule
\textbf{Outcome} & \textbf{Training rows} & \textbf{Rate} & \textbf{AUC} & \textbf{Fits} & \textbf{Best model} & \textbf{Best AUC} \\
\midrule
\addlinespace[2pt]\multicolumn{7}{@{}l}{\textit{Emergency and hospital care}}\\[1pt]
Hospital admission from ED & 3,222,803 & 0.05 & 0.867 & 6 & Mix6 & 0.867 \\
ED critical outcome, 12 h & 3,222,649 & 0.05 & 0.898 & 6 & Mix6 & 0.898 \\
ED re-presentation, 72 h & 2,524,477 & 0.05 & 0.752 & 6 & Mix6 & 0.752 \\
In-hospital mortality & 1,458,321 & 0.02 & 0.921 & 6 & Mix6 & 0.921 \\
ICU admission & 1,391,082 & 0.05 & 0.915 & 6 & Mix6 & 0.915 \\
ICU mortality & 230,311 & 0.05 & 0.905 & 6 & MEDSBoost & \textbf{0.910} \\
ICU readmission & 132,971 & 0.05 & 0.923 & 6 & MEDSBoost & \textbf{0.929} \\
All-cause readmission, 30 d & 1,416,957 & 0.10 & 0.817 & 6 & Mix6 & 0.817 \\
All-cause readmission, 90 d & 1,398,075 & 0.05 & 0.833 & 6 & Mix6 & 0.833 \\
Unplanned readmission, 30 d & 1,416,372 & 0.05 & 0.813 & 6 & MEDSBoost & \textbf{0.814} \\
Unplanned readmission, 90 d & 1,395,967 & 0.05 & 0.829 & 6 & Mix6 & 0.829 \\
\addlinespace[2pt]\multicolumn{7}{@{}l}{\textit{Office visit at start}}\\[1pt]
ED visit or admission, 30 d & 3,853,801 & 0.05 & 0.824 & 6 & Mix6 & 0.824 \\
ED visit or admission, 90 d & 3,769,935 & 0.05 & 0.824 & 5 & Mix6 & 0.824 \\
ED visit or admission, 180 d & 3,653,083 & 0.05 & 0.820 & 5 & Mix6 & 0.820 \\
ED visit or admission, 365 d & 3,427,474 & 0.10 & 0.816 & 6 & Mix6 & 0.816 \\
ED visit, 30 d & 3,853,634 & 0.02 & 0.817 & 5 & Mix6 & 0.817 \\
ED visit, 90 d & 3,768,778 & 0.10 & 0.817 & 5 & MEDSBoost & \textbf{0.818} \\
ED visit, 180 d & 3,649,527 & 0.05 & 0.817 & 5 & Mix6 & 0.817 \\
ED visit, 365 d & 3,416,791 & 0.02 & 0.819 & 6 & Mix6 & 0.819 \\
Hospital admission, 30 d & 3,853,184 & 0.10 & 0.884 & 5 & Mix6 & 0.884 \\
Hospital admission, 90 d & 3,766,267 & 0.05 & 0.882 & 5 & Mix6 & 0.882 \\
Hospital admission, 180 d & 3,641,523 & 0.05 & 0.876 & 6 & Mix6 & 0.876 \\
Hospital admission, 365 d & 3,390,453 & 0.05 & 0.868 & 6 & Mix6 & 0.868 \\
ED visit or unplanned admission, 30 d & 3,853,708 & 0.02 & 0.823 & 5 & Mix6 & 0.823 \\
ED visit or unplanned admission, 90 d & 3,769,228 & 0.05 & 0.825 & 5 & Mix6 & 0.825 \\
ED visit or unplanned admission, 180 d & 3,650,859 & 0.10 & 0.823 & 5 & Mix6 & 0.823 \\
ED visit or unplanned admission, 365 d & 3,420,786 & 0.02 & 0.822 & 6 & Mix6 & 0.822 \\
\addlinespace[2pt]\multicolumn{7}{@{}l}{\textit{Office visit at 24 hours}}\\[1pt]
ED visit or admission, 30 d & 3,853,541 & 0.05 & 0.844 & 5 & MEDSBoost & \textbf{0.845} \\
ED visit or admission, 90 d & 3,767,304 & 0.02 & 0.834 & 5 & MEDSBoost & 0.834 \\
ED visit or admission, 180 d & 3,652,175 & 0.05 & 0.828 & 5 & Mix6 & 0.828 \\
ED visit or admission, 365 d & 3,425,923 & 0.10 & 0.823 & 5 & Mix6 & 0.823 \\
ED visit, 30 d & 3,853,376 & 0.10 & 0.832 & 5 & Mix6 & 0.832 \\
ED visit, 90 d & 3,766,121 & 0.02 & 0.826 & 5 & Mix6 & 0.826 \\
ED visit, 180 d & 3,648,624 & 0.10 & 0.821 & 5 & Mix6 & 0.821 \\
ED visit, 365 d & 3,415,234 & 0.02 & 0.822 & 6 & Mix6 & 0.822 \\
Hospital admission, 30 d & 3,853,033 & 0.05 & 0.902 & 5 & Mix6 & 0.902 \\
Hospital admission, 90 d & 3,763,846 & 0.05 & 0.892 & 5 & Mix6 & 0.892 \\
Hospital admission, 180 d & 3,641,189 & 0.05 & 0.886 & 5 & Mix6 & 0.886 \\
Hospital admission, 365 d & 3,389,901 & 0.05 & 0.875 & 6 & Mix6 & 0.875 \\
ED visit or unplanned admission, 30 d & 3,853,450 & 0.10 & 0.839 & 5 & Mix6 & 0.839 \\
ED visit or unplanned admission, 90 d & 3,766,578 & 0.10 & 0.833 & 5 & Mix6 & 0.833 \\
ED visit or unplanned admission, 180 d & 3,649,948 & 0.05 & 0.828 & 5 & MEDSBoost & \textbf{0.829} \\
ED visit or unplanned admission, 365 d & 3,419,220 & 0.02 & 0.825 & 6 & Mix6 & 0.825 \\
\bottomrule\end{tabular*}\par\endgroup
{\footnotesize MEDSBoost Mix6 averages the predicted probabilities of six MEDSBoost models \citep{McDermott_2026_MEDSTAB_Software}. Training rows, learning rate and first AUC describe Mix6. Fits counts candidates with validation results. Selection used unrounded validation AUCs. Bold marks the highest displayed AUC regardless of statistical significance. Ties are unmarked. Rates were chosen separately for each task. All tasks used Mix6 for the paired comparisons. \par}
\sheading{Supplementary Table 9a. Start dates (Returning patients)}
\par\noindent\begingroup\setlength{\tabcolsep}{2pt}\renewcommand{\arraystretch}{1.15}\fontsize{8.45}{10.0}\selectfont
\begin{tabular*}{\linewidth}{@{\extracolsep{\fill}}lrrrrrrrrr@{}}\toprule
\textbf{Outcome} & \textbf{Jan. N} & \textbf{E} & \textbf{M} & \textbf{Feb. N} & \textbf{E} & \textbf{M} & \textbf{Apr. N} & \textbf{E} & \textbf{M} \\
\midrule
\addlinespace[2pt]\multicolumn{10}{@{}l}{\textit{Emergency and hospital care}}\\[1pt]
Hospital admission from ED & 10,000 & \textbf{0.896} & 0.881 & 10,000 & \textbf{0.890} & 0.877 & 10,000 & \textbf{0.884} & 0.867 \\
ED critical outcome, 12 h & 10,000 & \textbf{0.951} & 0.900 & 10,000 & \textbf{0.926} & 0.905 & 10,000 & \textbf{0.929} & 0.890 \\
ED re-presentation, 72 h & 10,000 & \textbf{0.736} & 0.728 & 10,000 & \textbf{0.763} & 0.760 & 10,000 & 0.752 & \textbf{0.760} \\
In-hospital mortality & 10,000 & \textbf{0.928} & 0.913 & 10,000 & \textbf{0.927} & 0.919 & 10,000 & \textbf{0.936} & 0.924 \\
ICU admission & 10,000 & \textbf{0.909} & 0.900 & 10,000 & \textbf{0.922} & 0.911 & 10,000 & \textbf{0.915} & 0.893 \\
ICU mortality & 10,000 & \textbf{0.889} & 0.877 & 10,000 & \textbf{0.889} & 0.879 & 10,000 & \textbf{0.896} & 0.883 \\
ICU readmission & 10,000 & \textbf{0.922} & 0.893 & 10,000 & \textbf{0.925} & 0.897 & 10,000 & \textbf{0.925} & 0.896 \\
All-cause readmission, 30 d & 9,999 & \textbf{0.838} & 0.828 & 10,000 & \textbf{0.834} & 0.829 & 9,999 & \textbf{0.816} & 0.814 \\
All-cause readmission, 90 d & 9,999 & 0.833 & 0.833 & 10,000 & 0.827 & 0.827 & 9,999 & \textbf{0.824} & 0.823 \\
Unplanned readmission, 30 d & 10,000 & \textbf{0.827} & 0.822 & 10,000 & \textbf{0.825} & 0.823 & 10,000 & 0.796 & 0.796 \\
Unplanned readmission, 90 d & 10,000 & 0.830 & \textbf{0.833} & 10,000 & 0.827 & \textbf{0.829} & 10,000 & 0.815 & \textbf{0.816} \\
\addlinespace[2pt]\multicolumn{10}{@{}l}{\textit{Office visit at start}}\\[1pt]
ED visit or admission, 30 d & 10,000 & \textbf{0.810} & 0.808 & 10,000 & \textbf{0.810} & 0.806 & 10,000 & 0.830 & \textbf{0.832} \\
ED visit or admission, 90 d & 10,000 & \textbf{0.814} & 0.808 & 10,000 & 0.808 & \textbf{0.813} & 10,000 & 0.830 & \textbf{0.833} \\
ED visit or admission, 180 d & 10,000 & \textbf{0.807} & 0.805 & 10,000 & 0.808 & \textbf{0.813} & 10,000 & 0.809 & \textbf{0.810} \\
ED visit or admission, 365 d & 10,000 & \textbf{0.798} & 0.775 & 10,000 & \textbf{0.805} & 0.782 & 10,000 & \textbf{0.802} & 0.772 \\
ED visit, 30 d & 10,000 & 0.787 & \textbf{0.799} & 10,000 & 0.796 & \textbf{0.799} & 10,000 & 0.819 & \textbf{0.824} \\
ED visit, 90 d & 10,000 & 0.805 & \textbf{0.810} & 10,000 & 0.796 & \textbf{0.803} & 10,000 & 0.823 & \textbf{0.826} \\
ED visit, 180 d & 10,000 & 0.797 & \textbf{0.803} & 10,000 & 0.796 & \textbf{0.802} & 10,000 & 0.807 & \textbf{0.811} \\
ED visit, 365 d & 10,000 & \textbf{0.794} & 0.777 & 10,000 & \textbf{0.802} & 0.779 & 10,000 & \textbf{0.807} & 0.779 \\
Hospital admission, 30 d & 10,000 & \textbf{0.896} & 0.873 & 10,000 & 0.897 & \textbf{0.903} & 10,000 & \textbf{0.888} & 0.878 \\
Hospital admission, 90 d & 10,000 & \textbf{0.886} & 0.869 & 10,000 & \textbf{0.889} & 0.886 & 10,000 & \textbf{0.889} & 0.886 \\
Hospital admission, 180 d & 10,000 & \textbf{0.877} & 0.865 & 10,000 & \textbf{0.890} & 0.885 & 10,000 & \textbf{0.874} & 0.866 \\
Hospital admission, 365 d & 10,000 & \textbf{0.862} & 0.839 & 10,000 & \textbf{0.876} & 0.859 & 10,000 & \textbf{0.858} & 0.828 \\
ED visit or unplanned admission, 30 d & 10,000 & 0.798 & \textbf{0.810} & 10,000 & 0.805 & \textbf{0.807} & 10,000 & 0.831 & \textbf{0.833} \\
ED visit or unplanned admission, 90 d & 10,000 & 0.811 & \textbf{0.816} & 10,000 & 0.806 & \textbf{0.814} & 10,000 & 0.829 & \textbf{0.833} \\
ED visit or unplanned admission, 180 d & 10,000 & 0.806 & \textbf{0.810} & 10,000 & 0.804 & \textbf{0.809} & 10,000 & 0.813 & \textbf{0.814} \\
ED visit or unplanned admission, 365 d & 10,000 & \textbf{0.798} & 0.780 & 10,000 & \textbf{0.805} & 0.781 & 10,000 & \textbf{0.810} & 0.777 \\
\addlinespace[2pt]\multicolumn{10}{@{}l}{\textit{Office visit at 24 hours}}\\[1pt]
ED visit or admission, 30 d & 10,000 & 0.833 & \textbf{0.842} & 10,000 & 0.854 & \textbf{0.857} & 10,000 & \textbf{0.859} & 0.858 \\
ED visit or admission, 90 d & 10,000 & 0.819 & \textbf{0.822} & 10,000 & \textbf{0.834} & 0.833 & 10,000 & \textbf{0.838} & 0.834 \\
ED visit or admission, 180 d & 10,000 & 0.814 & \textbf{0.815} & 10,000 & \textbf{0.825} & 0.823 & 10,000 & \textbf{0.823} & 0.822 \\
ED visit or admission, 365 d & 10,000 & \textbf{0.803} & 0.786 & 10,000 & \textbf{0.815} & 0.794 & 10,000 & \textbf{0.811} & 0.793 \\
ED visit, 30 d & 10,000 & 0.809 & \textbf{0.830} & 10,000 & 0.833 & \textbf{0.839} & 10,000 & 0.839 & \textbf{0.840} \\
ED visit, 90 d & 10,000 & 0.807 & \textbf{0.820} & 10,000 & 0.823 & \textbf{0.829} & 10,000 & 0.826 & 0.826 \\
ED visit, 180 d & 10,000 & 0.803 & \textbf{0.812} & 10,000 & 0.814 & \textbf{0.818} & 10,000 & 0.814 & \textbf{0.817} \\
ED visit, 365 d & 10,000 & \textbf{0.799} & 0.787 & 10,000 & \textbf{0.808} & 0.794 & 10,000 & \textbf{0.807} & 0.793 \\
Hospital admission, 30 d & 10,000 & \textbf{0.922} & 0.909 & 10,000 & \textbf{0.930} & 0.925 & 10,000 & \textbf{0.909} & 0.905 \\
Hospital admission, 90 d & 10,000 & \textbf{0.897} & 0.885 & 10,000 & \textbf{0.913} & 0.901 & 10,000 & \textbf{0.908} & 0.899 \\
Hospital admission, 180 d & 10,000 & \textbf{0.887} & 0.876 & 10,000 & \textbf{0.897} & 0.888 & 10,000 & \textbf{0.896} & 0.888 \\
Hospital admission, 365 d & 10,000 & \textbf{0.868} & 0.851 & 10,000 & \textbf{0.879} & 0.861 & 10,000 & \textbf{0.878} & 0.857 \\
ED visit or unplanned admission, 30 d & 10,000 & 0.820 & \textbf{0.839} & 10,000 & 0.847 & \textbf{0.851} & 10,000 & \textbf{0.850} & 0.848 \\
ED visit or unplanned admission, 90 d & 10,000 & 0.816 & \textbf{0.827} & 10,000 & 0.832 & \textbf{0.836} & 10,000 & 0.834 & \textbf{0.835} \\
ED visit or unplanned admission, 180 d & 10,000 & 0.813 & \textbf{0.820} & 10,000 & 0.823 & \textbf{0.825} & 10,000 & 0.821 & \textbf{0.824} \\
ED visit or unplanned admission, 365 d & 10,000 & \textbf{0.803} & 0.794 & 10,000 & \textbf{0.814} & 0.801 & 10,000 & \textbf{0.812} & 0.797 \\
\bottomrule\end{tabular*}\par\endgroup
{\footnotesize Each block contains the number of paired assessments and the AUCs of ETHOS (E) and Mix6 (M) for the study beginning on the first day of the indicated month in 2025. Bold marks the higher displayed AUC within each start regardless of statistical significance. Ties are unmarked. Patients could contribute once per start. Outcome definitions follow Supplementary Table 2.\par}
\sheading{Supplementary Table 9b. Start dates (Held-out patients)}
\par\noindent\begingroup\setlength{\tabcolsep}{2pt}\renewcommand{\arraystretch}{1.15}\fontsize{8.45}{10.0}\selectfont
\begin{tabular*}{\linewidth}{@{\extracolsep{\fill}}lrrrrrrrrr@{}}\toprule
\textbf{Outcome} & \textbf{Jan. N} & \textbf{E} & \textbf{M} & \textbf{Feb. N} & \textbf{E} & \textbf{M} & \textbf{Apr. N} & \textbf{E} & \textbf{M} \\
\midrule
\addlinespace[2pt]\multicolumn{10}{@{}l}{\textit{Emergency and hospital care}}\\[1pt]
Hospital admission from ED & 3,840 & \textbf{0.876} & 0.846 & 3,688 & \textbf{0.875} & 0.848 & 3,403 & \textbf{0.875} & 0.843 \\
ED critical outcome, 12 h & 3,837 & \textbf{0.945} & 0.904 & 3,685 & \textbf{0.941} & 0.899 & 3,400 & \textbf{0.936} & 0.894 \\
ED re-presentation, 72 h & 3,341 & 0.715 & \textbf{0.739} & 3,212 & 0.719 & \textbf{0.736} & 2,967 & 0.700 & \textbf{0.718} \\
In-hospital mortality & 1,685 & \textbf{0.965} & 0.960 & 1,609 & \textbf{0.965} & 0.960 & 1,477 & \textbf{0.964} & 0.963 \\
ICU admission & 1,645 & \textbf{0.922} & 0.916 & 1,568 & \textbf{0.918} & 0.913 & 1,439 & \textbf{0.917} & 0.913 \\
ICU mortality & 270 & \textbf{0.876} & 0.824 & 258 & \textbf{0.880} & 0.831 & 236 & \textbf{0.882} & 0.826 \\
ICU readmission & 222 & \textbf{0.901} & 0.878 & 215 & \textbf{0.921} & 0.895 & 197 & \textbf{0.918} & 0.906 \\
All-cause readmission, 30 d & 1,594 & \textbf{0.846} & 0.823 & 1,525 & \textbf{0.843} & 0.827 & 1,393 & \textbf{0.839} & 0.818 \\
All-cause readmission, 90 d & 1,458 & 0.824 & \textbf{0.830} & 1,389 & 0.823 & \textbf{0.831} & 1,253 & 0.820 & \textbf{0.834} \\
Unplanned readmission, 30 d & 1,594 & \textbf{0.830} & 0.816 & 1,525 & \textbf{0.828} & 0.818 & 1,393 & \textbf{0.823} & 0.814 \\
Unplanned readmission, 90 d & 1,458 & 0.827 & \textbf{0.831} & 1,389 & 0.826 & \textbf{0.830} & 1,253 & 0.823 & \textbf{0.833} \\
\addlinespace[2pt]\multicolumn{10}{@{}l}{\textit{Office visit at start}}\\[1pt]
ED visit or admission, 30 d & 10,000 & \textbf{0.793} & 0.776 & 10,000 & \textbf{0.787} & 0.769 & 10,000 & \textbf{0.803} & 0.793 \\
ED visit or admission, 90 d & 10,000 & \textbf{0.795} & 0.792 & 10,000 & \textbf{0.797} & 0.792 & 10,000 & \textbf{0.802} & 0.797 \\
ED visit or admission, 180 d & 10,000 & \textbf{0.789} & 0.787 & 10,000 & \textbf{0.791} & 0.789 & 10,000 & \textbf{0.794} & 0.791 \\
ED visit or admission, 365 d & 10,000 & \textbf{0.782} & 0.751 & 9,993 & \textbf{0.784} & 0.752 & 8,755 & \textbf{0.792} & 0.758 \\
ED visit, 30 d & 10,000 & \textbf{0.779} & 0.775 & 10,000 & \textbf{0.776} & 0.763 & 10,000 & \textbf{0.793} & 0.789 \\
ED visit, 90 d & 10,000 & \textbf{0.788} & 0.785 & 10,000 & \textbf{0.796} & 0.788 & 10,000 & \textbf{0.795} & 0.794 \\
ED visit, 180 d & 10,000 & \textbf{0.786} & 0.783 & 10,000 & \textbf{0.789} & 0.785 & 10,000 & \textbf{0.789} & 0.784 \\
ED visit, 365 d & 10,000 & \textbf{0.781} & 0.750 & 9,993 & \textbf{0.785} & 0.754 & 8,755 & \textbf{0.793} & 0.761 \\
Hospital admission, 30 d & 10,000 & \textbf{0.887} & 0.862 & 10,000 & \textbf{0.890} & 0.884 & 10,000 & 0.876 & 0.876 \\
Hospital admission, 90 d & 10,000 & \textbf{0.876} & 0.866 & 10,000 & \textbf{0.883} & 0.877 & 10,000 & \textbf{0.876} & 0.870 \\
Hospital admission, 180 d & 10,000 & \textbf{0.874} & 0.865 & 10,000 & \textbf{0.880} & 0.873 & 10,000 & \textbf{0.886} & 0.869 \\
Hospital admission, 365 d & 10,000 & \textbf{0.851} & 0.823 & 9,993 & \textbf{0.850} & 0.824 & 8,755 & \textbf{0.852} & 0.824 \\
ED visit or unplanned admission, 30 d & 10,000 & \textbf{0.785} & 0.783 & 10,000 & \textbf{0.782} & 0.769 & 10,000 & \textbf{0.798} & 0.793 \\
ED visit or unplanned admission, 90 d & 10,000 & \textbf{0.792} & 0.791 & 10,000 & \textbf{0.797} & 0.793 & 10,000 & 0.800 & \textbf{0.801} \\
ED visit or unplanned admission, 180 d & 10,000 & \textbf{0.790} & 0.789 & 10,000 & \textbf{0.792} & 0.789 & 10,000 & \textbf{0.794} & 0.793 \\
ED visit or unplanned admission, 365 d & 10,000 & \textbf{0.784} & 0.754 & 9,993 & \textbf{0.786} & 0.756 & 8,755 & \textbf{0.795} & 0.764 \\
\addlinespace[2pt]\multicolumn{10}{@{}l}{\textit{Office visit at 24 hours}}\\[1pt]
ED visit or admission, 30 d & 10,000 & \textbf{0.827} & 0.815 & 10,000 & \textbf{0.828} & 0.815 & 10,000 & \textbf{0.858} & 0.838 \\
ED visit or admission, 90 d & 10,000 & \textbf{0.816} & 0.812 & 10,000 & \textbf{0.816} & 0.814 & 10,000 & \textbf{0.829} & 0.822 \\
ED visit or admission, 180 d & 10,000 & 0.801 & \textbf{0.806} & 10,000 & 0.803 & \textbf{0.808} & 10,000 & 0.807 & \textbf{0.810} \\
ED visit or admission, 365 d & 10,000 & \textbf{0.790} & 0.765 & 9,984 & \textbf{0.792} & 0.767 & 8,747 & \textbf{0.799} & 0.771 \\
ED visit, 30 d & 10,000 & \textbf{0.811} & 0.796 & 10,000 & \textbf{0.813} & 0.798 & 10,000 & \textbf{0.845} & 0.820 \\
ED visit, 90 d & 10,000 & \textbf{0.805} & 0.802 & 10,000 & \textbf{0.811} & 0.809 & 10,000 & \textbf{0.823} & 0.812 \\
ED visit, 180 d & 10,000 & 0.793 & \textbf{0.797} & 10,000 & 0.797 & \textbf{0.800} & 10,000 & 0.799 & 0.799 \\
ED visit, 365 d & 10,000 & \textbf{0.784} & 0.762 & 9,984 & \textbf{0.789} & 0.766 & 8,747 & \textbf{0.795} & 0.771 \\
Hospital admission, 30 d & 10,000 & \textbf{0.920} & 0.896 & 10,000 & \textbf{0.923} & 0.908 & 10,000 & \textbf{0.929} & 0.908 \\
Hospital admission, 90 d & 10,000 & \textbf{0.898} & 0.885 & 10,000 & \textbf{0.900} & 0.889 & 10,000 & \textbf{0.896} & 0.891 \\
Hospital admission, 180 d & 10,000 & \textbf{0.888} & 0.880 & 10,000 & \textbf{0.892} & 0.886 & 10,000 & \textbf{0.899} & 0.887 \\
Hospital admission, 365 d & 10,000 & \textbf{0.866} & 0.844 & 9,984 & \textbf{0.865} & 0.845 & 8,747 & \textbf{0.865} & 0.842 \\
ED visit or unplanned admission, 30 d & 10,000 & \textbf{0.821} & 0.812 & 10,000 & \textbf{0.823} & 0.809 & 10,000 & \textbf{0.857} & 0.834 \\
ED visit or unplanned admission, 90 d & 10,000 & \textbf{0.812} & 0.811 & 10,000 & 0.815 & \textbf{0.816} & 10,000 & \textbf{0.829} & 0.823 \\
ED visit or unplanned admission, 180 d & 10,000 & 0.800 & \textbf{0.803} & 10,000 & 0.803 & \textbf{0.805} & 10,000 & 0.807 & 0.807 \\
ED visit or unplanned admission, 365 d & 10,000 & \textbf{0.791} & 0.772 & 9,984 & \textbf{0.794} & 0.776 & 8,747 & \textbf{0.800} & 0.781 \\
\bottomrule\end{tabular*}\par\endgroup
{\footnotesize Each block contains the number of paired assessments and the AUCs of ETHOS (E) and Mix6 (M) for the study beginning on the first day of the indicated month in 2025. Bold marks the higher displayed AUC within each start regardless of statistical significance. Ties are unmarked. Patients could contribute once per start. Outcome definitions follow Supplementary Table 2.\par}
\sheading{Supplementary Table 9c. Start dates (CDH)}
\par\noindent\begingroup\setlength{\tabcolsep}{2pt}\renewcommand{\arraystretch}{1.15}\fontsize{8.45}{10.0}\selectfont
\begin{tabular*}{\linewidth}{@{\extracolsep{\fill}}lrrrrrrrrr@{}}\toprule
\textbf{Outcome} & \textbf{Jan. N} & \textbf{E} & \textbf{M} & \textbf{Feb. N} & \textbf{E} & \textbf{M} & \textbf{Apr. N} & \textbf{E} & \textbf{M} \\
\midrule
\addlinespace[2pt]\multicolumn{10}{@{}l}{\textit{Emergency and hospital care}}\\[1pt]
Hospital admission from ED & 10,000 & \textbf{0.885} & 0.828 & 10,000 & \textbf{0.882} & 0.821 & 10,000 & \textbf{0.872} & 0.801 \\
ED critical outcome, 12 h & 10,000 & \textbf{0.932} & 0.871 & 10,000 & \textbf{0.938} & 0.860 & 10,000 & \textbf{0.940} & 0.885 \\
ED re-presentation, 72 h & 10,000 & 0.662 & \textbf{0.671} & 10,000 & 0.657 & \textbf{0.663} & 10,000 & 0.678 & \textbf{0.685} \\
In-hospital mortality & 7,541 & \textbf{0.945} & 0.933 & 7,225 & \textbf{0.945} & 0.934 & 6,591 & 0.940 & \textbf{0.941} \\
ICU admission & 7,349 & \textbf{0.916} & 0.896 & 7,038 & \textbf{0.914} & 0.897 & 6,422 & \textbf{0.911} & 0.896 \\
ICU mortality & 966 & \textbf{0.894} & 0.816 & 918 & \textbf{0.894} & 0.807 & 822 & \textbf{0.893} & 0.810 \\
ICU readmission & 614 & \textbf{0.844} & 0.755 & 582 & \textbf{0.833} & 0.750 & 514 & \textbf{0.818} & 0.742 \\
All-cause readmission, 30 d & 7,044 & 0.780 & \textbf{0.781} & 6,753 & 0.779 & 0.779 & 6,146 & 0.783 & 0.783 \\
All-cause readmission, 90 d & 6,466 & 0.789 & \textbf{0.796} & 6,166 & 0.790 & \textbf{0.798} & 5,542 & 0.789 & \textbf{0.797} \\
Unplanned readmission, 30 d & 7,044 & \textbf{0.787} & 0.786 & 6,753 & \textbf{0.786} & 0.784 & 6,146 & \textbf{0.789} & 0.787 \\
Unplanned readmission, 90 d & 6,466 & 0.794 & \textbf{0.803} & 6,166 & 0.795 & \textbf{0.804} & 5,542 & 0.794 & \textbf{0.803} \\
\addlinespace[2pt]\multicolumn{10}{@{}l}{\textit{Office visit at start}}\\[1pt]
ED visit or admission, 30 d & 10,000 & 0.726 & \textbf{0.734} & 10,000 & \textbf{0.762} & 0.749 & 10,000 & 0.765 & \textbf{0.774} \\
ED visit or admission, 90 d & 10,000 & 0.756 & \textbf{0.763} & 10,000 & \textbf{0.769} & 0.766 & 10,000 & 0.768 & \textbf{0.776} \\
ED visit or admission, 180 d & 10,000 & 0.763 & \textbf{0.773} & 10,000 & 0.766 & \textbf{0.768} & 10,000 & 0.755 & \textbf{0.767} \\
ED visit or admission, 365 d & 10,000 & \textbf{0.766} & 0.763 & 10,000 & \textbf{0.761} & 0.753 & 10,000 & \textbf{0.757} & 0.756 \\
ED visit, 30 d & 10,000 & 0.719 & \textbf{0.730} & 10,000 & \textbf{0.752} & 0.744 & 10,000 & 0.762 & \textbf{0.775} \\
ED visit, 90 d & 10,000 & 0.753 & \textbf{0.763} & 10,000 & 0.766 & \textbf{0.769} & 10,000 & 0.767 & \textbf{0.778} \\
ED visit, 180 d & 10,000 & 0.761 & \textbf{0.770} & 10,000 & 0.764 & \textbf{0.767} & 10,000 & 0.757 & \textbf{0.769} \\
ED visit, 365 d & 10,000 & \textbf{0.767} & 0.761 & 10,000 & \textbf{0.762} & 0.752 & 10,000 & \textbf{0.761} & 0.755 \\
Hospital admission, 30 d & 10,000 & 0.833 & \textbf{0.838} & 10,000 & 0.879 & \textbf{0.885} & 10,000 & 0.904 & 0.904 \\
Hospital admission, 90 d & 10,000 & \textbf{0.860} & 0.858 & 10,000 & \textbf{0.896} & 0.882 & 10,000 & \textbf{0.901} & 0.889 \\
Hospital admission, 180 d & 10,000 & \textbf{0.876} & 0.873 & 10,000 & \textbf{0.886} & 0.882 & 10,000 & \textbf{0.878} & 0.868 \\
Hospital admission, 365 d & 10,000 & \textbf{0.859} & 0.846 & 10,000 & \textbf{0.872} & 0.853 & 10,000 & \textbf{0.870} & 0.846 \\
ED visit or unplanned admission, 30 d & 10,000 & 0.723 & \textbf{0.737} & 10,000 & \textbf{0.755} & 0.748 & 10,000 & 0.766 & \textbf{0.778} \\
ED visit or unplanned admission, 90 d & 10,000 & 0.756 & \textbf{0.765} & 10,000 & 0.767 & \textbf{0.770} & 10,000 & 0.769 & \textbf{0.781} \\
ED visit or unplanned admission, 180 d & 10,000 & 0.762 & \textbf{0.772} & 10,000 & 0.765 & \textbf{0.767} & 10,000 & 0.758 & \textbf{0.771} \\
ED visit or unplanned admission, 365 d & 10,000 & \textbf{0.767} & 0.759 & 10,000 & \textbf{0.762} & 0.751 & 10,000 & \textbf{0.761} & 0.755 \\
\addlinespace[2pt]\multicolumn{10}{@{}l}{\textit{Office visit at 24 hours}}\\[1pt]
ED visit or admission, 30 d & 10,000 & 0.761 & \textbf{0.773} & 10,000 & \textbf{0.784} & 0.778 & 10,000 & 0.784 & \textbf{0.800} \\
ED visit or admission, 90 d & 10,000 & 0.771 & \textbf{0.779} & 10,000 & 0.778 & \textbf{0.786} & 10,000 & 0.776 & \textbf{0.782} \\
ED visit or admission, 180 d & 10,000 & 0.774 & \textbf{0.776} & 10,000 & 0.771 & \textbf{0.778} & 10,000 & 0.759 & \textbf{0.768} \\
ED visit or admission, 365 d & 10,000 & \textbf{0.772} & 0.770 & 10,000 & \textbf{0.765} & 0.764 & 10,000 & 0.757 & \textbf{0.758} \\
ED visit, 30 d & 10,000 & 0.750 & \textbf{0.764} & 10,000 & 0.773 & \textbf{0.781} & 10,000 & 0.782 & \textbf{0.800} \\
ED visit, 90 d & 10,000 & 0.767 & \textbf{0.776} & 10,000 & 0.774 & \textbf{0.791} & 10,000 & 0.775 & \textbf{0.786} \\
ED visit, 180 d & 10,000 & 0.770 & \textbf{0.776} & 10,000 & 0.768 & \textbf{0.780} & 10,000 & 0.761 & \textbf{0.774} \\
ED visit, 365 d & 10,000 & \textbf{0.772} & 0.770 & 10,000 & \textbf{0.768} & 0.765 & 10,000 & \textbf{0.761} & 0.760 \\
Hospital admission, 30 d & 10,000 & 0.873 & \textbf{0.874} & 10,000 & 0.896 & \textbf{0.900} & 10,000 & 0.920 & \textbf{0.923} \\
Hospital admission, 90 d & 10,000 & \textbf{0.883} & 0.876 & 10,000 & \textbf{0.903} & 0.893 & 10,000 & \textbf{0.914} & 0.905 \\
Hospital admission, 180 d & 10,000 & \textbf{0.884} & 0.882 & 10,000 & \textbf{0.894} & 0.884 & 10,000 & \textbf{0.885} & 0.870 \\
Hospital admission, 365 d & 10,000 & \textbf{0.865} & 0.856 & 10,000 & \textbf{0.878} & 0.861 & 10,000 & \textbf{0.877} & 0.853 \\
ED visit or unplanned admission, 30 d & 10,000 & 0.758 & \textbf{0.771} & 10,000 & 0.781 & \textbf{0.783} & 10,000 & 0.785 & \textbf{0.802} \\
ED visit or unplanned admission, 90 d & 10,000 & 0.769 & \textbf{0.779} & 10,000 & 0.776 & \textbf{0.791} & 10,000 & 0.777 & \textbf{0.789} \\
ED visit or unplanned admission, 180 d & 10,000 & 0.772 & \textbf{0.778} & 10,000 & 0.770 & \textbf{0.781} & 10,000 & 0.762 & \textbf{0.774} \\
ED visit or unplanned admission, 365 d & 10,000 & \textbf{0.773} & 0.771 & 10,000 & 0.767 & \textbf{0.768} & 10,000 & 0.761 & \textbf{0.764} \\
\bottomrule\end{tabular*}\par\endgroup
{\footnotesize Each block contains the number of paired assessments and the AUCs of ETHOS (E) and Mix6 (M) for the study beginning on the first day of the indicated month in 2025. Bold marks the higher displayed AUC within each start regardless of statistical significance. Ties are unmarked. Patients could contribute once per start. Outcome definitions follow Supplementary Table 2.\par}


\begin{thebibliography}{39}
\providecommand{\natexlab}[1]{#1}
\providecommand{\url}[1]{\texttt{#1}}
\expandafter\ifx\csname urlstyle\endcsname\relax
  \providecommand{\doi}[1]{doi: #1}\else
  \providecommand{\doi}{doi: \begingroup \urlstyle{rm}\Url}\fi

\bibitem[Amar et~al.(2026)Amar, Liu, Breschi, Zhang, Kheradpour, Li, Lehmann,
  Giulianelli, Edwards, Jia, Nola, Mani, Vats, Tetreault, Chen, and
  McLean]{Amar_2026}
J.~Amar, E.~Liu, A.~Breschi, L.~Zhang, P.~Kheradpour, S.~Li, L.~S. Lehmann,
  A.~Giulianelli, M.~D. Edwards, Y.~Jia, D.~Nola, R.~Mani, P.~Vats,
  J.~Tetreault, T.~J. Chen, and C.~Y. McLean.
\newblock Integrating genomics into multimodal {EHR} foundation models.
\newblock In \emph{6th Machine Learning for Health ({ML4H}) Symposium}, 2026.
\newblock URL \url{https://openreview.net/forum?id=IjbgugCOpu}.

\bibitem[Arnrich et~al.(2024)Arnrich, Choi, Fries, McDermott, Oh, Pollard,
  Shah, Steinberg, Wornow, and van~de Water]{Arnrich_2024}
B.~Arnrich, E.~Choi, J.~A. Fries, M.~B.~A. McDermott, J.~Oh, T.~J. Pollard,
  N.~Shah, E.~Steinberg, M.~Wornow, and R.~van~de Water.
\newblock {Medical Event Data Standard} ({MEDS}): facilitating machine learning
  for health.
\newblock In \emph{ICLR 2024 Workshop on Learning from Time Series for Health},
  2024.
\newblock URL \url{https://openreview.net/forum?id=IsHy2ebjIG}.

\bibitem[Bates et~al.(2014)Bates, Saria, Ohno-Machado, Shah, and
  Escobar]{Bates_2014}
D.~W. Bates, S.~Saria, L.~Ohno-Machado, A.~Shah, and G.~Escobar.
\newblock Big data in health care: using analytics to identify and manage
  high-risk and high-cost patients.
\newblock \emph{Health Affairs}, 33\penalty0 (7):\penalty0 1123--1131, 2014.
\newblock \doi{10.1377/hlthaff.2014.0041}.

\bibitem[Billings et~al.(2000)Billings, Parikh, and Mijanovich]{Billings_2000}
J.~Billings, N.~Parikh, and T.~Mijanovich.
\newblock Emergency department use in {New York City}: a substitute for primary
  care?
\newblock Issue Brief 433, The Commonwealth Fund, 2000.
\newblock URL \url{https://pubmed.ncbi.nlm.nih.gov/11665698/}.

\bibitem[Collins et~al.(2024)Collins, Moons, Dhiman, Riley, Beam, Van~Calster,
  Ghassemi, Liu, Reitsma, van Smeden, Boulesteix, Camaradou, Celi, Denaxas,
  Denniston, Glocker, Golub, Harvey, Heinze, Hoffman, Kengne, Lam, Lee, Loder,
  Maier-Hein, Mateen, McCradden, Oakden-Rayner, Ordish, Parnell, Rose, Singh,
  Wynants, and Logullo]{Collins_2024}
G.~S. Collins, K.~G.~M. Moons, P.~Dhiman, R.~D. Riley, A.~L. Beam,
  B.~Van~Calster, M.~Ghassemi, X.~Liu, J.~B. Reitsma, M.~van Smeden, A.-L.
  Boulesteix, J.~C. Camaradou, L.~A. Celi, S.~Denaxas, A.~K. Denniston,
  B.~Glocker, R.~M. Golub, H.~Harvey, G.~Heinze, M.~M. Hoffman, A.~P. Kengne,
  E.~Lam, N.~Lee, E.~W. Loder, L.~Maier-Hein, B.~A. Mateen, M.~D. McCradden,
  L.~Oakden-Rayner, J.~Ordish, R.~Parnell, S.~Rose, K.~Singh, L.~Wynants, and
  P.~Logullo.
\newblock {TRIPOD+AI} statement: updated guidance for reporting clinical
  prediction models that use regression or machine learning methods.
\newblock \emph{BMJ}, 385:\penalty0 e078378, 2024.
\newblock \doi{10.1136/bmj-2023-078378}.

\bibitem[Ellershaw et~al.(2026)Ellershaw, Shah, Dobson, and
  Tomlinson]{Ellershaw_2026}
S.~Ellershaw, A.~D. Shah, R.~Dobson, and C.~Tomlinson.
\newblock Quantifying the silent failure modes of generative electronic health
  record models.
\newblock In \emph{6th Machine Learning for Health ({ML4H}) Symposium}, 2026.
\newblock URL \url{https://openreview.net/forum?id=jGpSJMv9Bl}.

\bibitem[Finlayson et~al.(2021)Finlayson, Subbaswamy, Singh, Bowers, Kupke,
  Zittrain, Kohane, and Saria]{Finlayson_2021}
S.~G. Finlayson, A.~Subbaswamy, K.~Singh, J.~Bowers, A.~Kupke, J.~Zittrain,
  I.~S. Kohane, and S.~Saria.
\newblock The clinician and dataset shift in artificial intelligence.
\newblock \emph{New England Journal of Medicine}, 385\penalty0 (3):\penalty0
  283--286, 2021.
\newblock \doi{10.1056/NEJMc2104626}.

\bibitem[Guo et~al.(2021)Guo, Pfohl, Fries, Posada, Fleming, Aftandilian, Shah,
  and Sung]{Guo_2021}
L.~L. Guo, S.~R. Pfohl, J.~Fries, J.~Posada, S.~L. Fleming, C.~Aftandilian,
  N.~Shah, and L.~Sung.
\newblock Systematic review of approaches to preserve machine learning
  performance in the presence of temporal dataset shift in clinical medicine.
\newblock \emph{Applied Clinical Informatics}, 12\penalty0 (4):\penalty0
  808--815, 2021.
\newblock \doi{10.1055/s-0041-1735184}.

\bibitem[Guo et~al.(2023)Guo, Steinberg, Fleming, Posada, Lemmon, Pfohl, Shah,
  Fries, and Sung]{Guo_2023}
L.~L. Guo, E.~Steinberg, S.~L. Fleming, J.~Posada, J.~Lemmon, S.~R. Pfohl,
  N.~Shah, J.~Fries, and L.~Sung.
\newblock {EHR} foundation models improve robustness in the presence of
  temporal distribution shift.
\newblock \emph{Scientific Reports}, 13:\penalty0 3767, 2023.
\newblock \doi{10.1038/s41598-023-30820-8}.

\bibitem[Jiang et~al.(2023)Jiang, Liu, Nejatian, Nasir-Moin, Wang, Abidin,
  Eaton, Riina, Laufer, Punjabi, Miceli, Kim, Orillac, Schnurman, Livia, Weiss,
  Kurland, Neifert, Dastagirzada, Kondziolka, Cheung, Yang, Cao, Flores, Costa,
  Aphinyanaphongs, Cho, and Oermann]{Jiang_2023}
L.~Y. Jiang, X.~C. Liu, N.~P. Nejatian, M.~Nasir-Moin, D.~Wang, A.~Abidin,
  K.~Eaton, H.~A. Riina, I.~Laufer, P.~Punjabi, M.~Miceli, N.~C. Kim,
  C.~Orillac, Z.~Schnurman, C.~Livia, H.~Weiss, D.~Kurland, S.~Neifert,
  Y.~Dastagirzada, D.~Kondziolka, A.~T.~M. Cheung, G.~Yang, M.~Cao, M.~Flores,
  A.~B. Costa, Y.~Aphinyanaphongs, K.~Cho, and E.~K. Oermann.
\newblock Health system-scale language models are all-purpose prediction
  engines.
\newblock \emph{Nature}, 619\penalty0 (7969):\penalty0 357--362, 2023.
\newblock \doi{10.1038/s41586-023-06160-y}.

\bibitem[Johnston et~al.(2017)Johnston, Allen, Melanson, and
  Pitts]{Johnston_2017}
K.~J. Johnston, L.~Allen, T.~A. Melanson, and S.~R. Pitts.
\newblock A ``patch'' to the {NYU} emergency department visit algorithm.
\newblock \emph{Health Services Research}, 52\penalty0 (4):\penalty0
  1264--1276, 2017.
\newblock \doi{10.1111/1475-6773.12638}.

\bibitem[Kraljevic et~al.(2024)Kraljevic, Bean, Shek, Bendayan, Hemingway,
  Yeung, Deng, Balston, Ross, Idowu, Teo, and Dobson]{Kraljevic_2024}
Z.~Kraljevic, D.~Bean, A.~Shek, R.~Bendayan, H.~Hemingway, J.~A. Yeung,
  A.~Deng, A.~Balston, J.~Ross, E.~Idowu, J.~T. Teo, and R.~J.~B. Dobson.
\newblock Foresight---a generative pretrained transformer for modelling of
  patient timelines using electronic health records: a retrospective modelling
  study.
\newblock \emph{The Lancet Digital Health}, 6\penalty0 (4):\penalty0
  e281--e290, 2024.
\newblock \doi{10.1016/S2589-7500(24)00025-6}.

\bibitem[Li et~al.(2020)Li, Rao, Solares, Hassaine, Ramakrishnan, Canoy, Zhu,
  Rahimi, and Salimi-Khorshidi]{Li_2020}
Y.~Li, S.~Rao, J.~R.~A. Solares, A.~Hassaine, R.~Ramakrishnan, D.~Canoy,
  Y.~Zhu, K.~Rahimi, and G.~Salimi-Khorshidi.
\newblock {BEHRT}: transformer for electronic health records.
\newblock \emph{Scientific Reports}, 10:\penalty0 7155, 2020.
\newblock \doi{10.1038/s41598-020-62922-y}.

\bibitem[Lyu et~al.(2026)Lyu, Li, Hou, Hong, and Zhou]{Lyu_2026_TWICE}
Z.~Lyu, Y.~Li, P.~C. Hou, P.~Hong, and L.~Zhou.
\newblock {TWICE}: toward a digital twin of {ICU} patients with a generative
  event model for forecasting trajectories and simulating treatment response,
  2026.
\newblock URL \url{https://arxiv.org/abs/2611.27028}.
\newblock Preprint.

\bibitem[{Mass General Brigham}(n.d.)]{MGB_CDH}
{Mass General Brigham}.
\newblock {Cooley Dickinson Hospital}.
\newblock
  \href{https://www.massgeneralbrigham.org/en/locations/northampton-ma/cooley-dickinson-hospital-loc0000280445}{Hospital
  profile}, n.d.
\newblock Accessed 15 December 2026.

\bibitem[McDermott et~al.(2026{\natexlab{a}})McDermott, Oufattole, and
  Bergamaschi]{McDermott_2026_MEDSTAB_Software}
M.~McDermott, N.~Oufattole, and T.~Bergamaschi.
\newblock {MEDS-Tab}: tabular {AutoML} and {MEDSBoost} software,
  2026{\natexlab{a}}.
\newblock URL
  \url{https://github.com/mmcdermott/MEDS_Tabular_AutoML/tree/0.6.0}.
\newblock Version 0.6.0. Accessed 15 December 2026.

\bibitem[McDermott et~al.(2026{\natexlab{b}})McDermott, Steinberg, Fries,
  van~de Water, Pang, Rockenschaub, Renc, Oh, Stankevičiūtė, Xu, Pollard,
  Oufattole, Wornow, Bergamaschi, Jeong, Lee, Jeanselme, Klein, Odgaard,
  Montgomery, Sitek, Nielsen, Chiang, Dagan, Kohane, Joshi, Choi, and
  Shah]{McDermott_2026_MEDS}
M.~B.~A. McDermott, E.~Steinberg, J.~A. Fries, R.~P. van~de Water, C.~Pang,
  P.~Rockenschaub, P.~Renc, J.~Oh, K.~Stankevičiūtė, J.~Xu, T.~J. Pollard,
  N.~Oufattole, M.~Wornow, T.~S. Bergamaschi, H.~Jeong, S.~A. Lee,
  V.~Jeanselme, K.~V. Klein, M.~Odgaard, M.~E. Montgomery, A.~Sitek,
  M.~Nielsen, J.~N. Chiang, N.~Dagan, I.~Kohane, S.~Joshi, E.~Choi, and N.~H.
  Shah.
\newblock {MEDS}---an emerging data standard and ecosystem for health {AI}
  research.
\newblock \emph{NEJM AI}, 3\penalty0 (6):\penalty0 AIra2501253,
  2026{\natexlab{b}}.
\newblock \doi{10.1056/AIra2501253}.

\bibitem[Nestor et~al.(2019)Nestor, McDermott, Boag, Berner, Naumann, Hughes,
  Goldenberg, and Ghassemi]{Nestor_2019}
B.~Nestor, M.~B.~A. McDermott, W.~Boag, G.~Berner, T.~Naumann, M.~C. Hughes,
  A.~Goldenberg, and M.~Ghassemi.
\newblock Feature robustness in non-stationary health records: caveats to
  deployable model performance in common clinical machine learning tasks.
\newblock In \emph{Proceedings of the 4th Machine Learning for Healthcare
  Conference}, volume 106 of \emph{Proceedings of Machine Learning Research},
  pages 381--405. PMLR, 2019.
\newblock URL \url{https://proceedings.mlr.press/v106/nestor19a.html}.

\bibitem[Oufattole et~al.(2024)Oufattole, Bergamaschi, Kolo, Jeong, Gaggin,
  Stultz, and McDermott]{Oufattole_2024}
N.~Oufattole, T.~Bergamaschi, A.~Kolo, H.~Jeong, H.~Gaggin, C.~M. Stultz, and
  M.~B.~A. McDermott.
\newblock {MEDS-Tab}: automated tabularization and baseline methods for {MEDS}
  datasets, 2024.
\newblock URL \url{https://arxiv.org/abs/2411.00200}.
\newblock Preprint.

\bibitem[Rajamohan et~al.(2025)Rajamohan, Gao, Zhu, Huang, Chen, Cho, Deniz,
  and Razavian]{Rajamohan_2025}
H.~R. Rajamohan, X.~Gao, W.~Zhu, S.-L. Huang, L.~Chen, K.~Cho, C.~M. Deniz, and
  N.~Razavian.
\newblock Foundation models for clinical records at health system scale.
\newblock In \emph{1st {ICML} Workshop on Foundation Models for Structured
  Data}, 2025.
\newblock URL \url{https://openreview.net/forum?id=bnX1KRerWl}.

\bibitem[Rasmy et~al.(2021)Rasmy, Xiang, Xie, Tao, and Zhi]{Rasmy_2021}
L.~Rasmy, Y.~Xiang, Z.~Xie, C.~Tao, and D.~Zhi.
\newblock {Med-BERT}: pretrained contextualized embeddings on large-scale
  structured electronic health records for disease prediction.
\newblock \emph{npj Digital Medicine}, 4:\penalty0 86, 2021.
\newblock \doi{10.1038/s41746-021-00455-y}.

\bibitem[Redekop et~al.(2025)Redekop, Wang, Kulkarni, Pleasure, Chin,
  Hassanzadeh, Hill, Emami, Speier, and Arnold]{Redekop_2025}
E.~Redekop, Z.~Wang, R.~Kulkarni, M.~Pleasure, A.~Chin, H.~R. Hassanzadeh,
  B.~L. Hill, M.~Emami, W.~F. Speier, and C.~W. Arnold.
\newblock Zero-shot medical event prediction using a generative pretrained
  transformer on electronic health records.
\newblock \emph{Journal of the American Medical Informatics Association},
  32\penalty0 (12):\penalty0 1833--1842, 2025.
\newblock \doi{10.1093/jamia/ocaf160}.

\bibitem[Renc et~al.(2024)Renc, Jia, Samir, Was, Li, Bates, and
  Sitek]{Renc_2024}
P.~Renc, Y.~Jia, A.~E. Samir, J.~Was, Q.~Li, D.~W. Bates, and A.~Sitek.
\newblock Zero shot health trajectory prediction using transformer.
\newblock \emph{npj Digital Medicine}, 7:\penalty0 256, 2024.
\newblock \doi{10.1038/s41746-024-01235-0}.

\bibitem[Renc et~al.(2025)Renc, Grzeszczyk, Oufattole, Goode, Jia, Bieganski,
  McDermott, Was, Samir, Cunningham, Bates, and Sitek]{Renc_2025}
P.~Renc, M.~K. Grzeszczyk, N.~Oufattole, D.~Goode, Y.~Jia, S.~Bieganski,
  M.~B.~A. McDermott, J.~Was, A.~E. Samir, J.~W. Cunningham, D.~W. Bates, and
  A.~Sitek.
\newblock Foundation model of electronic medical records for adaptive risk
  estimation.
\newblock \emph{GigaScience}, 14:\penalty0 giaf107, 2025.
\newblock \doi{10.1093/gigascience/giaf107}.

\bibitem[Riley et~al.(2024)Riley, Archer, Snell, Ensor, Dhiman, Martin,
  Bonnett, and Collins]{Riley_2024}
R.~D. Riley, L.~Archer, K.~I.~E. Snell, J.~Ensor, P.~Dhiman, G.~P. Martin,
  L.~J. Bonnett, and G.~S. Collins.
\newblock Evaluation of clinical prediction models (part 2): how to undertake
  an external validation study.
\newblock \emph{BMJ}, 384:\penalty0 e074820, 2024.
\newblock \doi{10.1136/bmj-2023-074820}.

\bibitem[Shmatko et~al.(2025)Shmatko, Jung, Gaurav, Brunak, Mortensen, Birney,
  Fitzgerald, and Gerstung]{Shmatko_2025}
A.~Shmatko, A.~W. Jung, K.~Gaurav, S.~Brunak, L.~H. Mortensen, E.~Birney,
  T.~Fitzgerald, and M.~Gerstung.
\newblock Learning the natural history of human disease with generative
  transformers.
\newblock \emph{Nature}, 647\penalty0 (8088):\penalty0 248--256, 2025.
\newblock \doi{10.1038/s41586-025-09529-3}.

\bibitem[Sitek and Bates(2026)]{Sitek_2026}
A.~Sitek and D.~W. Bates.
\newblock Beyond language: generative artificial intelligence as a general
  computing model for medicine.
\newblock \emph{The Lancet Digital Health}, 8\penalty0 (8):\penalty0 101011,
  2026.
\newblock \doi{10.1016/j.landig.2026.101011}.

\bibitem[Solo et~al.(2026)Solo, McDermott, Parker, Ramadan, Burkhart, and
  Beaulieu-Jones]{Solo_2026}
L.~Solo, M.~B.~A. McDermott, W.~F. Parker, B.~Ramadan, M.~C. Burkhart, and
  B.~K. Beaulieu-Jones.
\newblock Efficient generative prediction for {EHR} foundation models: the
  {SCOPE} and {REACH} estimators, 2026.
\newblock URL \url{https://arxiv.org/abs/2602.03730}.
\newblock Preprint.

\bibitem[Steinberg et~al.(2021)Steinberg, Jung, Fries, Corbin, Pfohl, and
  Shah]{Steinberg_2021}
E.~Steinberg, K.~Jung, J.~A. Fries, C.~K. Corbin, S.~R. Pfohl, and N.~H. Shah.
\newblock Language models are an effective representation learning technique
  for electronic health record data.
\newblock \emph{Journal of Biomedical Informatics}, 113:\penalty0 103637, 2021.
\newblock \doi{10.1016/j.jbi.2020.103637}.

\bibitem[Steinberg et~al.(2024)Steinberg, Fries, Xu, and
  Shah]{Steinberg_2024_MOTOR}
E.~Steinberg, J.~A. Fries, Y.~Xu, and N.~H. Shah.
\newblock {MOTOR}: a time-to-event foundation model for structured medical
  records.
\newblock In \emph{The Twelfth International Conference on Learning
  Representations (ICLR 2024)}, 2024.
\newblock URL \url{https://openreview.net/forum?id=NialiwI2V6}.

\bibitem[Tirler et~al.(2026)Tirler, Elbers, and Rockenschaub]{Tirler_2026}
P.~Tirler, P.~Elbers, and P.~Rockenschaub.
\newblock {ETHOS-flex}: Autoregressive generation of irregular, mixed-type
  clinical event sequences.
\newblock arXiv:2612.05255, 2026.
\newblock URL \url{https://arxiv.org/abs/2612.05255}.
\newblock Preprint.

\bibitem[Van~Calster et~al.(2019)Van~Calster, McLernon, van Smeden, Wynants,
  Steyerberg, and {STRATOS Topic Group on Evaluating Diagnostic Tests and
  Prediction Models}]{VanCalster_2019}
B.~Van~Calster, D.~J. McLernon, M.~van Smeden, L.~Wynants, E.~W. Steyerberg,
  and {STRATOS Topic Group on Evaluating Diagnostic Tests and Prediction
  Models}.
\newblock Calibration: the {Achilles} heel of predictive analytics.
\newblock \emph{BMC Medicine}, 17:\penalty0 230, 2019.
\newblock \doi{10.1186/s12916-019-1466-7}.

\bibitem[Waxler et~al.(2025)Waxler, Blazek, White, Sneider, Chung, Nagarathnam,
  Williams, Voeller, Wong, Swanhorst, Zhang, Usuyama, Wong, Naumann, Poon,
  Loza, Meeker, Hain, and Shah]{Waxler_2025}
S.~Waxler, P.~Blazek, D.~White, D.~Sneider, K.~Chung, M.~Nagarathnam,
  P.~Williams, H.~Voeller, K.~Wong, M.~Swanhorst, S.~Zhang, N.~Usuyama,
  C.~Wong, T.~Naumann, H.~Poon, A.~Loza, D.~Meeker, S.~Hain, and R.~Shah.
\newblock Generative medical event models improve with scale, 2025.
\newblock URL \url{https://arxiv.org/abs/2508.12104}.
\newblock Preprint.

\bibitem[Wei et~al.(2016)Wei, Teixeira, Mo, Cronin, Warner, and
  Denny]{Wei_2016}
W.-Q. Wei, P.~L. Teixeira, H.~Mo, R.~M. Cronin, J.~L. Warner, and J.~C. Denny.
\newblock Combining billing codes, clinical notes, and medications from
  electronic health records provides superior phenotyping performance.
\newblock \emph{Journal of the American Medical Informatics Association},
  23\penalty0 (e1):\penalty0 e20--e27, 2016.
\newblock \doi{10.1093/jamia/ocv130}.

\bibitem[Wong et~al.(2021)Wong, Otles, Donnelly, Krumm, McCullough,
  DeTroyer-Cooley, Pestrue, Phillips, Konye, Penoza, Ghous, and
  Singh]{Wong_2021}
A.~Wong, E.~Otles, J.~P. Donnelly, A.~Krumm, J.~McCullough, O.~DeTroyer-Cooley,
  J.~Pestrue, M.~Phillips, J.~Konye, C.~Penoza, M.~Ghous, and K.~Singh.
\newblock External validation of a widely implemented proprietary sepsis
  prediction model in hospitalized patients.
\newblock \emph{JAMA Internal Medicine}, 181\penalty0 (8):\penalty0 1065--1070,
  2021.
\newblock \doi{10.1001/jamainternmed.2021.2626}.

\bibitem[Wornow et~al.(2023)Wornow, Xu, Thapa, Patel, Steinberg, Fleming,
  Pfeffer, Fries, and Shah]{Wornow_2023}
M.~Wornow, Y.~Xu, R.~Thapa, B.~Patel, E.~Steinberg, S.~Fleming, M.~A. Pfeffer,
  J.~Fries, and N.~H. Shah.
\newblock The shaky foundations of large language models and foundation models
  for electronic health records.
\newblock \emph{npj Digital Medicine}, 6:\penalty0 135, 2023.
\newblock \doi{10.1038/s41746-023-00879-8}.

\bibitem[Xiao et~al.(2026)Xiao, Zhang, Singh, Naumann, Poon, Gao, and
  Liu]{Xiao_2026}
Y.~Xiao, S.~Zhang, C.~Singh, T.~Naumann, H.~Poon, J.~Gao, and X.~Liu.
\newblock Reinforcement learning over patient trajectories for clinical
  reasoning in {EHR} foundation models.
\newblock In \emph{6th Machine Learning for Health ({ML4H}) Symposium}, 2026.
\newblock URL \url{https://openreview.net/forum?id=vfsZrkbZ6v}.

\bibitem[Zhang et~al.(2026)Zhang, Ding, Wagner, Tian, Lu, Pettit, Lewis,
  Misrahi, Mo, Le, and Mahmood]{Zhang_2026_APOLLO}
A.~Zhang, T.~Ding, S.~J. Wagner, C.~Tian, M.~Y. Lu, R.~Pettit, J.~E. Lewis,
  A.~Misrahi, D.~Mo, L.~P. Le, and F.~Mahmood.
\newblock A multimodal and temporal foundation model for virtual patient
  representations at healthcare system scale, 2026.
\newblock URL \url{https://arxiv.org/abs/2604.18570}.
\newblock Preprint.

\bibitem[Zhu et~al.(2026)Zhu, Weckstein, Lin, and Yang]{Zhu_2026_DT}
Y.~Zhu, A.~R. Weckstein, K.~J. Lin, and J.~Yang.
\newblock {DT-Transformer}: A foundation model for disease trajectory
  prediction on a real-world health system, 2026.
\newblock URL \url{https://arxiv.org/abs/2605.14227}.
\newblock Preprint.

\end{thebibliography}
\end{document}